\documentclass{article}
\usepackage[T1]{fontenc}
\usepackage{microtype,graphicx,booktabs}
\usepackage[hyperfootnotes=false]{hyperref}

\usepackage[preprint]{icml2027}
\hypersetup{pdfsubject={Research preprint}}
\usepackage{amsmath,amssymb,amsthm}
\usepackage{colortbl}
\definecolor{refrow}{RGB}{231,244,242}
\newcommand{\tabletype}{\small\renewcommand{\arraystretch}{1.10}\setlength{\tabcolsep}{4.2pt}%
\setlength{\heavyrulewidth}{.72pt}\setlength{\lightrulewidth}{.41pt}\setlength{\cmidrulewidth}{.4pt}}
\newcommand{\thd}[1]{\textsc{#1}}
\newtheorem{proposition}{Proposition}
\newtheorem{theorem}[proposition]{Theorem}
\newcommand{\norm}[1]{\lVert #1\rVert}
\newcommand{\R}{\mathbb R}
\newcommand{\E}{\mathbb E}
\icmltitlerunning{The Dynamics of Channel Dominance in Looped Transformers}

\begin{document}
\twocolumn[
\icmltitle{The Dynamics of Channel Dominance in Looped Transformers}
\begin{icmlauthorlist}
  \icmlauthor{Tianyi Wang}{tongji}
  \icmlauthor{Shengjie Xu}{tsinghua,hust}
\end{icmlauthorlist}
\icmlaffiliation{tongji}{Software Engineering Program, School of Computer Science and Technology, Tongji University, Shanghai, China}
\icmlaffiliation{tsinghua}{School of Biomedical Engineering, Tsinghua Medicine, Tsinghua University, Beijing, China}
\icmlaffiliation{hust}{School of Software Engineering, Huazhong University of Science and Technology, Wuhan, China}
\icmlkeywords{Looped Transformers, channel dominance, massive activations, mechanistic interpretability}
\vskip 0.3in
]
\makeatletter
\ificmlshowauthors
  \def\icmlcorrespondingauthor@text{Tianyi Wang}
\else
  \icmlcorrespondingauthor{}{}
\fi
\makeatother
\printAffiliationsAndNotice{}
\setlength{\textfloatsep}{14pt plus 2pt minus 2pt}
\setlength{\dbltextfloatsep}{15pt plus 2pt minus 2pt}
\definecolor{linkblue}{RGB}{25,77,129}
\hypersetup{citecolor=linkblue,linkcolor=linkblue,urlcolor=linkblue}
\raggedbottom

\begin{abstract}
Looped Transformers reuse physical weights across recurrent passes, yet a single feedforward unit can amplify a dominant residual channel on one pass and suppress it on the next. Measuring a channel's \emph{dominance} by its share of global full-matrix maxima across all tokens and channels in six looped checkpoints and two nonrecurrent controls, we find single-channel cross-domain dominance in five of six looped models, including all 6,641 test sequences in Ouro despite sub-1\% noninitial row coverage. Signed write interventions trace these transitions to cross-channel rival assistance in Parcae and weakened cancellation by a sign-reversing writer in Ouro. To determine what steers a shared unit when its present computation is indistinguishable, we construct paired states matching its full current read, branch scale, and target update within the read's null space. A first-order local error bound motivates checkpoint-specific two-axis conditional-slope predictors that explain 96.7\%, 92.1\%, and 98.2\% of paired next-call write variance under structured edits in Ouro, Huginn, and ARLoop; a separate chain-rule decomposition isolates complementary upstream relay factors in Ouro (gate) versus Huginn (up-projection). In ARLoop, two residual histories yielding identical current MLP inputs and outputs still flip the next global winner because one unit's opposing writes nearly cancel. A local Fisher-covariance criterion predicts when isolated coordinate restoration \emph{worsens} perturbative next-token KL (degrading 128/128 Ouro inputs, whereas background-only repair removes 98.3\% of Huginn's discrepancy). Across longer horizons, frozen single-return linearizations fail under persistent drift, and an exact three-scalar attention encoding---requiring full linear rank 2,047---still leaves the very next MLP undetermined, separating local predictability from dynamical closure.

\end{abstract}

\section{Introduction}
\pdfbookmark[0]{Introduction}{bm-introduction}
\label{sec:introduction}
\begin{figure}[!t]
\centering
\includegraphics[width=.98\linewidth]{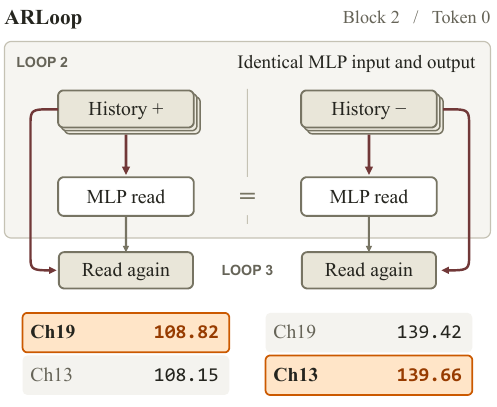}
\caption{\textbf{Identical current computation can precede different global winners.} In two runs of ARLoop on the same text, we rotate two stored residual records so that their contributions to the loop-2 block-2 MLP cancel exactly, preserving the running partial residual and the entire MLP input and output. One loop later, $|\mathrm{Ch19}|$ leads in the positive arm whereas $|\mathrm{Ch13}|$ leads in the negative arm; each winner attains the global maximum absolute entry across all tokens and channels. Shown is the first splitting pair in a held-out FineWeb sample.}
\label{fig:start}
\end{figure}

In the second recurrent pass of ARLoop, two forward runs on identical text can arrive at the same feedforward block with the exact same input matrix at every token, produce the exact same block output, and write the exact same updated partial residual, yet one loop later channel 19 holds the largest absolute activation of the entire sequence in one run while channel 13 wins in the other (Figure~\ref{fig:start}). This divergence arises because ARLoop retains earlier residual states in an explicit depth-routed history window \citep{yao2026arloop}: rotating two stored records so that their contributions to the current read cancel exactly in real arithmetic leaves the present block blind to a difference that subsequent routers still distinguish. Although an explicit residual history makes the split particularly stark, the underlying question confronts every looped Transformer, including architectures with only a single residual stream: \emph{what unobserved information governs how a shared circuit acts on its next invocation, and when can a dominant coordinate summarize---or safely repair---the state that downstream computation depends on?}

We arrived at this question by re-examining a coarse distributional proxy (activation kurtosis) that discards coordinate identity altogether. The middle panel of Figure~2 in \emph{Polymorphic Universal Transformer} \citep{chen2026put} links rising kurtosis across recurrent depth to progressive sparsification. Direct tests across Ouro and Huginn decouple kurtosis from near-zero sparsification (Section~\ref{sec:measures}): feedforward kurtosis rises in Huginn and falls in Ouro without increasing near-zero mass in either family. Worse, aggregate fourth moments obscure coordinate identity: omitting a single column (channel 199) from Ouro-1.4B Base's loop-2 residual statistic collapses mean kurtosis from 20,690 to 877 without altering the forward pass, whereas by loop 4 the same column still holds most global peaks while barely affecting kurtosis. Following the coordinate itself rather than an aggregate fourth moment uncovers a distinct regularity. Prior studies have shown that massive activations recur in specific dimensions \citep{sun2024massive} and that outlier dimensions can remain large across many positions \citep{dettmers2022int8,qiu2026rescaling}. Asking instead which column wins the global comparison across \emph{all} tokens and channels reveals a pronounced contrast: in Ouro-1.4B Base, channel 199 wins every one of 6,641 held-out sequences across eight domains at the third core exit, yet leads only 0.65\% of noninitial token rows on average across the seven matched-rank domains ($n=5{,}873$). We term a channel's expected share of sequence-level peaks its \emph{dominance}; to our knowledge, this is the first documentation of complete cross-domain sequence dominance paired with sub-1\% noninitial row coverage in a looped Transformer.

Weight sharing converts this macroscopic regularity into a tractable mechanistic probe. Because recurrence repeatedly applies the same physical parameters within a single forward pass, we can observe one physical unit while a peak forms, recedes, changes hands, or rebuilds after erasure. Recent mechanistic analyses of recurrent depth have characterized repeating computational stages \citep{blayney2026looped}, depth-dependent semantic accessibility \citep{wang2026jacobian}, state-selected loop transitions \citep{wu2026selected}, and gaps between early answer readability and state readiness for later passes \citep{zhou2026reuse}. Across this paper, channel dominance serves a dual role. In Sections~\ref{sec:measures}--\ref{sec:competition}, dominance is the \emph{explanandum}: we trace how signed branch contributions drive natural lead changes, competitive handoffs, and post-erasure regeneration across six looped checkpoints spanning four architectural families (Ouro, Huginn, Parcae, and ARLoop). In Sections~\ref{sec:response}--\ref{sec:time}, dominance becomes a \emph{diagnostic probe}: by holding a writer's entire current read (or an entire feedforward block) fixed, we isolate the unobserved state directions that control next-pass writes, full-matrix winner margins, downstream token distributions, and multi-loop predictability, followed by related work (Section~\ref{sec:related}) and limitations (Section~\ref{sec:discussion}).

\paragraph{Summary of contributions.}
All prospective evaluations use strictly source-disjoint splits and explicit information budgets (Appendix Table~\ref{tab:budgets}), yielding four primary contributions:
\begin{enumerate}
\item \textbf{Cross-architecture taxonomy of dominance and signed write mechanisms (Sections~\ref{sec:measures}--\ref{sec:competition}).} Across 6,641 held-out sequences from eight domains and dense blockwise traces of 1,408 sequences, we establish cross-domain sequence dominance in five of six looped checkpoints and identify three distinct ways a lead ends: peak cancellation, state-carrier transition, and rival acceleration. Causal path interventions show that in Parcae, blocking what two MLP units read from the incumbent channel (Ch113) eliminates all 72 held-out global wins of its rival (Ch1264) while leaving Ch113 intact; in Ouro, post-erasure overshoot ($1.56\times$ clean magnitude) stems primarily from weakened negative writes by a single shared writer (unit 5410) whose sign reverses via its up-projection in loop 4 and via its gate in loop 5.
\item \textbf{Null-space observability, prospective write forecasting, and relay identification (Section~\ref{sec:response}).} Analyzing the level set of states indistinguishable to a unit's current read, we prove that the worst-case local error of any observable-only predictor scales with the norm of the next-call gradient projected onto $\ker Do(h)$ (Proposition~\ref{prop:local}). Checkpoint-specific two-axis conditional-slope predictors prospectively explain 96.7\%, 92.1\%, and 98.2\% of paired next-call write variance under structured edits in Ouro, Huginn, and ARLoop; applying the same pipeline to Parcae identifies an $8\times$ radius-heterogeneity failure (54.05\% initial error), which radius-stratified angular fitting reduces from 94.5\% to 0.63\% on 166 new sources (where radius and token-0 position coincide). Chain-rule relay interventions further verify complementary upstream pathways (gate-mediated in Ouro at 33.0\% attenuation vs.\ up-projection-mediated in Huginn at 59.6\%).
\item \textbf{Cancellation-driven competition and a Fisher criterion for partial state restoration (Sections~\ref{sec:history}--\ref{sec:function}).} In ARLoop's exact history counterfactual (post-MLP agreement within $2.1\times10^{-15}$ in FP64), a single writer (unit 2842) amplifies both competing channels with near-cancelling weights ($+1.783$ vs.\ $-1.823$), so holding either edge fixed doubles winner switches from 135 to all 256 pairs whereas fixing both cuts switches to 28. Extending this cancellation logic to output distributions, we derive a local Fisher-covariance criterion ($\Sigma_{JJ}+2\Sigma_{JB}+2\Sigma_{JL}<0$), evaluated along unedited trajectories, that predicts when restoring a perturbed coordinate alone worsens perturbative next-token KL divergence, anticipating opposite behavior in Ouro (degradation on 128/128 texts) and Huginn (98.3\% discrepancy removal from background repair alone) within 6\% relative KL-ratio error at loop 6.
\item \textbf{Horizon limits of linearization and non-closure of exact local encodings (Section~\ref{sec:time}).} At peak anchors, rapidly decaying perturbations in Huginn are far more amenable to a frozen single-return four-dimensional linear recurrence than persistent ones in Ouro (median step-6 relative error 15.7\% vs.\ 814\%, where even a full 2,048-dimensional frozen linear model fails at 830\% due to propagation drift), though Huginn's tiny step-6 signal leaves aggregate error at 96.1\% and the ordering reverses at token 4. Complementing this boundary, we prove that three continuous nonlinear measurements exactly encode an entire first-token attention write curve in Ouro---whereas any fixed linear encoder requires full rank 2,047 (Theorem~\ref{thm:readout}, certified by dual-prime finite-field determinants)---yet complete knowledge of that curve still leaves the very next MLP unit undetermined.
\end{enumerate}

\section{Channel Dominance Across Looped Architectures}
\pdfbookmark[0]{Channel Dominance Across Looped Architectures}{bm-peak}
\label{sec:measures}

\subsection{Architectural taxonomy, unified state form, and protocol}
\pdfbookmark[1]{Architectural taxonomy, unified state form, and protocol}{bm-taxonomy}
\label{sec:taxonomy}
\begin{table*}[!t]
\centering
\caption{\textbf{Architectural summary of the eight evaluated checkpoints.} Parameters are read directly from checkpoint configurations. Looped checkpoints execute their shared core blocks $R$ times per forward pass ($R=3$ in the cross-architecture survey; native training depths vary by family). Nonrecurrent controls advance through distinct physical blocks without weight reuse.}
\label{tab:arch}
\footnotesize
\renewcommand{\arraystretch}{1.12}
\setlength{\tabcolsep}{1.6pt}
\setlength{\heavyrulewidth}{.72pt}\setlength{\lightrulewidth}{.41pt}\setlength{\cmidrulewidth}{.4pt}
\begin{tabular*}{\textwidth}{@{\extracolsep{\fill}}lrrlll@{}}
\toprule
\thd{Checkpoint} & $d$ & \thd{MLP (act.)} & \thd{Pre/Core/Out} & \thd{Norm placement} & \thd{Cross-loop carrier}\\
\midrule
Ouro-1.4B Base/Think. & 2,048 & 5,632 (SwiGLU) & 0/24($\times R$)/0 & Pre \& post; loop-end & Residual stream via loop-end norm\\
Ouro-2.6B & 2,048 & 5,632 (SwiGLU) & 0/48($\times R$)/0 & Pre \& post; loop-end & Residual stream via loop-end norm\\
Huginn-0125 & 5,280 & 17,920 (SwiGLU) & 2/4($\times R$)/2 & Pre \& post-add ($h{+}b$) & Linear adapter (prelude $+$ carry)\\
Parcae-1.3B & 1,536 & 6,144 ($\text{ReLU}^2/2$) & 8/8($\times R$)/8 & Pre-branch only & Core-entry adapter \& exit proj.\\
ARLoop-1.2B & 2,048 & 5,632 (SwiGLU) & 0/24($\times 3$)/0 & Pre + depth-route & Routed history; 12-block reset\\
\midrule
Qwen2.5-1.5B \emph{(ctrl)} & 1,536 & 8,960 (SwiGLU) & 28 feedforward & Pre-branch & Nonrecurrent residual stream\\
OLMo 2-1B \emph{(ctrl)} & 2,048 & 8,192 (SwiGLU) & 16 feedforward & Post-branch & Nonrecurrent residual stream\\
\bottomrule
\end{tabular*}
\end{table*}

To ensure that our mechanistic conclusions reflect weight sharing rather than idiosyncrasies of a single checkpoint, we evaluate six looped checkpoints spanning four distinct families alongside two nonrecurrent controls (Table~\ref{tab:arch}). Although all four looped families reuse core block parameters across passes, they differ markedly in normalization placement, MLP nonlinearity, and cross-loop state carriers. Ouro applies pre- and post-branch RMSNorm plus a loop-end RMSNorm \citep{zhu2025ouro}, whereas Huginn pairs pre-branch and post-addition RMSNorm with a linear entry adapter that re-injects a fixed prelude encoding on every pass \citep{geiping2025recurrent}. Parcae uses bias-free squared-ReLU MLPs ($\phi(a)=\max(0,a)^2/2$) flanked by learned core-entry and exit projections \citep{prairie2026parcae}, while ARLoop augments a 12-block running partial residual with an explicit, depth-routed history of committed residuals \citep{yao2026arloop}.

These architectures fit a single state-update abstraction. At any block boundary, let the accessible state comprise the active residual matrix $H\in\R^{T\times d}$, any fixed encoding $E$ (e.g., Huginn's prelude), and any stored residual history $\mathcal H$ (e.g., ARLoop's committed records). A physical block $\ell$ invoked at execution site $s=(r,\ell,\iota)$---indexed by loop $r$, physical block $\ell$, and intra-block readout point $\iota$---reads a routed or normalized input $\tilde h = R_s(H,E,\mathcal H)$ and updates the residual according to
\begin{equation}
 H' = N_s\big(P_s(H,E,\mathcal H) + F_\ell(\tilde h)\big),
 \label{eq:unified-state}
\end{equation}
where $P_s$ denotes the skip or projected carry path, $F_\ell$ includes any internal branch normalization, and $N_s$ is the post-addition map (identity unless post-addition normalization applies). Sharing the block operator $F_\ell$ across loops leaves open how the state carrier $(H,E,\mathcal H)$ and site-dependent read map $R_s$ reshape the input seen on successive passes.

\paragraph{Experimental isolation and unified notation.}
Throughout the paper, all model weights remain frozen. Every hypothesis-generating step---selecting dominant candidate channels, ranking writers or relays, fitting response axes and slopes, and calibrating prediction intervals---is performed strictly on pilot or discovery pools whose source documents (articles, problem IDs, code repositories, or registered web domains) are disjoint from all held-out confirmation pools. For prospective comparisons in Sections~\ref{sec:response}--\ref{sec:time}, forecasts are saved on disk before any finite intervention is evaluated, and distinct evaluation modes are separated strictly by their information budget (Appendix Table~\ref{tab:budgets}): reading only the current state, adding one unedited single-loop return, or accessing the full unedited continuation and its derivatives. Full cohort inventories, tokenization rules, and checkpoint revisions are tabulated in Appendices~\ref{app:response} and~\ref{app:protocol}. Across the main text, we reserve $r$ exclusively for loop index, $\iota$ for intra-block readout point, $\tilde h$ for RMS-normalized rows, $(g_i,u_i)$ for SwiGLU gate and up preactivations, $R_\perp$ for the orthogonal background radius, $\mathbf d$ for edit half-difference vectors, $\Phi$ for learned two-axis response bases, and $\Sigma$ for the local Fisher logit-covariance matrix (Appendix Table~\ref{tab:notation}).

\subsection{From kurtosis to sequence-level channel dominance}
\pdfbookmark[1]{From kurtosis to sequence-level channel dominance}{bm-one-vote-per-sequence}

Aggregate fourth moments conflate activation sparsification with single-coordinate concentration. For centered entries $z_i$ of a nonconstant activation tensor, writing normalized squared energies $a_i=z_i^2/\sum_j z_j^2$ gives Pearson kurtosis as $N\sum_i a_i^2$, so shifting energy into even a single entry raises kurtosis without pushing any entries near zero. Direct tests across WikiText and GSM8K confirm this decoupling: in Huginn on WikiText, MLP kurtosis reaches $1.89\times$ its first-loop value by loop 32 while the share of entries within 1\% of each token's RMS changes by less than 0.001 percentage points (on GSM8K, $1.84\times$ with a $+0.004$ percentage-point shift); in Ouro, feedforward kurtosis instead falls across all three checkpoints while hidden-state effective rank increases in 44 of 48 early-to-late comparisons (Appendix~\ref{app:discovery}). Moreover, a single column can dominate the fourth moment without controlling peak identity uniformly: on 64 WikiText inputs in Ouro-1.4B Base, excluding channel 199 from the residual statistic reduces loop-2 mean kurtosis from 20,690 to 877 without modifying the forward pass, whereas at loop 4 excluding it barely changes kurtosis (213 vs.\ 210) even though channel 199 still attains or ties for the global peak on 49 of those 64 inputs.

To track coordinate identity directly, let $H_s(x)\in\R^{T\times d}$ retain only valid (non-padding) token rows at site $s=(r,\ell,\iota)$. Suppressing $x$, we define channel $c$'s peak magnitude $m_{c,s}$ and its global \emph{dominance margin} $M_{c,s}$ over every competing channel as
\begin{align}
 m_{c,s} &= \max_{0\leq i<T}|H_s[i,c]|, \nonumber\\
 M_{c,s} &= m_{c,s} - \max_{k\ne c} m_{k,s}.
 \label{eq:margin}
\end{align}
A strictly positive margin $M_{c,s}>0$ identifies channel $c$ as the unique full-matrix winner, while the sign of the winning entry becomes essential when tracking branch additions and cancellations. Letting $\mathcal P_s=\arg\max_{(i,k)}|H_s[i,k]|$ denote the set of attaining token--channel pairs, each sequence casts one unit vote split equally across ties:
\begin{equation}
 v_{c,s} = \frac{\#\{(i,k)\in\mathcal P_s : k=c\}}{|\mathcal P_s|},
 \qquad p_c(s) = \E_x[v_{c,s}].
 \label{eq:dominance}
\end{equation}
We reserve \emph{majority dominance} for $p_c(s)>1/2$, since a plurality winner can still hold a minor vote share. Whenever a trajectory analysis requires a unique token position, ties are broken by the first maximum in row-major order and integer counts are reported separately from fractional votes.

Unlike fixed magnitude thresholds \citep{sun2024massive,chen2026maximum}, $p_c(s)$ is invariant to positive global rescaling of $H_s$: an activation can exceed an absolute cutoff yet lose the global maximum, or dominate cleanly at modest scale. For example, in a paired precision audit of Huginn (44 inputs from 32 sources), channel 4087 wins the exact same 35 inputs in both FP32 and BF16 even though every single winning magnitude lies below 21 (Appendix~\ref{app:protocol}).

\begin{figure}[!t]
\centering
\includegraphics[width=\linewidth]{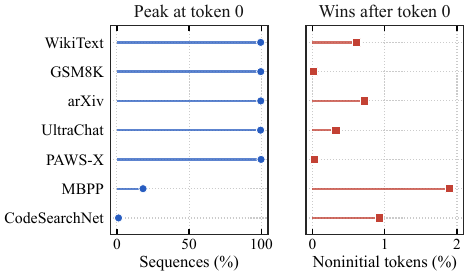}
\caption{\textbf{Complete sequence dominance coexists with minimal row-level leadership.} In Ouro-1.4B Base just before the third loop-end normalization, Ch199 wins the full matrix on all 5,873 matched sequences across seven domains. Left: percentage of sequences whose global peak falls at token 0. Right: mean percentage of noninitial token rows in which Ch199 ranks first (note the $50\times$ scale change). Full values appear in Appendix Table~\ref{tab:rows}.}
\label{fig:sequence}
\end{figure}
\newcommand{\domainrows}{%
Ouro-1.4B Base & 199 & 100.0 & 100.0 & 100.0 & 100.0 & 100.0 & 100.0 & 100.0 & 100.0 & 100.0 & 77.1 & 8/8 & 199 & 100.0 \\
Ouro-1.4B Thinking & 199 & 100.0 & 100.0 & 100.0 & 100.0 & 100.0 & 100.0 & 100.0 & 100.0 & 100.0 & 77.1 & 8/8 & 199 & 100.0 \\
Ouro-2.6B & 199 & 100.0 & 100.0 & 100.0 & 100.0 & 100.0 & 100.0 & 100.0 & 100.0 & 100.0 & 92.3 & 8/8 & 199 & 100.0 \\
\midrule
Huginn-0125 & 4087 & 97.5 & 98.0 & 99.6 & 79.8 & 94.6 & 66.0 & 97.6 & 99.5 & 91.6 & 6.0 & 8/8 & 3567 & 97.6 \\
Parcae-1.3B & 1264 & 10.5 & 87.1 & 95.8 & 42.2 & 26.0 & 85.9 & 55.1 & 86.7 & 61.2 & 61.0 & 4/8 & 347 & 53.0 \\
ARLoop-1.2B & 19 & 100.0 & 100.0 & 85.4 & 99.9 & 99.7 & 99.9 & 97.2 & 86.1 & 96.0 & 2.0 & 8/8 & 19 & 97.4 \\
\midrule
Qwen2.5-1.5B & 1424 & 38.3 & 39.1 & 99.0 & 43.4 & 30.0 & 19.2 & 25.2 & 98.9 & 49.1 & 82.5 & 2/8 & 1424 & 49.1 \\
OLMo 2-1B & 142 & 71.8 & 93.9 & 4.6 & 34.6 & 58.7 & 14.1 & 20.5 & 6.9 & 38.1 & 0.0 & 3/8 & 142 & 38.1 \\%
}

\begin{table*}[!t]
\centering
\caption{\textbf{Cross-domain sequence dominance at primary and terminal sites.} Candidate channels $c$ are frozen on 576 calibration inputs and evaluated on 6,641 held-out sequences. Primary sites are the third core exit for looped checkpoints and the last block for controls. Avg.\ weights all eight domains equally; First reports the percentage of global peaks at token 0; Maj.\ counts domains whose simultaneous 99\% lower bound exceeds 50\%. Final repeats candidate selection at the input to the final output normalization.}
\label{tab:models}
\tabletype
\setlength{\tabcolsep}{1.6pt}
\begin{tabular*}{\textwidth}{@{\extracolsep{\fill}}lrrrrrrrrrrrrrr@{}}
\toprule
& & \multicolumn{8}{c}{\thd{Primary-site win rate by domain} (\%)} & \multicolumn{3}{c}{\thd{Summary}} & \multicolumn{2}{c}{\thd{Final}}\\
\cmidrule(lr){3-10}\cmidrule(lr){11-13}\cmidrule(l){14-15}
\thd{Checkpoint} & $c$ & Wiki & GSM & MBPP & arXiv & Web & PAWS & Chat & Code & Avg. & First & Maj. & $c$ & \%\\
\midrule
\domainrows
\bottomrule
\end{tabular*}
\par\vspace{2pt}\begin{minipage}{\textwidth}\footnotesize
Web, PAWS, Chat, and Code denote FineWeb, PAWS-X, UltraChat, and CodeSearchNet. The bottom two rows are nonrecurrent controls.
\end{minipage}
\end{table*}

Selecting one candidate channel per checkpoint on 576 calibration sequences and evaluating on 6,641 held-out sequences across eight equally weighted domains (with aligned PAWS-X translations sharing source weight; Table~\ref{tab:models}), we find that five of the six looped checkpoints exhibit majority dominance in every domain at the third core exit. In all three Ouro checkpoints, channel 199 wins 100\% of all 6,641 test sequences. Yet across the seven domains with matched per-token rankings ($n=5{,}873$), the peak's location shifts strongly by modality---landing on token 0 in over 99\% of prose sequences in Ouro-1.4B Base, but in only 1.1\% of CodeSearchNet Python functions (Figure~\ref{fig:sequence}). Even more notably, channel 199 leads just 0.65\% of noninitial token rows on average while still ranking within the top 16 channels on 94.15\% of noninitial rows, establishing that sequence-level dominance is neither synonymous with token-0 fixation nor with pervasive per-row leadership.

\begin{figure*}[!t]
\centering
\includegraphics[width=\textwidth]{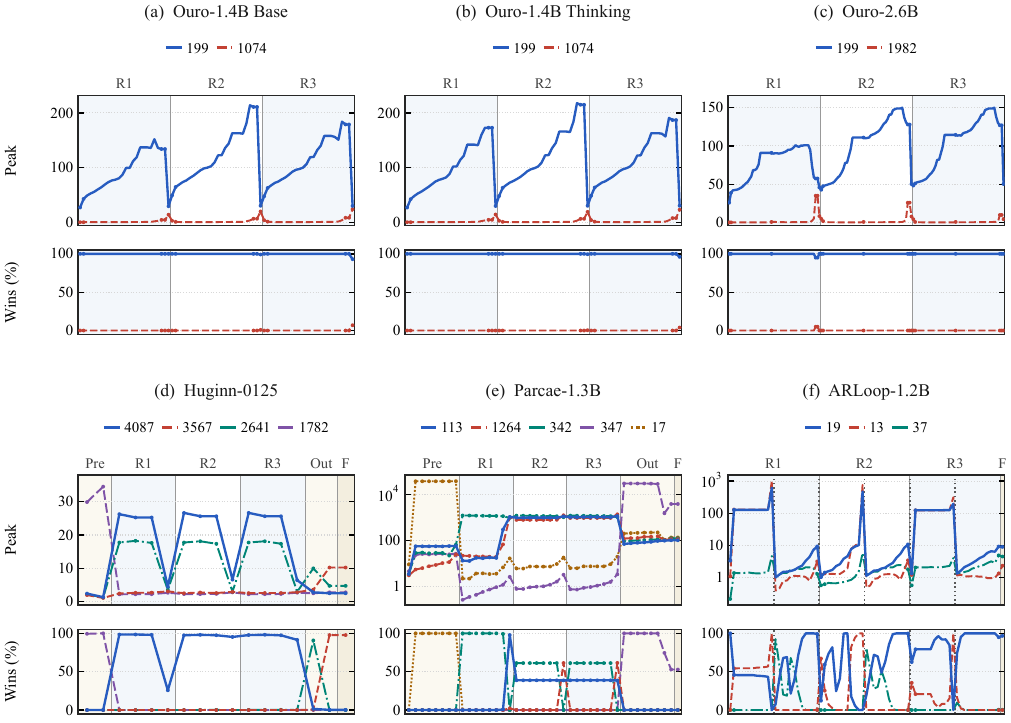}
\caption{\textbf{Natural dominance lifecycles across six looped checkpoints.} Upper tracks show source-weighted median absolute peaks and lower tracks show sequence win shares (\%) over the same 1,408 held-out inputs in forward execution order. R1--R3 mark the three core passes; Pre, Out, and F denote prelude, output stack, and final normalization input. Ouro traces include both sides of each loop-end RMSNorm; in ARLoop, dotted lines mark 12-block partial resets and F reads the depth aggregate. Peak axes are logarithmic in (e,f). Appendix~\ref{app:traces} presents all 437 sites with RMS-relative peaks.}
\label{fig:atlas}
\end{figure*}

\subsection{Three pathways of lead termination in natural trajectories}
\pdfbookmark[1]{Three pathways of lead termination in natural trajectories}{bm-ends}

A dominant channel can surrender the global lead through three distinct mechanisms across our six looped architectures and two nonrecurrent controls. Following every physical block along 1,408 held-out sequences (1,024 source groups; Figure~\ref{fig:atlas}) and pairing those traces with fixed-token signed branch accounting on 55 inputs from 40 sources per model separates genuine coordinate updates from peaks migrating across tokens (Appendix~\ref{app:interfaces}).

\paragraph{1.\ Peak cancellation.}
At the end of Huginn's first core loop (block 4), the dominant channel (Ch4087) drops from a 98.0\% win share to 25.7\% within a single block. Fixed-token accounting traces this drop to direct signed cancellation: at the prior peak token, the mean signed value entering the MLP addition is $-21.90$ and the MLP writes $+17.67$, shrinking the sum to $-4.23$ before post-addition normalization brings it to $-3.62$. The trajectory's subsequent fate depends on architectural phase. Within the recurrent core, 874 of the 897 sequences losing the lead at loop-1 block 4 recover it one block later (868 at the original token); exiting the third core loop, however, the same drop triggers an irreversible handoff in the output stack, passing leadership sequentially from Ch4087 to Ch2641 and then Ch3567 on 1,060 of 1,199 sequences (leaving only two sequences with Ch4087 ahead at final readout). A comparable attenuation-driven handoff occurs in the nonrecurrent Qwen2.5-1.5B control at blocks 26--27 (Appendix~\ref{app:interfaces}).

\paragraph{2.\ State-carrier transition.}
Dominance can also vanish abruptly when the architecture switches which vector is read or projected, without erasing underlying information. Between blocks 12 and 13 of ARLoop's first loop, the median peak of Ch13 collapses from 1,012 to 0.39 and its win share falls from 100\% to 0\% because the architecture commits the accumulated residual to history $\mathcal H$ and initializes a fresh partial residual. Although Ch13 disappears from the active partial matrix, its stored value remains accessible to later depth routers. Conversely, in Parcae, the linear projections entering the shared core and the output stack supply the bulk of the new dominant peak before the first subsequent block executes (Appendix~\ref{app:interfaces}).

\paragraph{3.\ Rival acceleration.}
Finally, a channel can surrender leadership even while growing in absolute magnitude. Between Parcae's first and second core exits, the median peak of the incumbent channel (Ch113) rises from 1,056 to 1,120, yet its win share plunges from 97.8\% to 38.7\% as a rival channel (Ch1264) overtakes it at the same token on 943 sequences. Because both channels draw from the same residual row, this overtaking sets up our microscopic analysis in Section~\ref{sec:competition}: whether an incumbent actively drives its rival's ascent through shared feedforward units.

\section{Signed Writes Behind Competitive Handoffs and Reconstruction}
\pdfbookmark[0]{Signed Writes Behind Competitive Handoffs and Reconstruction}{bm-rivals}
\label{sec:competition}

Macroscopic dominance trajectories establish \emph{when} a channel gains or loses the global lead, but they cannot reveal whether competing channels evolve independently or interact through shared feedforward units. We now isolate the microscopic signed writes responsible for two contrasting events: a natural competitive takeover in Parcae and post-erasure regeneration in Ouro.

\subsection{Incumbent-assisted rival takeovers in Parcae}
\pdfbookmark[1]{Incumbent-assisted rival takeovers in Parcae}{bm-help}

In Parcae's second recurrent pass, the incumbent channel (Ch113) actively supplies the feature signal that allows its rival (Ch1264) to win the sequence. At the final shared block of loop 2 (block 8), a targeted intervention that removes only what two MLP units read from Ch113 when writing to Ch1264 eliminates all 72 held-out global wins of Ch1264 while leaving Ch113's own activation completely intact.

To isolate this feature read without confounding it with RMSNorm rescaling, consider a residual row $h$ and its RMS-normalized image $\tilde h=\Gamma h/D(h)$, where $D(h)^2=\norm h^2/d+\epsilon$. Deleting a large coordinate directly shrinks $D(h)$ and inflates every other normalized input to the block \citep{zhang2019rms,qiu2026rescaling}. We therefore freeze the denominator $D(h)$ and remove only the source term from the preactivation of selected units. With input weight matrix $W$, output matrix $V$, and Parcae's squared-ReLU activation $\phi(a)=\max(0,a)^2/2$, the source-specific write from channel $k=113$ through unit $i$ into target $c=1264$ is
\begin{equation}
 \delta_i = V_{ci}\big[\phi(w_i^\top \tilde h) - \phi(w_i^\top \tilde h - W_{ik}\tilde h_k)\big].
 \label{eq:edge}
\end{equation}
Subtracting only $\delta_i$ at coordinate $c$ leaves all other outputs of unit $i$ and the rest of the residual stream untouched \citep{goldowskydill2023path,vaidyanathan2026mediators}; Appendix~\ref{app:coupling} separately quantifies the accompanying denominator-scale effect and verifies Parcae's exact quadratic homogeneity identity.

\begin{figure*}[!t]
\centering
\includegraphics[width=\textwidth]{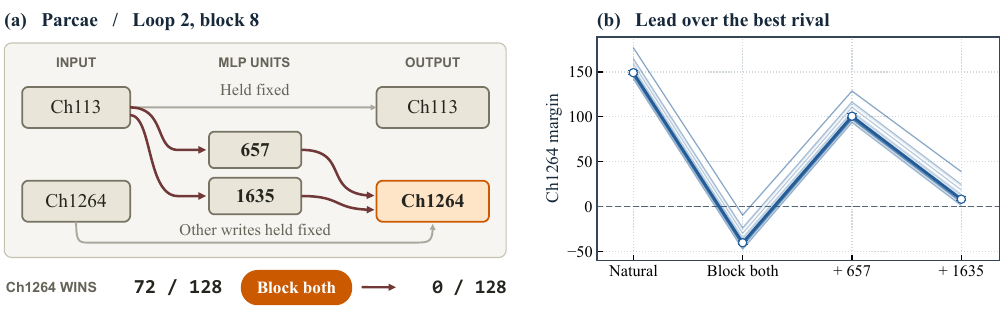}
\caption{\textbf{An incumbent channel drives its rival's takeover in Parcae.} (a) At loop-2 block 8, our path intervention modifies only the Ch113-dependent terms written to Ch1264 through mediating units 657 and 1635, holding Ch113's output and all other writes fixed. (b) Individual Ch1264 dominance margins across all 72 held-out natural Ch1264 wins (thin lines), with medians (markers) and interquartile ranges (bars). Restoring either unit from the double blockade returns every margin above zero (dashed tie line).}
\label{fig:parcae}
\end{figure*}

\begin{table}[t]
\caption{\textbf{Full-matrix winners after Parcae's loop-2 block-8 MLP ($n=128$).} Wins report global full-matrix maxima across all tokens and channels; Match requires recovering both the natural winning channel and token; Margin reports the median Ch1264 lead across its 72 natural wins. Shading marks the unperturbed baseline.}
\label{tab:block}
\centering
\tabletype\setlength{\tabcolsep}{3.6pt}
\begin{tabular}{lrrrr}
\toprule
& \multicolumn{2}{c}{\thd{Wins}} & & \\
\cmidrule(lr){2-3}
\thd{Condition} & 1264 & 113 & \thd{Match} & \thd{Margin}\\
\midrule
\rowcolor{refrow}Natural &72&56&128&$+149.21$\\
Block both &0&128&56&$-40.43$\\
Restore 657 &72&56&128&$+100.65$\\
Restore 1635 &72&56&128&$+8.11$\\
\bottomrule
\end{tabular}
\end{table}

Eight pilot sources nominate two mediating units---units 657 and 1635---which we freeze after checking 16 first-position switches and evaluate prospectively on 128 held-out sources without filtering by winner, intervening at tokens 0 and 1 and scanning the full post-MLP residual matrix. Blocking both source-specific terms removes all 72 natural global wins of Ch1264, transferring leadership to Ch113 on every single case (Table~\ref{tab:block}, Figure~\ref{fig:parcae}). Conversely, reinstating either unit alone restores both the winning channel and exact winning token on all 72 inputs, though with sharply asymmetric margins (median $+100.65$ via unit 657 vs.\ $+8.11$, and as small as $0.81$, via unit 1635).

Three scope boundaries qualify this two-unit circuit. First, causal mediation at the post-MLP readout does not mean block 8 turns a pre-MLP Ch113 leader directly into a Ch1264 leader: across the 72 natural Ch1264 wins, only a single input enters block 8's MLP with Ch113 ahead globally (where Ch113 rises from 1,049 to 1,179 while Ch1264 reaches 1,327, dropping to 1,135 under the double blockade), whereas Ch342 leads incoming states in the other 71. Second, although Ch1264 overtakes Ch113 locally at token 0 on all 128 inputs, a larger Ch113 entry at a later token retains the global maximum on 56 of them. Third, across 55 noninitial positions selected for close pre-MLP competition, only one local switch occurs and both units contribute exactly zero, localizing this circuit to a recurring first-position computation.

\subsection{Weakened cancellation and role reversal of a shared writer in Ouro}
\pdfbookmark[1]{Weakened cancellation and role reversal of a shared writer in Ouro}{bm-erase}
\label{sec:reconstruction}

Opposing writes also compete within a single coordinate, explaining why deleting a dominant peak can trigger a dramatic overshoot on the next pass. In Ouro-1.4B Base, loop-2 normalization compresses the mean Ch199 activation at its peak token from 211.17 to 30.11, after which loop 3 immediately begins rebuilding it (block 1 writes $-0.04$ via attention and $+17.17$ via the MLP). To measure how much peak amplitude the shared core reconstructs from zero, we locate each input's clean loop-3 peak token, zero Ch199 at that fixed token once immediately before a chosen loop-end normalization, and read the same entry one loop later before normalization---giving the same 24 shared blocks exactly one full pass to rebuild.

\begin{figure}[!t]
\centering
\includegraphics[width=\linewidth]{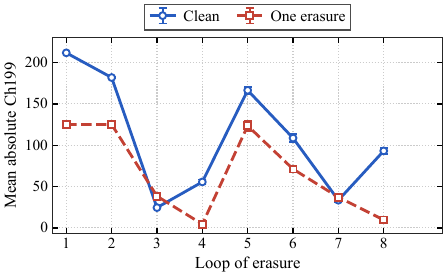}
\caption{\textbf{Loop-dependent reconstruction one pass after single-entry erasure in Ouro-1.4B Base.} At loop $r$ we zero Ch199 at the clean loop-3 peak token before normalization and measure the same entry at $r+1$ before normalization ($n=128$, pointwise 95\% source-bootstrap bars). Erasure at loop 3 produces a $1.56\times$ overshoot, whereas erasure at loop 4 collapses recovery to $0.081\times$.}
\label{fig:pulse}
\end{figure}

Across 128 held-out inputs, the original sign returns on every sequence after erasures in loops 2, 3, and 4, yet the reconstructed magnitude varies nearly twentyfold with loop index: one pass after a loop-3 erasure, mean absolute Ch199 reaches $1.56\times$ its clean value, whereas one pass after a loop-4 erasure it reaches only $0.081\times$ (Figure~\ref{fig:pulse}). Decomposing all 48 loop-4 branch additions by sign (oriented to each input's clean loop-3 polarity) exposes the mechanism behind the loop-3 overshoot: after erasure, positive writes actually \emph{decrease} by 42.8 on average, but negative writes weaken by 86.4---more than offsetting both the lost positive writes and the erased initial entry. On 132 independent sources, restoring the missing negative writes at blocks 22 and 23 shifts the signed loop-4 endpoint by $-50.66$ (paired 95\% CI $[-51.26,-50.01]$), overshooting in the opposite direction and increasing mean absolute error relative to the clean state by 30.40.

\newcommand{\writerrows}{%
3 & Clean & $+1.29$ & $+0.29$ & $+32.00$ & -- \\
 & Pulse & $+2.51$ & $+0.53$ & $+26.02$ & 0/112 \\
\addlinespace[2.3pt]
4 & Clean & $+0.67$ & $-0.50$ & $-26.66$ & -- \\
 & Pulse & $+2.14$ & $+1.40$ & $+11.64$ & 112/112 \\
\addlinespace[2.3pt]
5 & Clean & $+1.25$ & $-0.22$ & $-30.31$ & -- \\
 & Pulse & $-1.78$ & $-2.43$ & $+3.46$ & 1/112 \\%
}

\begin{table}[!t]
\centering
\caption{\textbf{Role reversal of Ouro's primary Ch199 writer (unit 5410, block 23).} Mean gate and up preactivations and signed Ch199 write across 112 held-out sources under clean runs versus a single prior-loop erasure (\textsc{Pulse}). Closer counts sequences whose signed distance to the clean loop-end Ch199 value decreases over that pass.}
\label{tab:writer}
\tabletype\setlength{\tabcolsep}{3.0pt}
\begin{tabular}{clrrrr}
\toprule
& & \multicolumn{3}{c}{\thd{Unit 5410}} & \\
\cmidrule(lr){3-5}
\thd{Loop} & \thd{Run} & \thd{Gate} & \thd{Up} & \thd{Write} & \thd{Closer}\\
\midrule
\writerrows
\bottomrule
\end{tabular}
\end{table}

A single physical neuron---unit 5410 in block 23, Ouro's primary Ch199 writer---drives much of both clean cancellation and post-erasure reversal. Under Ouro's SwiGLU nonlinearity $p_i=\operatorname{SiLU}(g_i)u_i$ \citep{shazeer2020glu} and post-branch RMSNorm, unit $i$'s signed write into coordinate $c$ is
\begin{equation}
 y_{c,i} = \gamma_c V_{ci}p_i / D(Vp).
 \label{eq:edge-write}
\end{equation}
On 112 held-out sources, unit 5410 writes strongly positively during clean loop-3 generation ($+32.00$), reverses to strong cancellation during clean loop 4 ($-26.66$), and flips back to positive ($+11.64$) after loop-3 erasure, shrinking the gap to the clean state on all 112 inputs (Table~\ref{tab:writer}). In loop 5, erasure again reverses unit 5410's sign ($-30.31$ to $+3.46$), yet only 1 of 112 inputs finishes the loop closer to its clean value. Factor-exchange interventions on 80 additional sources show that distinct input pathways control these two flips: in loop 4, both clean and damaged gates remain positive and swapping only the up-projection reverses the write sign in both directions on all 80 inputs, whereas in loop 5 the up-projection remains negative and swapping only the gate flips the sign on all 80. Severing the single $5410\to\mathrm{Ch199}$ output edge eliminates the excess loop-4 net write (Appendix~\ref{app:control}), demonstrating that post-erasure regeneration repurposes a core component of the intact circuit rather than activating a separate repair module.

\paragraph{Background state steers the writer---but only in a regime-dependent way.}
Because unit 5410 acts on the residual stream after loop-end erasure, its reversal must be carried by the remaining 2,047 coordinates of the anchor row---its \emph{background}. To test how tightly background geometry governs regeneration, we construct an amplified loop-5 donor by scaling the first eight branch updates after loop-4 erasure and, at block 4, transfer only two learned background projections while keeping Ch199 fixed (Appendix~\ref{sec:control}). Evaluated prospectively on 544 new sources, those two scalars recover 88\% of the full-direction effect when evaluated at the donor's background radius, yet \emph{reverse sign} at the recipient's smaller radius. Moreover, transplanting the exact same two projections one loop earlier (loop 4, block 4) flips unit 5410's sign on zero of 112 inputs. Low-dimensional background directions can strongly steer a shared writer at one operating point while failing altogether at another, motivating a principled characterization of exactly which unobserved state directions a shared unit reads on its next invocation.

\section{Null-Space Observability and Next-Call Write Forecasting}
\pdfbookmark[0]{Null-Space Observability and Next-Call Write Forecasting}{bm-blind}
\label{sec:response}

\begin{figure*}[!t]
\centering
\includegraphics[width=\textwidth]{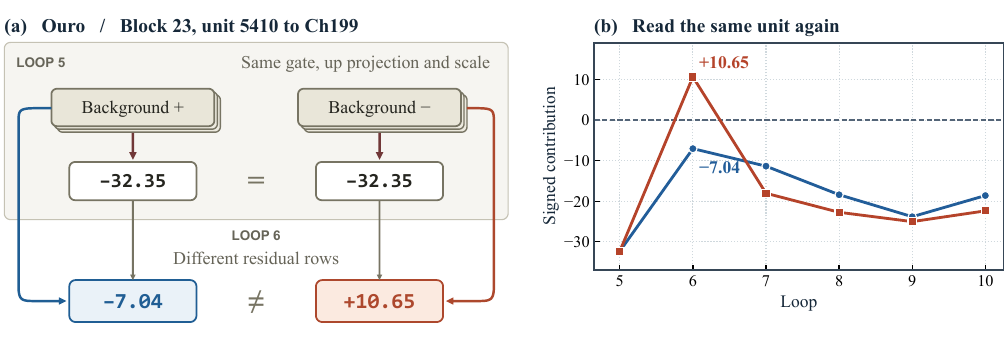}
\caption{\textbf{Identical current writes can precede opposite writes one loop later.} (a) Paired loop-5 edits in Ouro-1.4B Base match unit 5410's gate, up-projection, branch denominator, and entire Ch199 residual update while rotating the anchor row's background. (b) First sign-reversing example along the primary intervention axis in the Ouro confirmation set: both arms write $-32.35$ at loop 5, yet diverge to $-7.04$ and $+10.65$ at loop 6 (predicted half-difference $-7.75$; observed $-8.84$).}
\label{fig:pairing}
\end{figure*}

Consider two edited states branching from a single loop-5 forward pass of Ouro-1.4B Base. At block 23, both states supply the primary writer (unit 5410) with the exact same gate and up preactivations, elicit the exact same write of $-32.35$ into Ch199, and leave the post-MLP Ch199 residual at $64.34$. Yet one loop later, the exact same physical unit writes $-7.04$ in one arm and $+10.65$ in the other (Figure~\ref{fig:pairing}), driven purely by a rotation of the anchor token's background. Before running either edited continuation, our initial-state response model predicted a half-difference of $-7.75$ against the observed $-8.84$. We now formalize why such divergence occurs, establish a local observability bound, and test which null-space directions predict next-call writes across three architectures.

\subsection{Matched-read construction and local error bounds}
\pdfbookmark[1]{Matched-read construction and local error bounds}{bm-geometry}

Fix an input text and a physical site immediately before a shared MLP block, holding all tokens other than the anchor row $h\in\R^d$ unchanged. Let $o(h)$ collect the local observables required to agree between two states. In Ouro and Huginn, $o(h)$ comprises six quantities: the target coordinate $h_J$, the row norm $\norm h$, the writer's gate and up preactivations, the branch output denominator, and the raw MLP output at coordinate $J$ (with appropriate simplifications for Parcae and ARLoop, which omit branch output RMSNorm; Appendix~\ref{app:match}). Together, these six constraints fix both the writer's exact normalized contribution and the post-addition value of the target coordinate.

Let $P$ project orthogonally onto the linear span of the target basis vector and the writer's gain-folded input weight rows, and decompose the anchor row as $h = Ph + R_\perp n$ with unit vector $\norm n=1$ and available orthogonal radius $R_\perp = \norm{(I-P)h}$. For any unit vector $v$ orthogonal to both $n$ and the range of $P$, the symmetric pair
\begin{equation}
 h_\pm = Ph + R_\perp(n\cos\theta \pm v\sin\theta)
 \label{eq:pair}
\end{equation}
matches the first four observables identically for all angles $\theta$. Two small tangent corrections to $v$ match the remaining two nonlinear observables (branch denominator and raw target write) between $h_+$ and $h_-$ without constraining them to equal the unedited baseline (Appendix~\ref{app:match}). Across all initial Ouro and Huginn checks, the maximum relative discrepancy across nine verified observables (the six constrained quantities plus the writer's SwiGLU product, normalized write, and post-block target residual) stays below $2.7\times10^{-13}$.

Let $f_k(h)$ denote the same unit's signed contribution to coordinate $J$ exactly $k$ recurrent calls later, with all other state at the cut fixed, and define the paired half-difference
\begin{equation}
 \Delta_k = \tfrac12\big[f_k(h_+)-f_k(h_-)\big].
 \label{eq:delta}
\end{equation}
Any predictor observing only $o(h)$ must output the same value for both arms and therefore incurs worst-case error at least $|\Delta_k|$. Locally, this irreducible error is governed by the projection of $\nabla f_k(h)$ onto the read's null space.

\begin{proposition}[Local error of a matched read]
\label{prop:local}
Suppose $o$ and $f_k$ are twice continuously differentiable near $h$ and the differential $Do$ has locally constant rank. Let $Q_h$ be the orthogonal projector onto $\ker Do(h)$. Over the radius-$\rho$ ball around $h$ restricted to the exact level set $\{x:o(x)=o(h)\}$, the smallest worst-case absolute error attainable by any predictor depending only on $o$ is
\[
 \rho\,\norm{Q_h\nabla f_k(h)} + O(\rho^2).
\]
\end{proposition}

Because the level set is locally a smooth graph over its tangent plane $\ker Do(h)$ with quadratic normal curvature, opposite steps along the projected gradient $\mathbf g_k^\perp = Q_h\nabla f_k(h)$ attain this bound to first order (Appendix~\ref{app:local}). Note that Proposition~\ref{prop:local} describes an exact level set passing through $h$, whereas the finite pair in Eq.~\eqref{eq:pair} may share a common $O(\theta^2)$ shift off that set.

\paragraph{Two-axis conditional-slope response model.}
Beyond bounding observability, the projected gradients $\mathbf g_k^\perp$ suggest a compact prospective predictor. Separately for each checkpoint, we compute $\mathbf g_1^\perp$ and $\mathbf g_2^\perp$ on 96 discovery sources and form an orthonormal two-column basis $\Phi\in\R^{d\times 2}$ by taking the mean unit next-call gradient as its first column and the orthogonalized mean two-call gradient as its second. On a held-out source, we predict $\Delta_k$ solely from current observables $z$ (the nine local measurements plus the two projections $\Phi^\top h$) and the two edit projections $\Phi^\top \mathbf d$:
\begin{equation}
 \widehat\Delta_k = a_k(z)^\top \Phi^\top \mathbf d,
 \qquad \mathbf d = (h_+-h_-)/2,
 \label{eq:predict}
\end{equation}
where the conditional slope vector $a_k(z)\in\R^2$ is estimated via Gaussian kernel ridge regression on the 96 discovery sources (Appendix~\ref{app:training}). Future gradients enter \emph{only} during training; at test time, each new sequence runs only up to the intervention cut, and all forecasts are saved before either edited continuation is computed.

\begin{figure*}[!t]
\centering
\includegraphics[width=\textwidth]{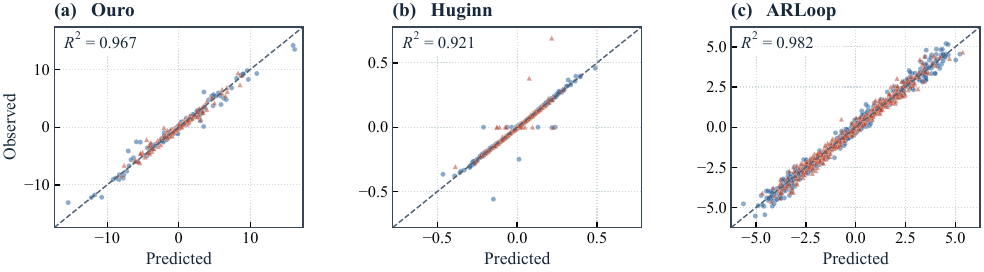}
\caption{\textbf{Prospective next-call write forecasts from the current state alone.} Each point compares predicted and observed paired half-differences $\Delta_1$ on held-out sources under structured interventions: pure learned axes (blue circles) and mixtures or noise-added tangents (orange triangles); dashed lines mark equality. Ouro and Huginn use 128 WikiText sources each; ARLoop uses 256 WikiText sources at the revised token-0 site (Section~\ref{sec:history}). Vertical scales reflect model-specific write magnitudes.}
\label{fig:blind}
\end{figure*}

\subsection{Prospective forecasting across structured, independent, and multi-scale regimes}
\pdfbookmark[1]{Prospective forecasting across structured, independent, and multi-scale regimes}{bm-generalize}

We first evaluate Ouro and Huginn at their fifth pass through the recurrent core, anchoring each sequence at the largest absolute entry of the target column within the first 12 tokens and holding that anchor fixed across continuations. A 16-source pilot selects the largest mean absolute writer at that site, recovering Ouro's primary writer (unit 5410, block 23) and selecting Huginn's primary writer (unit 14635, core block 4). Accuracy is measured by aggregate relative error $\sum|\widehat\Delta-\Delta|/\sum|\Delta|$ across sources and interventions (Table~\ref{tab:blind}).

Under four structured edits per sequence aligned wholly or partly with $\Phi$, the initial-state predictor explains 96.7\% and 92.1\% of the variance in $\Delta_1$ across 128 held-out WikiText sources in Ouro and Huginn, respectively, achieving 15.6\% and 9.0\% relative error compared with over 99\% for state-PCA projections of identical dimension (Figure~\ref{fig:blind}a,b; Table~\ref{tab:blind}). The two models rely differently on state conditioning: fixed average slopes already explain 87.1\% of variance in Huginn (21.6\% relative error) but fail severely in Ouro (78.1\% error), and after partialing out the two edit projections from both predictions and observations, residual $R^2$ remains 0.933 in Ouro versus 0.391 in Huginn. Over a random 256/256 partition of 512 new WikiText articles, finite-pool split-conformal intervals constructed from the frozen predictor simultaneously cover all eight structured responses across both models on 240 of 256 held-out sources, with zero sign errors in Ouro and one in Huginn among intervals excluding zero (Appendix~\ref{app:coverage}).

\begin{table}[!t]
\centering
\caption{\textbf{Next-call write forecast error across methods.} Aggregate relative error $\sum|\widehat\Delta-\Delta|/\sum|\Delta|$ (\%) on held-out structured interventions using 96 discovery sources per checkpoint. State PCA uses two principal components of centered training rows with the same kernel weights. The bottom reference row uses the held-out text's unedited future derivative. ARLoop uses the revised token-0 site (Section~\ref{sec:history}).}
\label{tab:blind}
\tabletype
\begin{tabular*}{\linewidth}{@{\extracolsep{\fill}}lrrr@{}}
\toprule
\thd{Predictor} & \thd{Ouro} & \thd{Huginn} & \thd{ARLoop}\\
\midrule
State PCA & 99.8 & 99.1 &100.0\\
Fixed slopes &78.1 &21.6 &19.4\\
\rowcolor{refrow}Conditional slopes &15.6&9.0&12.6\\
\midrule
Reference derivative &1.84&0.53&0.49\\
\bottomrule
\end{tabular*}
\end{table}

\paragraph{Boundary 1: Independent edit directions and domain shift.}
Because the primary interventions deliberately excite the learned basis $\Phi$, we freeze the predictor and evaluate 192 held-out FineWeb documents using three basis-independent starting directions---a dense Gaussian vector, an eight-coordinate sparse vector, and a difference from another training row---rescaled to match displacement at 0.2\% of row norm. Under this combined domain and geometric shift, relative error increases to 42.3\% in Ouro and 22.7\% in Huginn (Appendix Table~\ref{tab:stress}). Although both still outperform fixed slopes and state PCA, Ouro's simultaneous upper bound (52.8\%) misses our prespecified 50\% tolerance. Controls on random units in the same layer confirm that ordinary units also retain large fractional gradient norms after null-space projection (medians 98\% and 86\%), but with negligible absolute response scales ($6.4\times10^{-4}$ and $1.1\times10^{-5}$, vs.\ 37.41 and 0.0482 for the selected writers; Appendix~\ref{app:training}).

\paragraph{Boundary 2: Scale mismatch and rectifier inactivity in Parcae.}
Applying the identical pipeline directly to Parcae's primary Ch1264 writer (unit 657, block 8) exposes an instructive regime failure: despite getting the sign right on 500 of 512 interventions (97.7\%), the original predictor collapses to $R^2=-2.35$ (54.05\% relative error). Diagnosis traces the breakdown to extreme radius heterogeneity: on the 11 of 128 sources whose anchor falls beyond token 0, the available background radius $R_\perp$ is roughly $8\times$ larger than at token 0 (training medians 15,367 vs.\ 1,956), causing Euclidean slopes fitted predominantly to short rows to overshoot massively when multiplied by long-row displacements. Stratifying the training set across the largest radius gap and fitting slopes per unit angle within each stratum resolves the mismatch on 166 previously unused sources, cutting relative error from 94.5\% under the original fit to 0.63\% (Appendix Figure~\ref{fig:radius}) and matching a nearest-neighbor estimator in angular units---though token-0 position and radius induce the identical partition here. A second nonlinearity boundary appears once we guard nonpositive current preactivations with a zero-response rule (prompted by complete inactivity at token 4 on WikiText): at token 4 on 128 FineWeb inputs, unit 657 stays inactive across all edits on 123 inputs (simultaneous lower bound 92.2\%, missing our predeclared 95\% inactivity threshold), showing that local slopes govern writes only once a squared-ReLU unit enters its active region (Appendix~\ref{app:partransfer}).

\subsection{Architecture-specific upstream relay pathways}
\pdfbookmark[1]{Architecture-specific upstream relay pathways}{bm-unit}
\label{sec:route}

\begin{figure*}[!t]
\centering
\includegraphics[width=\textwidth]{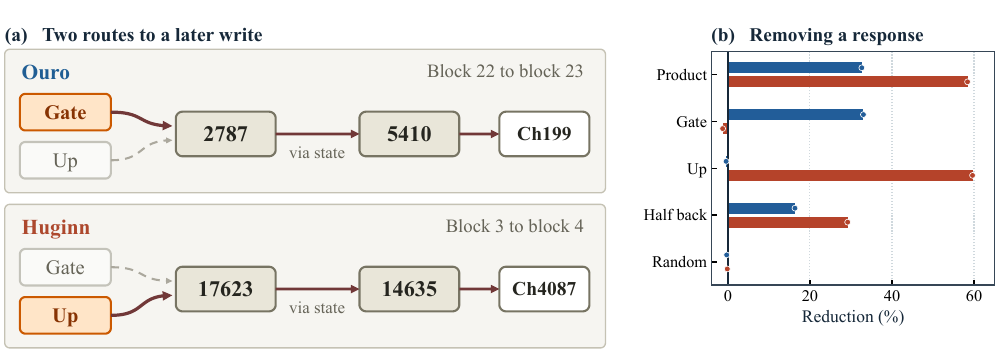}
\caption{\textbf{Different SwiGLU factors transmit the hidden perturbation across architectures.} (a) In loop 6, an upstream relay unit one physical block before the primary writer routes the initially invisible background difference back through the residual stream (solid edges mark the predicted dominant factor; dashed edges mark the minor factor). (b) Fractional reduction in summed absolute paired responses across 128 held-out sources (blue: Ouro; red: Huginn) when locking the whole relay product, locking only its gate or up factor, restoring half the product change, or applying a norm-matched random permutation.}
\label{fig:route}
\end{figure*}

An upstream MLP unit one physical block earlier routes the initially invisible loop-5 background edit back into the shared writer at loop 6, with Ouro and Huginn transmitting that signal through opposite SwiGLU factors. Differentiating an intermediate SwiGLU product $p=\operatorname{SiLU}(g)u$ along the first edit direction decomposes the first-order contribution removed by locking $p$ to its unedited value into two testable factor terms:
\begin{equation}
 \frac{\partial y}{\partial p}
 \big[u\operatorname{SiLU}'(g)\dot g + \operatorname{SiLU}(g)\dot u\big].
 \label{eq:relay}
\end{equation}
Because freezing either $g$ or $u$ individually while letting every other unit evolve freely yields distinct causal predictions, we rank candidate relay units outside the writer's physical block on the 96 discovery sources (Appendix~\ref{app:relay}). In both Ouro and Huginn, the top-ranked relay sits exactly one physical block before the writer, yet the two architectures are predicted to use opposite SwiGLU factors: Ouro's upstream relay (unit 2787, block 22) should transmit predominantly through its \emph{gate} (predicted full-product attenuation 31.6\%), whereas Huginn's relay (unit 17623, core block 3) should transmit through its \emph{up-projection} (predicted attenuation 55.9\%).

Prospective interventions on 128 held-out sources confirm both predictions quantitatively (Figure~\ref{fig:route}). Replacing the chosen relay product with its unedited value at the anchor alone shrinks the aggregate paired write response by 32.6\% in Ouro (attenuating 128/128 inputs) and 58.4\% in Huginn (127/128 inputs). Locking only the predicted factor accounts for the entire effect, yielding 33.0\% attenuation via the gate in Ouro and 59.6\% via the up-projection in Huginn, whereas locking the non-predicted factor shifts magnitude by less than 1.3\% in either model and displacement-matched random permutations change responses by under 0.3\%. Both architectures thus route initially unobserved background differences back into the same physical writer, but through complementary nonlinear pathways.

\section{Explicit Residual History and Full-Matrix Winner Sensitivity in ARLoop}
\pdfbookmark[0]{Explicit Residual History and Full-Matrix Winner Sensitivity in ARLoop}{bm-history}
\label{sec:history}

Predicting a large change in a single signed write does not automatically predict a change in the full-matrix winning channel. Returning to ARLoop's opening paradox (Figure~\ref{fig:start}) shows why: we first transfer our write predictor to ARLoop's routed partial residual (Section~\ref{sec:arloop-pos}), then exploit its explicit history to construct an exact block-level counterfactual (Section~\ref{sec:arloop-hist}) and decode how a single unit's near-cancelling writes to two rivals make winner selection hinge on a narrow residual margin (Section~\ref{sec:arloop-margin}). ARLoop executes 24 shared physical blocks across three loops with depth-specific routing parameters; at block 2, a large Ch19 write emerges in loops 1 and 3 but nearly disappears in loop 2, allowing us to study both routing-driven re-emergence and full-matrix competition.

\subsection{Routing-driven write return at token 0}
\pdfbookmark[1]{Routing-driven write return at token 0}{bm-position}
\label{sec:arloop-pos}

ARLoop feeds each MLP a depth-routed weighted sum of committed residual records and a running partial residual, adding the MLP output back into the partial. Choosing the right anchor token is essential for transferring our write predictor. An initial forecast that anchored each text at the largest Ch19 MLP input in loop 2 appeared strong in aggregate ($R^2=0.949$ on 128 texts), but masked a severe failure: on 102 of 128 sequences that position missed loop 3's actual Ch19 peak, and relative error across those 102 texts exceeded 1,100\% while a handful of large responses dominated the pooled $R^2$.

Because loop 3's global peak fell at token 0 on all 128 texts, we froze the anchor at token 0, calibrated the edit angle to the future training write scale, and evaluated the revision prospectively on 256 new WikiText sources (Appendix~\ref{app:history}). On this held-out cohort, Ch19 wins globally at token 0 on 251 of 256 sequences, and the median absolute write of the primary Ch19 writer (unit 2842, block 2) jumps from 0.110 in loop 2 to 118.71 in loop 3. Transplanting only loop 2's MLP depth query and scoring gain into loop 3 collapses that median from 118.71 down to 2.10, confirming that depth-dependent routing accounts for the bulk of the write's return. At this revised token-0 site, Eq.~\eqref{eq:predict} reaches $R^2=0.982$ and 12.6\% relative error, again decisively beating state PCA (100.0\%) and fixed slopes (19.4\%; Figure~\ref{fig:blind}c, Table~\ref{tab:blind}). Two boundaries mirror Section~\ref{sec:response}: the same procedure fails to beat fixed slopes from loop 1 to loop 2, and switching to basis-independent directions on 128 new sources raises loop-2$\to$3 error to 67.0\%.

\subsection{Exact history-separation counterfactuals under identical MLP computation}
\pdfbookmark[1]{Exact history-separation counterfactuals under identical MLP computation}{bm-history-pair}
\label{sec:arloop-hist}

ARLoop's explicit history $\mathcal H$ permits a stronger indistinguishability test than is possible in a single-stream model: matching not merely one writer's read, but the \emph{entire} input and output of the current MLP block. Let $a,b\in\R^d$ denote two committed historical residual vectors at token 0 to which the loop-2 block-2 router assigns weights $\alpha$ and $\beta$. Forming their weighted center $m=(\alpha a+\beta b)/(\alpha+\beta)$ and separation $d_0=a-b$, we rotate the component of $d_0$ orthogonal to $m$, the router's gain-weighted scoring direction, and the Ch19 axis by opposite angles $\pm\theta$ to obtain $d_\pm$, then reconstruct
\begin{equation}
 a_\pm = m + \frac{\beta d_\pm}{\alpha+\beta},
 \qquad
 b_\pm = m - \frac{\alpha d_\pm}{\alpha+\beta}.
 \label{eq:history}
\end{equation}
By construction, both edited records preserve their original Euclidean norms and router scores, leaving the routing weights and the weighted sum $\alpha a_\pm + \beta b_\pm$ exact invariants (Appendix~\ref{app:history}). Leaving the running partial residual untouched guarantees that both arms feed the exact same matrix into the loop-2 block-2 MLP, while later depth routers can still attend to $a_\pm$ and $b_\pm$ separately.

Evaluated prospectively on 320 new WikiText sources in FP64, the two post-MLP partial residual matrices agree entrywise to within $2.1\times10^{-15}$. One loop later, however, unit 2842's Ch19 write diverges by a median absolute half-difference of 11.85 along the first learned history-separation direction---over $60\times$ larger than the 0.195 median observed along a matched random direction. Restoring the unedited history records immediately after the matched block eliminates the divergence (maximum half-difference below $1.2\times10^{-13}$), whereas delaying restoration until after block-13 attention leaves a median half-difference of 11.55, confirming that intermediate routers have already transcribed the hidden history separation into the active state. Substituting history-separation projections for row projections in Eq.~\eqref{eq:predict} yields $R^2=0.988$ across the four history interventions (with fixed slopes alone already achieving 0.984, showing that most predictable variance here lies in the shared separation geometry and dose).

\subsection{Dual-edge cancellation, margin prediction, and precision limits}
\pdfbookmark[1]{Dual-edge cancellation, margin prediction, and precision limits}{bm-margin}
\label{sec:arloop-margin}

\begin{figure*}[!t]
\centering
\includegraphics[width=\textwidth]{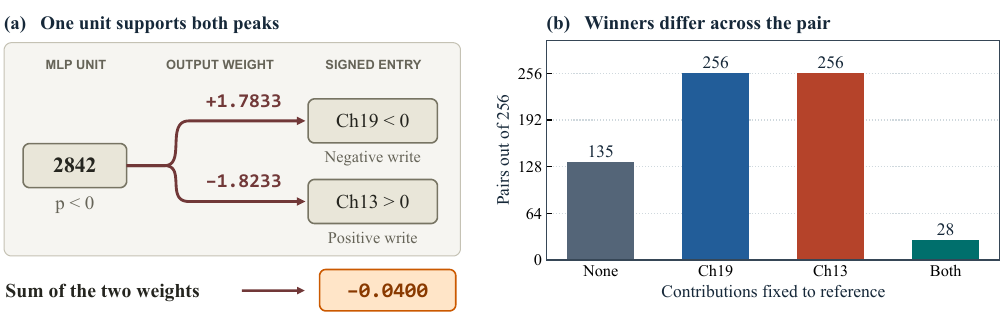}
\caption{\textbf{Freezing either output edge of unit 2842 breaks cancellation and doubles winner switches.} (a) At loop-3 block 2, a single negative unit product amplifies a negative Ch19 entry and a positive Ch13 entry through oppositely signed output weights ($+1.7833$ and $-1.8233$; sum $-0.0400$). (b) Count of FineWeb pairs (out of 256) where the two history arms yield different full-matrix global winners. Fixing either edge individually to its unedited reference value forces switches on all 256 pairs, whereas fixing both removes 107 of the 135 switches without introducing new ones.}
\label{fig:balance}
\end{figure*}

Along the first history direction, the two arms produce different full-matrix winners on 181 of the 320 WikiText sources, always contesting Ch19 against Ch13. Using this observation to lock a prospective test on 256 previously unused FineWeb documents, we predict each arm's global winner from the sign of the two-rival margin
\begin{equation}
 M = |H[0,19]| - |H[0,13]|,
 \label{eq:winning}
\end{equation}
and subsequently scan every token and channel. Across all 256 FineWeb pairs, Ch19 and Ch13 contain the true global winner in both arms, and the history edit flips the global winner between arms on 135 pairs. (Unlike Section~\ref{sec:competition}'s unedited block-to-block handoff, this test compares two controlled histories at the same loop-3 site.)

\begin{figure*}[!t]
\centering
\includegraphics[width=\textwidth]{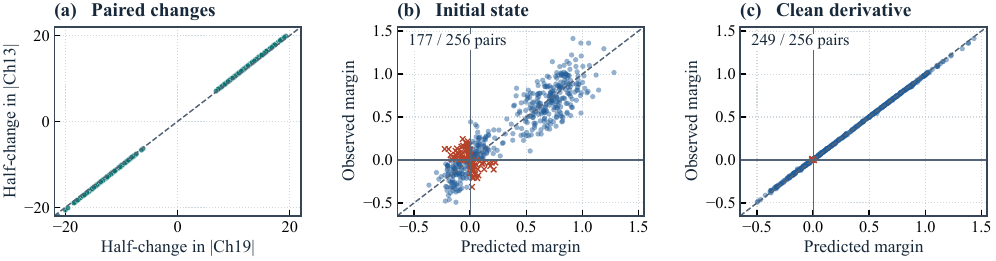}
\caption{\textbf{Forecasting the sign of a narrow cancellation margin on 256 FineWeb pairs.} (a) Paired magnitude half-changes in $|\mathrm{Ch19}|$ and $|\mathrm{Ch13}|$ move in lockstep on every pair. (b,c) Predicted versus observed margins for each arm (crosses indicate sign errors; counts require both arms' global winners to be predicted accurately on the same text). Panel (b) uses only loop-2 initial state; panel (c) additionally evaluates one unedited continuation and its directional derivative.}
\label{fig:winner}
\end{figure*}

Intervening on unit 2842 uncovers a striking cancellation mechanism: locking unit 2842's write into Ch19 at its unedited reference value causes the global winner to switch on \emph{all 256 pairs} rather than suppressing switches. Writing $h_c = h_c^{\setminus i} + w_c p$ for unit $i=2842$'s product $p$ and the combined remainder $h_c^{\setminus i}$, and noting that Ch19 is negative while Ch13 is positive across all 256 pairs, the margin simplifies to
\begin{equation}
 M = -\big(h_{19}^{\setminus i} + h_{13}^{\setminus i}\big) - (w_{19} + w_{13})p.
 \label{eq:balance}
\end{equation}
Because the two output weights are $+1.7833$ and $-1.8233$, their sum $w_{19}+w_{13}=-0.0400$ nearly cancels: even as unit 2842 drives large parallel magnitude shifts in both channels (median half-changes 12.30 in $|\mathrm{Ch19}|$ and 12.66 in $|\mathrm{Ch13}|$; Figure~\ref{fig:winner}a), their difference moves by a median of only 0.36. Freezing one edge destroys this cancellation and exposes the full $\approx 1.8\,|p|$ swing. This equation predicts that freezing only the Ch13 edge should likewise force nearly universal switching, whereas freezing \emph{both} edges should suppress switches. Follow-up runs on the same 256 pairs confirm both predictions cleanly: locking only Ch13 again triggers 256/256 switches, while locking both edges drops switches to 28/256---identical to locking every output of unit 2842 (Figure~\ref{fig:balance}).

\paragraph{Information budgets and numerical precision.}
Because the winning margin is nearly $35\times$ smaller than the individual channel shifts, predicting exact winners imposes a far stricter precision requirement than forecasting unit 2842's write (Appendix~\ref{app:coverage}). A compact initial-state model trained on WikiText recovers both global winners on 177 of 256 FineWeb pairs, failing to beat a simple dose threshold reliably on switch accuracy (Figure~\ref{fig:winner}b). By contrast, a reference forecast permitted one unedited loop-3 evaluation and its directional derivative---extrapolating $M(0)\pm\theta M'(0)$---recovers both winners on 249 of 256 pairs (Figure~\ref{fig:winner}c), isolating the exact gap between initial-state observability and clean-trajectory linearization. At such narrow margins, floating-point precision also alters discrete outcomes: replaying the original ARLoop modules in FP32 reproduces all 256 double-precision winner pairs, whereas the released BF16 execution incurs exact maximum ties in at least one arm on 152 of 256 pairs (despite agreeing within 2.32\% on continuous unit responses), limiting the exact counts in Figures~\ref{fig:balance} and~\ref{fig:winner} to higher-precision evaluation.

\section{Partial State Restoration and Downstream Distribution Compatibility}
\pdfbookmark[0]{Partial State Restoration and Downstream Distribution Compatibility}{bm-function}
\label{sec:function}

The dual-edge cancellation in Section~\ref{sec:history} shows that holding one coordinate fixed can destabilize a margin when two coordinates co-vary tightly. We now ask whether an analogous cancellation governs the \emph{next-token distributions} that later tokens compute from a residual vector---and derive a quantitative criterion predicting when restoring a single perturbed coordinate in isolation makes downstream predictions strictly worse.

\subsection{Decoupling dominance rank from functional tolerance}
\pdfbookmark[1]{Decoupling dominance rank from functional tolerance}{bm-decouple}
\label{sec:decouple}

Prior to deriving our local theory, three finite-amplitude interventions in Ouro-1.4B Base establish that a channel's dominance rank is a poor proxy for functional health (Appendix~\ref{app:delayed}):
\begin{itemize}
\item \textbf{Two-level template sufficiency.} After erasing the full Ch199 column before loop-2 normalization and allowing one loop of reconstruction, erasing the column a second time adds 3.598 nats/token to loop-8 negative log-likelihood (NLL) relative to letting reconstruction pass. Replacing the rebuilt column with a crude two-level constant template (one fixed scalar at the clean peak token, another elsewhere) adds only 0.0072 nats/token (Appendix Table~\ref{tab:pulses}).
\item \textbf{Higher dominance with worse predictions.} Under a paired loop-4 sign intervention that preserves row norm and all entry magnitudes while flipping only Ch199's sign, the negative arm increases Ch199's loop-end win count from 113 to all 128 inputs yet degrades loop-8 NLL on 127 of 128 sequences (Appendix Figure~\ref{fig:sign}).
\item \textbf{Delayed reversal and single-direction background transfer.} After loop-3 erasure, silencing a damage-recruited unit (unit 3069 in loop-4 block 1) initially moves Ch199 closer to its clean value and \emph{reduces} loop-4 suffix NLL ($-0.176$ nats/token on 63/64 texts), yet reverses to a cost by loop 5 ($+0.270$) and hurts every sequence by loop 8 ($+0.913$; Appendix Table~\ref{tab:timecost}). Transferring a single learned background projection within the anchor row at loop 4---while keeping the entire Ch199 column and global peak identical---recovers this delayed benefit across text loss and raises erased, silenced ARC-Easy accuracy from 91 to 117 of 192 items (vs.\ 98/192 under matched random edits, though intact Ouro accuracy declines from 509 to 496 of 546 between loops 4 and 8; Appendix~\ref{app:delayed}).
\end{itemize}
Together, these results show that downstream computation evaluates a dominant coordinate jointly with its surrounding state rather than in isolation.

\subsection{A local Fisher covariance criterion for partial restoration}
\pdfbookmark[1]{A local Fisher covariance criterion for partial restoration}{bm-patch}

\begin{figure*}[!t]
\centering
\includegraphics[width=\textwidth]{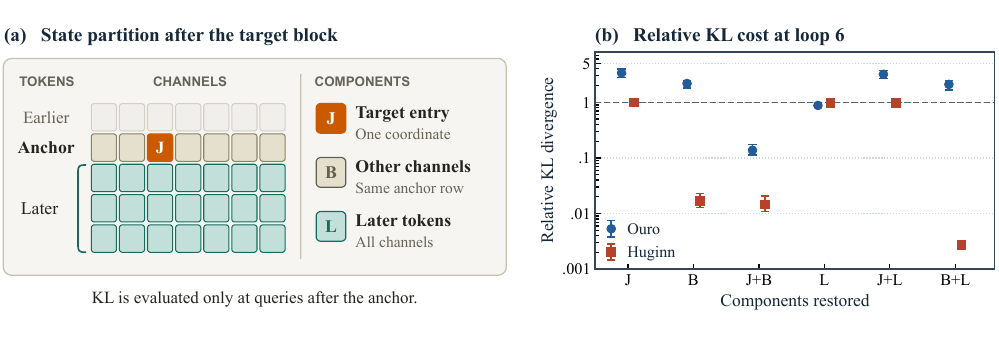}
\caption{\textbf{Restoring the target coordinate alone can worsen downstream predictions.} (a) Immediately after the target MLP block, we partition the state difference induced by blocking the upstream relay into target entry ($J$), anchor-row background channels ($B$), and strictly later token rows ($L$), evaluating next-token distributions only at strictly later queries. (b) Mean symmetric KL divergence to the unblocked distribution normalized by the unpatched divergence at loop 6 (lower is better; dashed line marks no restoration). Bars show family-adjusted source-bootstrap bounds (Appendix~\ref{app:patch}).}
\label{fig:patch}
\end{figure*}

A $3\times 3$ local Fisher logit-covariance matrix determines exactly when restoring a perturbed coordinate in isolation breaks cross-component cancellation and increases downstream KL divergence. To derive and test this condition, we return to the paired edits of Section~\ref{sec:route}. For each edited arm separately, we treat the continuation with its upstream relay product free to respond as the reference prediction and compare it against the continuation with that relay product held at its unedited value, measuring discrepancy by the mean symmetric KL divergence across next-token distributions at queries strictly after the anchor (averaging across the two arms only after computing each arm's divergence). Because the relay unit lies one block before the measured block, attention inside the measured block can already have propagated differences to later tokens. Immediately after the measured block's MLP, we partition the state discrepancy into three disjoint groups (Figure~\ref{fig:patch}a): the target entry ($J$), the remaining background channels of the anchor row ($B$), and strictly later token rows ($L$).

A small perturbation to the upstream relay product arrives at this cut as a state displacement $w$ per unit product change. Let $\psi_i$ denote the resulting first-order logit response induced by the portion of $w$ in partition $i\in\{J,B,L\}$, and let $\pi_q$ denote the unedited next-token distribution at later query $q$. We define the $3\times 3$ local Fisher logit-covariance matrix
\begin{equation}
 \Sigma_{ij} = \tfrac12\,\E_q\big[\operatorname{Cov}_{v\sim\pi_q}(\psi_{i,q,v},\,\psi_{j,q,v})\big],
 \label{eq:fisher}
\end{equation}
where $v$ ranges over vocabulary items. Because centering by $\pi_q$ removes any constant logit shift, $\Sigma_{ij}$ directly measures whether pathways $i$ and $j$ push output probabilities toward the same tokens ($\Sigma_{ij}>0$) or cancel one another ($\Sigma_{ij}<0$).

Let $\mu\in\{0,1\}^3$ indicate which partitions remain \emph{unrestored} after a partial patch ($\mu=\mathbf 1$ denotes no restoration). By the local quadratic expansion of symmetric KL divergence \citep{martens2020natural}, the ratio of patched to unpatched discrepancy obeys
\begin{equation}
 \frac{D_\mu}{D_{\rm blocked}} \;\longrightarrow\; \frac{\mu^\top \Sigma \mu}{\mathbf 1^\top \Sigma \mathbf 1}
 \label{eq:cost}
\end{equation}
in the small-dose limit whenever $\mathbf 1^\top \Sigma \mathbf 1 > 0$, with the scalar magnitude of the upstream relay response cancelling identically (Appendix~\ref{app:patch}). Comparing $\mu=(0,1,1)^\top$ (restoring only $J$) against $\mu=\mathbf 1$ yields an exact necessary and sufficient condition under which repairing coordinate $J$ in isolation \emph{increases} distributional error:
\begin{equation}
 \Sigma_{JJ} + 2\Sigma_{JB} + 2\Sigma_{JL} < 0.
 \label{eq:harm}
\end{equation}
Whenever coordinate $J$'s downstream logit effect strongly opposes the changes carried by its background partners ($B$ or $L$), restoring $J$ alone breaks cancellation and drives the output distribution further from the reference than leaving $J$ unpatched.

\subsection{Opposing restoration profiles in Ouro and Huginn}
\pdfbookmark[1]{Opposing restoration profiles in Ouro and Huginn}{bm-harm}

We evaluate $\Sigma$ along the unedited trajectory of 128 held-out texts before executing any finite restoration patches. The two architectures yield opposite local geometries: at loop 6, the median cross-cosine $\Sigma_{JB}/\sqrt{\Sigma_{JJ}\Sigma_{BB}}$ is $-0.770$ in Ouro (strong negative cancellation between Ch199 and its row background) versus $+0.017$ in Huginn (near orthogonality). Equation~\eqref{eq:cost} therefore predicts contrasting restoration outcomes: in Ouro, restoring $J$ or $B$ alone should increase aggregate KL discrepancy, whereas in Huginn, restoring $B$ alone should eliminate over 90\% of the discrepancy.

Finite patch interventions confirm both predictions in full (Figure~\ref{fig:patch}b). In Ouro, restoring only the unblocked coordinate $J$ increases symmetric KL relative to doing nothing on \emph{all 128 of 128} held-out inputs (tripling aggregate discrepancy to $3.38\times$); restoring $B$ alone also increases aggregate discrepancy (worsening 61/128 inputs), whereas restoring $J$ and $B$ jointly reduces discrepancy to 13.8\%. In Huginn, by contrast, restoring $B$ alone leaves just 1.67\% of the discrepancy. Across all six partial restoration masks, Eq.~\eqref{eq:cost} predicts relative KL costs with only 5.6\% error in Ouro and 5.8\% in Huginn at loop 6 (and 6.6\% and 1.5\% at loop 8; Table~\ref{tab:cost}). Dropping off-diagonal cross-terms (diagonal $\Sigma$) leaves Huginn nearly unaffected (5.9\%) but explodes Ouro's error to 76.1\%, confirming that cross-component cancellation drives the failure of isolated patching.

\begin{table}[!t]
\centering
\caption{\textbf{Forecast accuracy for partial-restoration KL costs.} Relative cost errors (\%) across six partial masks on 128 held-out sources, weighted by each text's unpatched divergence (loops 6 and 8). Full $\Sigma$ includes off-diagonal Fisher cross-terms; the bottom row evaluates direct forecasts of absolute KL without observed scaling.}
\label{tab:cost}
\tabletype
\begin{tabular*}{\linewidth}{@{\extracolsep{\fill}}lrrrr@{}}
\toprule
&\multicolumn{2}{c}{\thd{Ouro}}&\multicolumn{2}{c}{\thd{Huginn}}\\
\cmidrule(lr){2-3}\cmidrule(lr){4-5}
\thd{Predictor} & 6 & 8 & 6 & 8\\
\midrule
Residual energy &78.9&90.2&13.5&31.2\\
Diagonal of $\Sigma$ &76.1&53.1&5.9&20.8\\
\rowcolor{refrow}Full $\Sigma$ &5.6&6.6&5.8&1.5\\
\midrule
Absolute KL &10.4&15.6&66.4&2.8\\
\bottomrule
\end{tabular*}
\end{table}

Two boundaries clarify the scope of this result. First, the unpatched divergences in this small-dose verification are intentionally tiny ($2.72\times10^{-7}$ nats in Ouro and $2.57\times10^{-4}$ nats in Huginn): operating in the perturbative regime provides a quantitative test of Eqs.~\eqref{eq:cost}--\eqref{eq:harm} for local distributional fidelity (not downstream task accuracy) without conflating sign errors with higher-order curvature, while finite-scale functional effects are established in Section~\ref{sec:decouple} and Appendix~\ref{app:delayed}. Second, predicting \emph{which components belong together} holds over a wider dose range than predicting absolute discrepancy magnitude: in Huginn at loop 6, absolute KL prediction errs by 66.4\% even as relative cost ratios hit 5.8\% (Table~\ref{tab:cost}); shrinking the loop-6 edit dose sixteenfold on a 32-text diagnostic subset reduces that absolute error to 2.8\%.

\section{Horizon Limits of Linearization and Non-Closure of Exact Local Encodings}
\pdfbookmark[0]{Horizon Limits of Linearization and Non-Closure of Exact Local Encodings}{bm-horizon}
\label{sec:time}

A closed reduced-order description of a recurrent system must not only predict a single future readout, but also predict how its own reduced variables evolve over subsequent passes \citep{horstmeyer2016lumpability,brunton2015koopman}. Our write forecasts in Sections~\ref{sec:response}--\ref{sec:history} read the edited pair at a single cut, while the margin reference and restoration forecasts in Sections~\ref{sec:history}--\ref{sec:function} evaluate derivatives along an unedited continuation. We now test how far a single measured return generalizes across loops and establish an exact structural separation between encoding one operation and closing the dynamics.

\subsection{Decay, rotation, and failure of frozen single-return updates}
\pdfbookmark[1]{Decay, rotation, and failure of frozen single-return updates}{bm-linearize}

\begin{figure*}[!t]
\centering
\includegraphics[width=.98\textwidth]{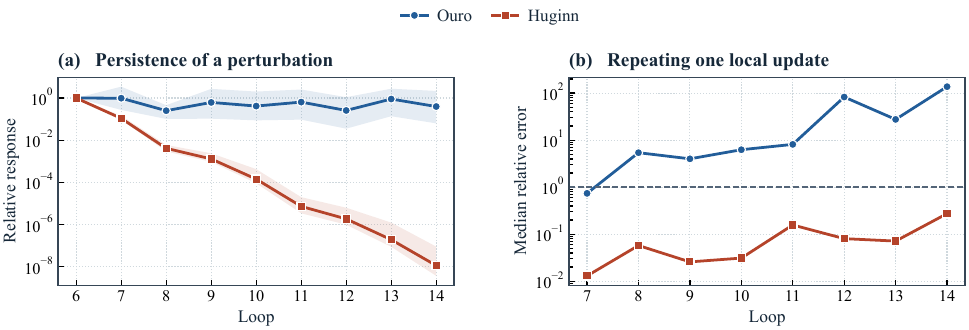}
\caption{\textbf{Rapidly decaying perturbations are easier to track with a frozen update than persistent ones.} (a) Norm of the two-axis response vector divided by its loop-6 value under common-angle interventions across 128 WikiText inputs (lines show medians; bands show 10th--90th percentiles). (b) Median relative error of repeating one measured single-return four-dimensional Arnoldi update starting at loop 5 across 128 FineWeb sources (dashed line marks the zero-prediction baseline; step 1 is omitted because it matches to first order by construction).}
\label{fig:memory}
\end{figure*}

For a fixed starting state, stacking the projected gradients $(\mathbf g_k^\perp)^\top$ of successive calls as rows spans every direction detectable to first order over the horizon. Because adding rows can only preserve or increase algebraic rank, practical predictability under a finite error budget hinges on whether later calls remain strong along new directions. On 74 of 96 Huginn discovery states, a rank-one approximation captures 99\% of the squared gradient energy across the next eight calls, whereas normalizing each row to unit length yields zero such states---showing that Huginn's sensitivity direction continuously rotates as its amplitude decays. In Ouro, where perturbations persist strongly, the corresponding counts are only 6 and 0 of 96 states, even before accounting for cross-text variation \citep{zahm2018gradient,otto2022reduction}.

Prospective interventions at a common angular dose (0.0046 radians on both axes across 128 WikiText inputs) confirm this persistence contrast across and beyond the training horizon (Figure~\ref{fig:memory}a): by loop 9, median response norms retain fractions 0.621 of their loop-6 magnitude in Ouro versus 0.0013 in Huginn; by loop 14, they retain fractions 0.396 in Ouro versus $1.13\times10^{-8}$ in Huginn.

To test whether a single measured loop return can extrapolate forward, we compute the source-specific Jacobian $A_0$ of one unedited return at the anchor row and the next-write gradient $\mathbf g_1$, then build a four-dimensional Krylov--Arnoldi linear recurrence from the first four vectors generated by $A_0^\top$ acting on $\mathbf g_1$ \citep{arnoldi1951}. Each edit carries only four dynamic coordinates, matching the full frozen linear model exactly through step 4; we evaluate step 6 on 128 FineWeb sources (Figure~\ref{fig:memory}b). Huginn achieves a median relative error of 15.7\%, whereas Ouro explodes to 814\%---and removing dimensionality reduction entirely by propagating all 2,048 coordinates of the frozen linear model still yields 830\% error in Ouro. Thus Ouro's failure stems not from low-dimensional compression, but from repeatedly applying a local operator measured at an obsolete operating point. Huginn's low median error also carries an important caveat: because its median signal norm at step 6 is tiny ($2.65\times10^{-8}$), summing errors before dividing raises aggregate error to 96.1\% due to a small number of larger responses that linearize poorly.

This contrast is regime-dependent rather than an intrinsic architectural ordering. Fixing the anchor at token 4 across 64 additional FineWeb texts reverses which model clears a 50\% error threshold: Ouro succeeds on 38 of 64 texts versus only 9 in Huginn (compared with 0 and 61 at their respective peak tokens). Isolating finite-response propagation from local readout along the unedited trajectory further confirms that in both architectures, freezing propagation across operating points is far more disruptive on typical sources than freezing the unit's local readout (Appendix Table~\ref{tab:time-shift}).

\subsection{Exact single-branch encoding does not imply dynamical closure}
\pdfbookmark[1]{Exact single-branch encoding does not imply dynamical closure}{bm-closure}
\label{sec:closure-main}

The gap between predicting one write and advancing a closed state appears even across two consecutive sublayers of a single block. Consider Ouro-1.4B Base at the first token of loop-6 block 1 ($d=2{,}048$, target $J=199$), where causal masking restricts attention to a single visible key so that pre-normalization attention is linear. Letting $\Gamma_0,\Gamma_1,\Gamma_2$ and $\epsilon_0,\epsilon_1,\epsilon_2>0$ denote the loop-end, attention-input, and branch-output RMSNorm gains and stabilizers, and writing $W_{\rm eff}=W_O W_V\Gamma_1$ (with value replication), the attention residual addition is
\begin{equation}
 a(h) = \frac{\sqrt{d}\,\Gamma_2 W_{\rm eff}h}{\sqrt{\norm{W_{\rm eff}h}^2 + \epsilon_2\norm{h}^2 + d\epsilon_1\epsilon_2}}.
 \label{eq:attention}
\end{equation}
Assuming $\Gamma_0$ is invertible, varying the signed target dose $t\in\R$ while holding the gain-corrected row norm $K=\norm{\Gamma_0^{-1}h}$ fixed defines the state family
\begin{equation}
 h = \varrho(te + Tw),
 \qquad \varrho = K / \sqrt{1 + t^2/\gamma^2},
 \label{eq:family}
\end{equation}
where $e$ is the $J$-th basis vector, $\gamma=(\Gamma_0)_{JJ}$, $T$ removes column $J$ from $\Gamma_0$, and $w\in S^{d-2}$ is the gain-corrected background unit direction. Defining $m=W_{\rm eff}e$, $U_T=W_{\rm eff}T$, $b=U_T^\top e$, $\ell_w=U_T^\top m$, and $C=U_T^\top U_T+\epsilon_2 T^\top T$, exactly three scalar measurements of $w$,
\begin{equation}
 \beta = b^\top w,\qquad \lambda = \ell_w^\top w,\qquad \xi = w^\top C w,
 \label{eq:stats}
\end{equation}
determine the entire attention write curve at coordinate $J$:
\begin{equation}
 a_J(t) = \sqrt{d}\,(\Gamma_2)_{JJ}\,
 \frac{m_J t + \beta}{\sqrt{\alpha t^2 + 2\lambda t + \xi + \omega}},
 \label{eq:response}
\end{equation}
with $\omega=d\epsilon_1\epsilon_2/K^2$ and $\alpha=\norm{m}^2+\epsilon_2+\omega/\gamma^2$.

\begin{theorem}[Encoding an attention response]
\label{thm:readout}
Fix $K>0$, set $n=d-1$, and allow all $w\in S^{n-1}$. Suppose $m_J(\Gamma_2)_{JJ}\ne 0$, and let $\Psi(w)=(\beta,\lambda,\xi)$ denote the triple in Eq.~\eqref{eq:stats}. If the differential of $\Psi$ on $S^{n-1}$ has rank three at some point, then three real numbers are necessary and sufficient for any continuous encoder of the complete curve $t\mapsto a_J(t)$ in Eq.~\eqref{eq:response}. Conversely, if the Krylov matrix $[b, Cb, \ldots, C^{n-1}b]$ has rank $n$, then any fixed linear map $w\mapsto Lw$ from which a (possibly nonlinear) decoder can recover the entire curve must have full rank $n$.
\end{theorem}

Theorem~\ref{thm:readout} (proved in Appendix~\ref{app:proof}) establishes a sharp tension between nonlinear and linear state summaries: encoding the exact response curve before the dose is known requires only \emph{three} continuous nonlinear measurements, yet forces any fixed linear projection of $w$ to preserve all $n=2{,}047$ background dimensions. Using exact dyadic representations of Ouro-1.4B Base's public weights reduced modulo two primes (65,521 and 65,519; Appendix Table~\ref{tab:certificate}), we certify both rank conditions exactly. On 1,024 archived first-token states, the corresponding affine-over-square-root curve under pre-normalization scaling by $\rho$ (Appendix~\ref{app:proof}) predicts 17 interior zero crossings and 289 interior maxima that match direct FP64 operator evaluations within $1.7\times10^{-14}$ across all 9,110 readings, while adding a second visible token breaks the one-token functional form on 769 of 1,024 causal states (Appendix~\ref{sec:prediction}).

Even exact knowledge of the entire curve $a_J(\cdot)$, however, does \emph{not} close the dynamics across the very next sublayer. Because the subsequent MLP reads the full vector $z=h+a(h)$, we construct a local smooth family of states on the sphere (certified by a rank-13 finite-field Jacobian in Appendix Table~\ref{tab:certificate}) that holds the entire curve $a_J(t)$, the MLP input denominator $R_3$, and the gate $g$ of unit 3069 strictly constant while shifting unit 3069's up-projection by $\tau$, producing an exact nonzero product change $\Delta p_{3069}=\operatorname{SiLU}(g)\,\varrho\tau/R_3$ (Appendix~\ref{app:separation}). This local non-closure mirrors our empirical long-horizon findings: a learned 64-scalar recurrent predictor starting at loop 4 fails all eight prespecified generalization tests on unseen intervention doses by loops 12 and 16, losing on pooled $R^2$ to an unconditioned full-width mean trajectory (Appendix Table~\ref{tab:forecasts}). Low-dimensional control, exact single-operation encoding, local response forecasting, and closed multi-loop state dynamics therefore represent four distinct mathematical thresholds (Appendix Table~\ref{tab:dimensions}).

\section{Related Work}
\pdfbookmark[0]{Related Work}{bm-related}
\label{sec:related}

\paragraph{Massive activations, outlier channels, and attention sinks.}
Large persistent activations in fixed residual dimensions were first highlighted in low-precision quantization \citep{dettmers2022int8} and characterized as functional bias terms concentrated on initial or delimiter tokens \citep{sun2024massive,xiao2024streaming,gu2025sink}. Subsequent mechanistic studies trace how single early layers generate these outliers, how downstream gating and RMSNorm denominator rescaling regulate them, how they behave across hybrid attention boundaries, and how they consolidate over training \citep{shi2026single,sun2026spike,qiu2026rescaling,mao2026gating,su2026hybrid,mcclendon2026lifecycle,chen2026maximum}. Rather than thresholding elementwise magnitudes or tracking training dynamics, we evaluate sequence-level \emph{dominance}---which coordinate attains the global maximum across all tokens and channels---within fixed-weight recurrent forward passes, documenting complete cross-domain sequence dominance paired with sub-1\% noninitial row leadership and tracing the signed microscopic writes that overturn or rebuild a peak.

\paragraph{Mechanistic analysis of looped and recurrent-depth Transformers.}
Weight-tied architectures \citep{dehghani2018universal} have scaled to open pretrained language models using diverse loop interfaces: loop-end normalization in Ouro \citep{zhu2025ouro}, fixed prelude re-injection with post-addition normalization in Huginn \citep{geiping2025recurrent}, core entry/exit projections with squared-ReLU MLPs in Parcae \citep{prairie2026parcae}, and depth-routed attention over committed residual histories in ARLoop \citep{yao2026arloop}. Recent interpretive work examines progressive kurtosis shifts \citep{chen2026put}, repeating computational stages \citep{blayney2026looped}, Jacobian-level semantic accessibility \citep{wang2026jacobian}, state-selected loop routing \citep{wu2026selected}, and gaps between early answer decodability and state reuse \citep{zhou2026reuse}. Our contribution bridges these global analyses to individual physical MLP units across four looped families, showing how state outside a unit's present read steers its next-pass sign and magnitude.

\paragraph{Circuit localization, self-repair, and reduced-order state modeling.}
Path patching and circuit tracing decompose Transformer behavior along residual pathways and learned feature graphs \citep{elhage2021framework,goldowskydill2023path,zhang2023patching,templeton2024scaling,ameisen2025tracing,lindsey2025biology}, while ablation studies warn of multi-mediator interactions, subspace interpretability illusions, and apparent self-repair driven by ordinary counterweight responses \citep{mcgrath2023hydra,makelov2023illusion,rushing2024repair,geiger2024alignments,vaidyanathan2026mediators,ahmad2026dose}. We work directly in native residual coordinates and MLP products, deriving an explicit Fisher-covariance condition \citep{martens2020natural} that predicts when isolated coordinate patching harms downstream distributions. Finally, our null-space sensitivity basis, Arnoldi recurrence analysis, and non-closure theorems connect mechanistic interpretability to gradient-informed model reduction, exact lumpability, predictive state representations, and causal abstraction \citep{littman2001predictive,brunton2015koopman,horstmeyer2016lumpability,zahm2018gradient,otto2022reduction,geiger2025abstraction,hamadouche2026empirical}.

\section{Discussion, Limitations, and Broader Implications}
\pdfbookmark[0]{Discussion, Limitations, and Broader Implications}{bm-discussion}
\label{sec:discussion}

A recurring extreme value served as our entry point, giving us a fixed coordinate at which to interrogate what a recurrent block computes on repeated passes. Across four looped architectures, replacing aggregate fourth moments and unsigned peak rankings with signed microscopic writes resolved multiple apparent paradoxes: post-erasure regeneration in Ouro overshoots largely because damage weakens a shared writer's negative cancellation, and a single unit in ARLoop amplifies both competing channels so strongly in opposite directions that freezing either edge alone makes winner identity vastly more fragile.

\paragraph{What the cross-architecture methodology provides.}
Although the specific channel indices, unit IDs, and relay factors vary by checkpoint, the underlying analytical procedure transfers directly across architectures: match every observable read by a physical unit on the current pass, project next-call gradients into the read's null space $\ker Do(h)$, and validate the resulting sensitivity axes and relay pathways by prospective intervention. Comparing architectures sharpened the boundaries of this framework. Ouro and Huginn route hidden perturbations through complementary SwiGLU factors (gate vs.\ up-projection) and sit at opposite extremes of perturbation persistence and cross-component cancellation. Parcae identifies both the hazard of fitting a single Euclidean response scale across rows with an $8\times$ radius gap and the active-region boundary of squared rectifiers, while ARLoop supplies a stark counterexample to treating the active residual matrix as the complete state, since two committed histories indistinguishable even to the full current MLP still flip the next global winner.

\paragraph{Implications for circuit analysis and quantization.}
Our cancellation results carry a practical lesson for both mechanistic interventions and model compression. In ARLoop's winner margin and Ouro's partial-restoration KL test, a component's effect depends critically on its contribution \emph{in the presence of its co-varying partners}. Restoring a single dominant coordinate without its negatively correlated background partners ($\Sigma_{JB}<0$) degrades next-token predictions on every tested Ouro sequence. Similarly, in our pathway graphs (Figure~\ref{fig:route}), an edge between native units denotes a causally verified dependence routed through the intervening residual state rather than an exclusive direct weight connection.

\paragraph{Limitations and open questions.}
Several boundaries restrict the scope of our findings and point to concrete next steps:
\begin{itemize}
\item \textbf{Model-specific, local intervention regimes.} Our two-axis bases $\Phi$ and conditional slope models are fitted independently within each checkpoint and validated primarily on structured edits aligned with those axes. Under basis-independent directions on FineWeb, relative errors rise substantially (with Ouro's upper bound at 52.8\% exceeding our 50\% tolerance and ARLoop reaching 67.0\%), and larger angular doses rapidly leave the local regime (Appendix~\ref{app:training}).
\item \textbf{Distributional fidelity versus intact reasoning gains.} Our Fisher-covariance restoration test holds text fixed and evaluates small-dose KL fidelity to a reference continuation rather than downstream task accuracy. While transferring a learned background projection improves damaged, silenced ARC-Easy accuracy at loop 8 (from 91 to 117 of 192 items, vs.\ 98/192 for matched random edits), the \emph{intact} Ouro model answers slightly fewer ARC-Easy questions correctly at loop 8 than at loop 4 (496 vs.\ 509 of 546; Appendix~\ref{app:delayed}). Explaining genuine test-time reasoning gains requires applying these tools to tasks where extra recurrent passes already improve intact accuracy.
\item \textbf{Absence of closed multi-loop reduced dynamics.} Neither our two-axis response predictors nor a 64-scalar learned loop update achieve reliable autonomous rollouts across unseen interventions and extended depths (Section~\ref{sec:time}, Appendix Table~\ref{tab:forecasts}). Characterizing when operating-point drift can be anticipated or bounded over many loops remains an open theoretical challenge.
\end{itemize}

\paragraph{Data and code availability.}
All evaluated checkpoints are publicly available open-weight models whose exact revisions are listed in Appendix Table~\ref{tab:revisions}, and all finite-field matrix certificates in Appendix Table~\ref{tab:certificate} can be recomputed directly from public Ouro-1.4B Base weights. Core analysis, intervention, and figure-reproduction scripts will be released publicly upon publication; because full per-input activation archives span tens of gigabytes across eight checkpoints, they are omitted from the release bundle and can be regenerated deterministically from the public checkpoints and corpus splits using the released scripts.

\section*{Impact Statement}
\pdfbookmark[0]{Impact Statement}{bm-impact-statement}
Selecting outlier coordinates to preserve during low-precision inference or activation compression can produce delayed, counterintuitive effects when those coordinates cancel against their surrounding residual row across recurrent passes. Evaluating quantization and state-compression policies across multiple loops, rather than at a single layer boundary, could help avoid unintended distributional degradation. All experiments use publicly released language-model checkpoints and existing text and code corpora.

\section*{AI Disclosure Statement}
\pdfbookmark[0]{AI Disclosure Statement}{bm-ai-disclosure-statement}
Generative AI assistants were used in hypothesis development, experimental design, implementation, mathematical reasoning, data analysis, literature search, drafting, and figure preparation. Verification included inspecting model source code, comparing independent implementations, replaying interventions across floating-point precisions, checking counterexamples, and recomputing numerical claims directly from archived outputs. All model activations, token losses, and task scores were computed directly by the evaluated models without an AI judge.

\par\medskip
\pdfbookmark[0]{References}{bm-references}
\bibliographystyle{icml2027}
\begingroup
\renewcommand{\bibfont}{\small}
\setlength{\bibsep}{4pt plus 1pt minus 1pt}
\bibliography{works}
\endgroup
\clearpage
\appendix
\onecolumn
\section{How to Interpret the Paired Tests}
\pdfbookmark[0]{How to Interpret the Paired Tests}{bm-new-methods}
\label{app:response}
\begin{table}[!ht]
\centering
\caption{\textbf{Information budgets and paired controls across evaluations.} The input text, tokenization, model weights, and initialization are paired throughout. A source is an article or a registered web domain; different rows can share the same text.}
\label{tab:budgets}
\tabletype
\begin{tabular*}{\linewidth}{@{\extracolsep{\fill}}lll@{}}
\toprule
\thd{Measurement} & \thd{Test information before prediction} & \thd{Outcome}\\
\midrule
Next write & Current state and chosen displacement & Signed half-difference\\
History separation & Current records and their edit & Next Ch19 contribution\\
Winner, initial & State at loop 2 and edit angle & Both loop-3 winners\\
Winner, reference & Also the unedited margin and derivative & Both loop-3 winners\\
Restoration ratios & Unedited continuation and derivatives & Subsequent token distributions\\
Four-coordinate update & One unedited return and its Jacobian products & Repeated paired responses\\
\bottomrule
\end{tabular*}
\end{table}

\subsection{Sources and experimental order}
\pdfbookmark[1]{Sources and experimental order}{bm-new-sources}

We use 560 WikiText-103 training articles for the initial intervention series, 384 FineWeb sources for transfer and time tests, and a further 512 WikiText articles for the coverage study. We group by article or registered web domain, exclude duplicate texts, and keep distinct first-token IDs under both the Ouro and Huginn tokenizers across the three pools. This selects for diversity of initial states. It changes the distribution relative to uniform sampling of passages. We use no extra beginning-of-sequence token. The larger survey of dominance uses separate sampling and longer sequences (Appendix~\ref{app:protocol}).

We draw Huginn's initial state from its truncated-normal initialization with a per-source seed and use its appropriate prefix for shorter runs. The first 12 positions determine the anchor in the 32-token experiments as well. We never let a later edited trajectory choose the anchor. In the primary tests the two models share texts, while their token boundaries, hidden widths, fitted directions and dose scales differ.

\begin{table}[!ht]
\centering
\caption{\textbf{Disjoint pools within the Ouro and Huginn write study.} Every row counts sources rather than interventions. The last row reuses a subset of the coverage pool for a different question.}
\label{tab:groups}
\tabletype
\begin{tabular*}{\linewidth}{@{\extracolsep{\fill}}llrl@{}}
\toprule
\thd{Corpus}&\thd{Role}&$n$&\thd{Information used}\\
\midrule
WikiText & Pilot & 16 & Numerical checks and writer ranking\\
& Discovery & 96 & Slopes, edit axes and relay selection\\
& Calibration and forecast & $64+128$ & Four structured directions and controls\\
& Relay tests & 128 & Factor interventions and random displacements\\
& Restoration tests & 128 & Unedited derivatives, then finite patches\\
\addlinespace[2pt]
FineWeb & Update forecast & 128 & Fixed single-return linearization\\
& Position controls & 64 & Six operating conditions per input\\
& Independent directions &192 & Dense, sparse and donor-based edits\\
\addlinespace[2pt]
WikiText & Interval study & $256+256$ & New sources and doses\\
& Propagation and readout &128 & First 128 of the preceding 512\\
\bottomrule
\end{tabular*}
\end{table}

For each prospective comparison we stored predictions before evaluating the finite interventions. Source and array identifiers link paired results. Design decisions following an observed failure were evaluated on unused sources and are identified below. These are internal, time-ordered experiments. Bootstrap bounds resample whole sources with their interventions. One-sided simultaneous bounds use 40,000 replicates with Bonferroni adjustment within the specified family. They quantify sampling variability under a source resampling model. We give a separate finite-population statement in Appendix~\ref{app:coverage}.

\subsection{The exact quantities we match}
\pdfbookmark[1]{The exact quantities we match}{bm-new-match}
\label{app:match}

The target row $h$ follows attention and any prescribed post-addition normalization. Let $b=Vp$ be the raw MLP output. For Ouro and Huginn, set $a=0$ and $a=1$, respectively. If the output normalization gain is $\gamma$ and the target is $J$, the contribution $y_i$ and the updated coordinate are
\begin{equation}
 D_o^2=\norm{b+ah}^2/d+\epsilon,\qquad
 y_i=\gamma_J V_{Ji}p_i/D_o,\qquad
 h'_J=(1-a)h_J+\gamma_J(b_J+ah_J)/D_o .
 \label{eq:both}
\end{equation}
Huginn normalizes the sum. Ouro adds an already normalized branch to the residual. Removing a product before forming $b$ can change other units' effective contributions through $D_o$. For Parcae and ARLoop the branch has no output RMSNorm and $h'_J=h_J+b_J$.

For Eq.~\eqref{eq:pair}, start with a direction $v_0$ in the tangent space of the six initial constraints on $h$. Let $L$ have two orthonormal columns spanning the gradients of $D_o$ and $b_J$ after projection onto the sphere tangent orthogonal to the linear constraints. Write $v=\operatorname{unit}(v_0+L\alpha)$. We solve the two odd differences in $(D_o,b_J)$ between $h_+$ and $h_-$ for $\alpha$. Divide these differences by $2R_\perp\sin\theta$ and extend to zero by differentiation. When the projected gradients are independent, the Jacobian with respect to $\alpha$ is invertible there. The implicit function theorem gives a local correction. Symmetry makes it $O(\theta^2)$ under the smoothness assumptions used here. At finite angles we solve numerically and check the actual outputs. This is a paired constraint. The two nonlinear measurements may move together relative to the unedited state.

\paragraph{Numerical checks.}
We checked residuals for $h_J$, row length, gate and up preactivations, product, output denominator, raw target write, normalized contribution and post-block target. The denominator for each discrepancy is one plus the absolute reference measurement. Distances to the unedited row are both $2R_\perp|\sin(\theta/2)|$. A pilot compared automatic differentiation with symmetric differences along the most sensitive direction on four sources per model in FP64. At $3\times10^{-6}$ radians the relative disagreement was below $3\times10^{-8}$. These directions use the actual derivative and serve only to check implementation.

\subsection{Fitting a common readout}
\pdfbookmark[1]{Fitting a common readout}{bm-new-fit}
\label{app:training}
For each physical site the training projected gradient $\mathbf g_k^\perp$ is taken with respect to the current anchor row, with the other rows held fixed while future rows evolve freely. The two columns of $\Phi$ are the orthonormalized means of the unit gradients for the first and second future calls, in that order. Zero rows contribute zero. The nine initial measurements above and $\Phi^\top h$ make up the conditioning vector $z$. Each response has training target $\Phi^\top \mathbf g_k^\perp$. We standardize the features on training data, subtract the training target mean, fit a Gaussian kernel with exponent $-\|z-z'\|^2/(4m)$, and add the mean back. Here $m$ is the median squared distance among training rows after standardization. The diagonal ridge term is 0.01.

The two slopes, conditional on $z$, use the two projections of $\mathbf d$ in Eq.~\eqref{eq:predict}. This counts thirteen measured scalars, some redundant. Training uses full states, and the fit retains its kernel parameters and training points. The fixed-slope reference uses the same two axes with the mean training coefficient. The PCA comparator uses two principal components of centered training rows to read the edit, keeping the same kernel weights for estimating its slopes. A separate comparison allows the entire edit vector. This is a response model, in the spirit of gradient-informed model reduction \citep{otto2022reduction,hamadouche2026empirical}. It has no rule for advancing the thirteen measurements on their own.

\paragraph{Directions and dose.}
We project each learned direction onto the current constraint tangent and normalize it. The four structured directions are the two axes with randomized signs, a normalized mixture with coefficients given by the cosine and sine of a random angle, and a normalized combination of a second such mixture and an independent random tangent with weights 0.55 and 0.835. Each receives an independently drawn factor in $[0.58,1.42]$ multiplying a base angle. In the first study this angle is 0.06 times the median absolute current contribution divided by the median of $R_\perp\norm{\mathbf g_1^\perp}$ on the training set. This gives 0.00446 radians in Ouro and 0.0675 in Huginn. Dose therefore varies with the model's scale. For the persistence comparison we separately use 0.0046 radians on both axes in both models.

\begin{table}[!ht]
\centering
\caption{\textbf{Sensitivity of write forecasts to axis alignment and domain shift.} Total absolute error divided by total absolute response (\%). Structured WikiText interventions align wholly or partly with the learned basis $\Phi$, whereas FineWeb interventions use independent directions. The first two rows differ in both corpus and direction choice.}
\label{tab:stress}
\tabletype
\begin{tabular*}{\linewidth}{@{\extracolsep{\fill}}llrrrr@{}}
\toprule
& & \thd{Two axes} & \thd{Fixed slopes} & \thd{State PCA} & \thd{Full edit}\\
\midrule
Ouro & Structured & 15.6 &78.1&99.8&15.6\\
& Independent &42.3&101.7&80.0&21.3\\
\addlinespace[2pt]
Huginn & Structured &9.0&21.6&99.1&9.0\\
& Independent &22.7&30.6&99.4&16.2\\
\bottomrule
\end{tabular*}
\end{table}

The independent directions start from a Gaussian vector, a vector supported on eight coordinates with random signs, or a difference from another source's training row. Projection into the allowed tangent generally makes the second direction dense. On the small-displacement test in Table~\ref{tab:stress}, the mean absolute signals are 0.352 in Ouro and 0.00016 in Huginn. The geometry and corpus have both changed. The one-sided upper bounds on relative error are 52.8\% and 28.5\%, respectively, over six simultaneous comparisons. In the original 14-comparison family the corresponding bounds are 20.8\% and 18.4\%. On another 128 WikiText sources, the two-axis predictor gives $R^2=0.967$ and 0.786. In Ouro a larger first-axis dose of 0.022 radians on the original set preserves all predicted signs but gives $R^2=-0.169$. The local regime has a measurable boundary.

\paragraph{Other writers.}
On the first 64 independent-direction sources we also evaluate seven other large writers to the same coordinate and eight random units in the same layer. We impose each unit's own current constraints. Random units retain a median 98\% and 86\% of their gradient norms after projection, but the median projected magnitudes are about 0.00064 and 0.000011, compared with 37.41 and 0.0482 for the selected writers. A high residual fraction alone does not identify a functionally large response.

\subsection{Testing a transmitting unit}
\pdfbookmark[1]{Testing a transmitting unit}{bm-methodrelay}
\label{app:relay}
For each intervening product, Eq.~\eqref{eq:relay} follows by the chain rule with and without holding the product constant. We compute the forward derivative along the first projected direction and the backward derivative of the next contribution at the same unedited state. We average signed contributions divided by the greater of the absolute total angular derivative and a floor (100 in Ouro and 1 in Huginn). Outside the receiver's physical block we select the largest absolute mean. The higher-magnitude term in Eq.~\eqref{eq:relay} determines which factor should have the larger effect.

We assess the ratio $1-\sum|\Delta_{\rm held}|/\sum|\Delta_{\rm free}|$ over inputs. The discovery score is a forecast of attenuation and differs from the finite ratio by construction. On new sources, replacing only the transmitting product by its unedited value reduces the absolute separation on 128 of 128 Ouro inputs and 127 of 128 Huginn inputs. Reinstating half its change leaves reductions of 16.4\% and 29.2\%. A shared signed permutation of the two displacement vectors after the transmitting block preserves their lengths and inner product. The corresponding reductions are $-0.29\%$ and $-0.14\%$. Reinstating the entire raw projection term reproduces the unblocked calculation. The simultaneous lower bounds on full attenuation are 31.9\% and 58.1\% over twelve tests.

\subsection{Parcae and the scale of an edit}
\pdfbookmark[1]{Parcae and the scale of an edit}{bm-scales}
\label{app:partransfer}
\begin{figure}[!ht]
\centering
\includegraphics[width=.9\linewidth]{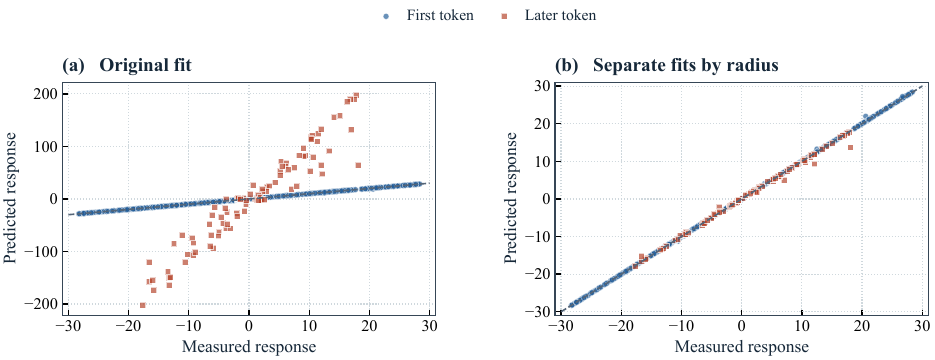}
\caption{\textbf{A long displacement exposes a scale error.} The two panels compare the original and revised fits on the same 166 new sources. The vertical scales differ. These sources were held out from the diagnosis of the original failure.}
\label{fig:radius}
\end{figure}
Retokenization leaves 406 WikiText articles with distinct initial IDs. We use 16 for the pilot, 96 for fitting, 128 for the first forecast and 166 for the revision. For this squared ReLU branch the linear span in Eq.~\eqref{eq:pair} includes the input weight row and target axis. The remaining nonlinear constraint fixes $b_J$ between the arms. We insert zero for the absent up-projection and one for the absent output denominator. For a fixed text we use the same initial recurrent state across all conditions.

The original relative error of 54.05\% has a simultaneous upper bound of 94.32\%. In the 85 initial and 11 later training anchors the median radii are 1,956 and 15,367. We split at the geometric mean across the largest adjacent ratio in the sorted training radii, requiring a ratio above two and at least eight observations per group. We regress $R_\perp \Phi^\top \mathbf g_1^\perp$ and divide by the recipient radius to recover slopes per unit length. On the new sources, with angles multiplied by 1.27, the original fit gives 94.48\% error, the angular correction alone 5.54\%, the split alone 1.00\% and both together 0.63\%. Position and radius give identical partitions here. For the 27 noninitial anchors the revised error is 3.29\%. On random, sparse-start and donor edits it rises to 17.7\%, 17.0\% and 13.0\%.

In a further 128 FineWeb inputs we forecast zero when the current preactivation is nonpositive. At the target peak the aggregate error is 0.52\%. At the fourth position 123 of 128 inputs keep the unit inactive across both arms of all four edits. The simultaneous lower bound is 92.2\%, short of the proposed 95\% criterion. At the position closest to zero in current preactivation all responses vanish, so relative error is undefined.

\subsection{An explicit residual history}
\pdfbookmark[1]{An explicit residual history}{bm-methodAR}
\label{app:history}
In ARLoop each pair of stored rows has a router score proportional to its projection onto a query times a diagonal gain, divided by the row RMS. To implement Eq.~\eqref{eq:history} we keep fixed the projection of $d_0$ onto the span of $m$, the gain-weighted query and the target axis. We rotate the orthogonal part without changing its length. The squared length of each reconstructed row depends only on the length of the separation and its inner product with $m$. Thus each router score stays fixed. The weights and the weighted sum are unchanged. The edited rows are stored states constructed by intervention. They need not arise together on a natural text.

For the separate partial-residual edit, write the current pre-normalization read as $b+\alpha x$, where $x$ is the partial and $b$ the historical contribution. In addition to the gate, up and target projections of $x$, we keep its length and its inner products with the router direction and $b$. This preserves the current weights and the norm of the aggregate. We then match the full target write. ARLoop has only one further loop after loop 2, so the second axis is the leading residual principal direction of the unit training gradients after removing the first axis.

We use 1,072 WikiText sources after tokenization and first-ID deduplication. In order, 16 identify the writer, 96 fit the slopes, 128 test the first partial edits and 128 their independent directions. A further 256 test the revised token-0 choice, 128 test independent directions there and 320 test paired history changes. At token 0 we use the median absolute \emph{future training} contribution to set the dose scale, clipping the angle to $[0.001,0.08]$. The revised loop-2 angle is 0.08. In the history test, the angle is uniform on $[0.04,0.08]$ and we substitute the history separation for the partial row in the two conditioning projections. All candidate directions and model parameters are fitted within the architecture.

\paragraph{Forecasting a change of winner.}
For the FineWeb test we exclude initial IDs from the WikiText pool. With 416 WikiText sources we fit the unedited $M$ and its slope with respect to the signed first-axis angle. The compact fit uses the local measurements and the two history projections. An alternative that uses the full normalized rows of three stored records and the partial gives 190 correct pairs. The reference forecast evaluates $M(0)\pm\theta M'(0)$ on the held-out text using one unedited continuation. All forecasts precede the two finite runs. Of the 135 changes, the initial-state forecast identifies 101 and makes 45 false-positive calls. The reference identifies 134 with six false positives. A dose-only rule gets 163 of the 256 switch decisions right. The lower bound on the compact model's improvement over this rule is $-3.5$ percentage points across the six predeclared tests.

The primary continuous calculation uses double precision with FP32 rotary constants. The release forces BF16. Our native-module replay in FP32 recovers all 256 winner pairs. In BF16 the relative absolute discrepancy in unit responses is only 2.32\%, but a row-major tie break reproduces both higher-precision winners on just 82 pairs. A small response discrepancy can exceed the winning margin.

\clearpage
\section{Prediction Errors and Their Interpretation}
\pdfbookmark[0]{Prediction Errors and Their Interpretation}{bm-analysis}
\subsection{What a matched pair proves}
\pdfbookmark[1]{What a matched pair proves}{bm-applocal}
\label{app:local}

\begin{proof}[Proof of Proposition~\ref{prop:local}]
All admissible points present the predictor with the same observation. The best constant is the midpoint of the range of $f_k$, and its error is half the range. By the constant rank theorem, in a neighborhood of $h$ the level set consists of points $h+t+\eta(t)$, with $t\in\ker Do(h)$, $\eta(t)$ normal to that space and $\eta(0)=D\eta(0)=0$. Thus $\norm{\eta(t)}=O(\norm t^2)$ and
\[
 f_k(h+t+\eta(t))=f_k(h)+t^\top Q_h\nabla f_k(h)+O(\norm t^2).
\]
The radius constraint implies $\norm t\leq \rho$. For $\mathbf g_k^\perp\ne 0$, both $t=\pm(\rho-C\rho^3)\mathbf g_k^\perp/\norm{\mathbf g_k^\perp}$ satisfy the constraint for sufficiently large fixed $C$ and sufficiently small $\rho$. These points attain the upper and lower bounds to first order. If $\mathbf g_k^\perp=0$, the full range is already $O(\rho^2)$.
\end{proof}

The argument also gives a diagnostic for approximate matches. Suppose the two observations differ by at most $\epsilon$ in a chosen norm. The larger error of any predictor with Lipschitz constant $L$ in that norm is at least $|\Delta_k|-L\epsilon/2$, by the triangle inequality. Without a restriction on the predictor, a minute numerical difference could identify the arm. Our exact matches rely on the constraints in real arithmetic. The numerical checks quantify how closely we implement them.

\paragraph{Error on a finite pair.}
Let $m=(h_++h_-)/2$. Assume that $\norm{D^2 f_k}\le M_2$ and $\norm{D^3 f_k}\le M_3$ in operator norm on the convex hull of the three states. Expanding around $m$ cancels the quadratic term in the half-difference. Moving the gradient back to $h$ costs at most $M_2\norm{m-h}\norm{\mathbf d}$. Thus
\begin{equation}
 |\Delta_k-\widehat{\Delta}_k|
 \leq \big|\mathbf d^\top(\nabla f_k(h)-\Phi a_k(z))\big|
       +M_2\norm{m-h}\norm{\mathbf d}+ M_3\norm{\mathbf d}^3/6.
 \label{eq:finite-bound}
\end{equation}
For Eq.~\eqref{eq:pair}, $\norm{m-h}=R_\perp(1-\cos\theta)$ and $\norm{\mathbf d}=R_\perp|\sin\theta|$. At a fixed state the two curvature terms are cubic in angle. The first term measures how accurately the fitted basis and slopes describe the response in the direction tested. The part orthogonal to $\Phi$ can be small on an aligned edit and large on an independent one. A longer radius at the same angle can increase all three terms. At an activation boundary where only a Lipschitz gradient is available, integrating this gradient along the chord replaces the cubic remainder by $M_2\norm{\mathbf d}^2/2$ with $M_2$ now a Lipschitz constant. We do not estimate a uniform bound on these derivatives. Below we derive a decision criterion for two competing channels.

\subsection{Simultaneous intervals on a finite set}
\pdfbookmark[1]{Simultaneous intervals on a finite set}{bm-coverage}
\label{app:coverage}

A finite collection of paired interventions lets us measure the error left by both the fit and the local approximation. For source $i$ define
\[
 S_i=\max_{m,j}
 \frac{|\Delta_{imj}-\widehat\Delta_{imj}|}
 {|\widehat\Delta_{imj}|+0.03\,M_m}.
\]
Here $m$ indexes Ouro and Huginn, $j$ runs over the four structured directions and $M_m$ is the training median absolute current contribution in model $m$. An interval centered on each prediction with half-width $q$ times the denominator covers all eight outcomes exactly when $S_i\leq q$. An early calibration on 64 articles covered 107 of 128 subsequent articles and 113 of 128 in a replication. We therefore separated the question of how well the predictor fits from a new test of coverage.

We applied the frozen predictor at a dose multiplier of 0.93 to 512 further articles, saved all predictions, and computed the paired outcomes with fixed batches independent of the split. A random partition assigned 256 articles to calibration. We took $q$ to be the 242nd smallest calibration score. This is a split calibration procedure \citep{angelopoulos2021} with a finite-pool target. Rank all 512 scores, breaking ties by a fixed rule. If at most 230 test scores are covered, the 242nd calibration score must rank at most $242+230=472$ in this list. Hence
\[
 \Pr\{\text{fewer than 231 covered}\}
 \leq \sum_{j=242}^{256}
 \frac{\binom{256}{j}\binom{256}{472-j}}{\binom{512}{472}}
 \simeq0.03446546 .
\]
This probability is over the partition of a fixed pool. The observed $q=0.50549$ covered 240 of 256 sources. For the first axis, 187 intervals in Ouro and 243 in Huginn excluded zero. The predicted signs were wrong in zero and one of these cases, respectively. Summed half-widths reach 90.9\% and 103.8\% of the respective sums of absolute responses. Using the 232nd calibration score for a 90\% marginal target gives narrower intervals and covers 227 of 256 sources here. The coverage statement does not condition on the intervals excluding zero.

\paragraph{From the error of a write to the error of a decision.}
The symmetry of the paired history edits helps explain the difficulty of forecasting both winners. Let $m=M(0)$ and $a=M'(0)$ along the chosen history rotation. Suppose the two entries retain their signs, no third entry wins, and $|M''(t)|\leq C$ for $|t|\leq\theta$. The two forecasts $\hat m\pm\theta\hat a$ have a common absolute error bound
\[
 E=|m-\hat m|+\theta|a-\hat a|+\tfrac12C\theta^2 .
\]
Both winners are correct if
\[
 \min\{|\hat m+\theta\hat a|,|\hat m-\theta\hat a|\}
 =\big||\hat m|-\theta|\hat a|\big|> E.
\]
This follows by Taylor's theorem and the triangle inequality. When the inequality holds, the histories give different winners exactly when $\theta|\hat a|>|\hat m|$. An unedited derivative calculation removes the first two error terms. It still cannot resolve arbitrarily small margins by a first-order approximation. We check the candidate set by scanning the full matrices after the test. We have no prospective bound on every other entry.

Correlations with an individual write can be misleading. While the signs stay fixed, an error $\varepsilon$ in the common product contributes only $|w_{19}+w_{13}|\,|\varepsilon|$ to the absolute error bound for the margin, about $0.04|\varepsilon|$. If one edge is held constant the coefficient rises to roughly $1.8$. Errors in the contributions of other units need not shrink at all. The relevant precision for predicting a winner depends on how the writes combine.

\subsection{The cost of restoring part of a state}
\pdfbookmark[1]{The cost of restoring part of a state}{bm-apppatch}
\label{app:patch}

We used 24 of the transmitting-unit sources to choose the test, then ran it on 128 new sources with sequences of length 32. We add a random unit tangent with coefficient 0.35 to the first projected axis and normalize the result. The angle ranges from 0.58 to 1.42 times the base angle. For a given sign of the edit let $p(\theta)$ be the free upstream product. We compare the continuation after holding it at $p(0)$ with the free continuation for that same edit. At $\theta=0$ both computations coincide. Their state difference at the target block output has derivative $p'(0)w$. The common change in input cancels to first order in this comparison. Restoring a set of coordinates removes the corresponding components of $w$. The remaining logit difference is $\theta p'(0)\sum_i \mu_i \psi_i+O(\theta^2)$, where $\mu_i=1$ marks a missing part. We average over queries strictly after the anchor through the penultimate token.

For two vectors of logits $a,b$ and their softmax probabilities $\pi_a,\pi_b$, half the sum of the directed KL divergences equals $(a-b)^\top(\pi_a-\pi_b)/2$. The derivative of the softmax at the reference is $\operatorname{diag}(\pi)-\pi\pi^\top$. Substitution gives
\[
 D_\mu(\theta)=\theta^2 q_\mu+O(|\theta|^3),\qquad
 q_\mu=p'(0)^2\mu^\top \Sigma \mu.
\]
This proves Eq.~\eqref{eq:cost} when $q_{\mathbf 1}>0$. Subtracting the cost of restoring just $J$ from the cost of restoring nothing gives the sign condition in Eq.~\eqref{eq:harm}. Neither result requires the signal to remain confined to the anchor row.

For a smooth pair indexed by opposite signed doses, let $\overline D_\mu$ denote the average of the two divergences. If the absolute fourth derivative is bounded by $C_\mu$ over the intervening doses, then $|\overline D_\mu-\theta^2q_\mu|\le C_\mu\theta^4/24$. Put $r_\mu=q_\mu/q_{\mathbf 1}$. Whenever $24q_{\mathbf 1}>C_{\mathbf 1}\theta^2$,
\begin{equation}
 \left|\frac{\overline D_\mu}{\overline D_{\mathbf 1}}-r_\mu\right|
 \leq \frac{\theta^2(C_\mu+r_\mu C_{\mathbf 1})}{24q_{\mathbf 1}-C_{\mathbf 1}\theta^2}.
 \label{eq:patch-bound}
\end{equation}
For a prediction of harm or benefit, this bound must be smaller than $|1-r_\mu|$ to certify the sign. A tiny leading denominator can make a ratio unreliable even when the absolute Taylor error is small.

\paragraph{Scoring on finite interventions.}
Table~\ref{tab:cost} reports $\sum_{i,\mu}|\overline D_{i\mu}-r_{i\mu}\overline D_{i\mathbf 1}|/\sum_{i,\mu}\overline D_{i\mu}$, using the six partial masks and summing over sources. Measuring the unpatched divergence here sets the weight of each source in a score of the ratios. The absolute forecast instead uses $\theta_i^2q_{i\mu}$ with no observed scale. The error bars in Figure~\ref{fig:patch} use paired resampling over sources with one-sided adjustment for 11 tests. The sign of harm from restoring $J$ is predicted correctly on 128 of 128 Ouro and 82 of 128 Huginn texts at loop 6. Weak agreement on individual signs in Huginn can coexist with a close estimate of the aggregate cost.

\clearpage
\subsection{Propagation, readout and compression}
\pdfbookmark[1]{Propagation, readout and compression}{bm-apptime}
\label{app:time}

At a fixed causal position, later rows cannot influence the next visit to the same position. Earlier rows evolve but are identical between arms. They supply a time-dependent input to the return map. Write $A_i$ for the derivative of the $i$th return with respect to the anchor row on the unedited trajectory, starting at $i=0$. Let $c_k$ be the local derivative of the scalar write at visit $k$. Its initial gradient is
\[
 \mathbf g_k=A_0^\top A_1^\top\cdots A_{k-1}^\top c_k.
\]
The projection $Q_h$ in Proposition~\ref{prop:local} acts at the initial visit only. Reprojecting after each return would erase changes the model can subsequently read.

\paragraph{A fixed update.}
Set $U_A=A_0^\top$. Starting from $\mathbf g_1$, orthogonalize its first four Krylov vectors to form $Q$ and let $H_A=Q^\top U_A Q$. We compare $\bar{\mathbf g}_k=U_A^{k-1}\mathbf g_1$ and $\hat{\mathbf g}_k=QH_A^{k-1}Q^\top \mathbf g_1$. The dynamic state starts at $Q^\top \mathbf d$ and advances by $H_A^\top$. The initial projection, gradient scale and update are specific to the source. With $R_A=U_A Q-QH_A$, repeated substitution gives
\[
 \norm{\bar{\mathbf g}_k-\hat{\mathbf g}_k}\leq
 \sum_{j=0}^{k-2}\norm{U_A}^{k-2-j}\norm{R_A H_A^j Q^\top \mathbf g_1}.
\]
The residual vanishes on the first three basis vectors, so the right side is zero for $k\leq4$ in exact arithmetic. The complete signed error is
\[
 \Delta_k-\hat{\mathbf g}_k^\top \mathbf d=
 \underbrace{\Delta_k-\mathbf g_k^\top \mathbf d}_{\text{finite displacement}}+
 \underbrace{(\mathbf g_k-\bar{\mathbf g}_k)^\top \mathbf d}_{\text{changing operating point}}+
 \underbrace{(\bar{\mathbf g}_k-\hat{\mathbf g}_k)^\top \mathbf d}_{\text{compression}}.
\]
The terms may cancel. Equation~\eqref{eq:finite-bound} bounds the first term with the exact slope. Increasing the dimension addresses only the last one.

We use the two learned axes, a random direction and a normalized mixture with weights $(0.4,0.55,0.76)$ at angle 0.0018 on 128 FineWeb sources. Per source, we divide the norm of the four prediction errors by the norm of the measured responses with a floor of $10^{-12}$. The position comparison uses 64 further sources at angle 0.0012.

\begin{table}[!ht]
\centering
\caption{\textbf{Operating-point sensitivity: fixed propagation versus fixed readout.} Median relative error at the sixth return over 128 sources. Each column replaces one or both finite responses by the response measured at the first corresponding visit while keeping the unedited reference trajectory unchanged.}
\label{tab:time-shift}
\tabletype
\begin{tabular*}{.90\linewidth}{@{\extracolsep{\fill}}lrrr@{}}
\toprule
&\thd{Fixed propagation}&\thd{Fixed readout}&\thd{Both fixed}\\
\midrule
Ouro &22.743&0.839&10.055\\
Huginn &0.092&0.00393&0.0939\\
\bottomrule
\end{tabular*}
\end{table}

\paragraph{Replacing a response without replacing the reference state.}
Let $X_i$ be the full reference state at visit $i$, $E_p$ insert a change at row $p$, $F$ be the return and $y$ the local write. For the two architectures in this test, define
\[
 \mathcal T_i(\delta)=F(X_i+E_p\delta)_p-F(X_i)_p,\qquad
 \mathcal R_i(\delta)=y(X_i+E_p\delta)-y(X_i).
\]
We substitute $\mathcal T_0$ for each propagation step or $\mathcal R_1$ for each future read, or do both. This diagnostic uses the reference trajectory. The first 128 sources from the interval study receive a new angle of 0.0021. Fixing propagation is more disruptive on a typical source in both models (Table~\ref{tab:time-shift}). For Huginn the median response norm is only $4.31\times10^{-8}$. One source supplies 99.986\% of the summed propagation error, raising the ratio of sums to 47.71. The median alone would obscure this failure.

\clearpage
\section{Survey and Reconstruction Protocols}
\pdfbookmark[0]{Survey and Reconstruction Protocols}{bm-experimental-protocols}
\label{app:protocol}

\begin{table}[!ht]
\centering
\tabletype
\caption{\textbf{Samples for the survey, erasure and earlier forecasts.} Counts refer to sources unless marked as inputs. Rows describe analyses and may share data. Doses, heads and repeated loops are paired observations within a source.}
\label{tab:samples}
\begin{tabular*}{\linewidth}{@{\extracolsep{\fill}}lll@{}}
\toprule
\thd{Question} & \thd{Evaluation set} & \thd{Selection and reuse}\\
\midrule
Peak identity & 6,641 inputs & \parbox[t]{.52\linewidth}{\raggedright 576 calibration inputs. Row coverage uses a seven-domain subset of 5,873.}\rule[-3pt]{0pt}{0pt}\\[2pt]
Block transitions & 1,408 inputs & \parbox[t]{.52\linewidth}{\raggedright A subset of the peak survey, 128 source groups per domain.}\rule[-3pt]{0pt}{0pt}\\[2pt]
Parcae takeover & 128 & \parbox[t]{.52\linewidth}{\raggedright Freeze units on eight pilot sources, check 16 first-position switches, then scan held-out matrices.}\rule[-3pt]{0pt}{0pt}\\[2pt]
\addlinespace[3pt]
Pulse and template & 128 inputs & \parbox[t]{.52\linewidth}{\raggedright One clean reference position per text. Eight pilot inputs set the template.}\rule[-3pt]{0pt}{0pt}\\[2pt]
Writer 5410 & 112, then 80 & \parbox[t]{.52\linewidth}{\raggedright Select on 32. The 112 also test transfer one loop earlier.}\rule[-3pt]{0pt}{0pt}\\[2pt]
Two projections & 544 & \parbox[t]{.52\linewidth}{\raggedright Twelve pilot and 60 screening sources precede confirmation. Of the 544, 96 select writers and 144 others test them.}\rule[-3pt]{0pt}{0pt}\\[2pt]
Signed edits & 128 inputs & \parbox[t]{.52\linewidth}{\raggedright A separate loop-4 comparison. Classifying pairs by their later winner is retrospective.}\rule[-3pt]{0pt}{0pt}\\[2pt]
\addlinespace[3pt]
Unit 3069 & 174, then 128 & \parbox[t]{.52\linewidth}{\raggedright Test the effect of silencing, then test a frozen activity predictor on other sources.}\rule[-3pt]{0pt}{0pt}\\[2pt]
Delayed benefit & 64 & \parbox[t]{.52\linewidth}{\raggedright Fit on 32 others. The same 64 supply the loss pairs, equal-peak check and local key analysis.}\rule[-3pt]{0pt}{0pt}\\[2pt]
Prefix comparison & 64 & \parbox[t]{.52\linewidth}{\raggedright Separate texts with the same suffix under three prefixes.}\rule[-3pt]{0pt}{0pt}\\[2pt]
\addlinespace[3pt]
Loop predictor & 128 & \parbox[t]{.52\linewidth}{\raggedright Two sets of eight interventions per source. The comparisons in Table~\ref{tab:forecasts} reuse these predictions.}\rule[-3pt]{0pt}{0pt}\\[2pt]
Delayed transfer & 64 & \parbox[t]{.52\linewidth}{\raggedright Four states per input. The timing choice reuses these sources.}\rule[-3pt]{0pt}{0pt}\\[2pt]
Curve features & 32 & \parbox[t]{.52\linewidth}{\raggedright First-token subset of delayed transfer. Fit on 48 other sources.}\rule[-3pt]{0pt}{0pt}\\[2pt]
\bottomrule
\end{tabular*}
\end{table}

\begin{table}[!ht]
\centering
\tabletype
\caption{\textbf{Unified notation across sections.} Core symbols are reserved consistently across the main text; appendix-local conventions are noted in the bottom rows.}
\label{tab:notation}
\begin{tabular*}{\linewidth}{@{\extracolsep{\fill}}lll@{}}
\toprule
\thd{Section} & \thd{Symbols} & \thd{Meaning}\\
\midrule
\ref{sec:measures} & $s=(r,\ell,\iota)$, $\mathcal H$ & Site (loop $r$, block $\ell$, readout point $\iota$), stored residual history\\
& $H_s$, $m_{c,s}$, $M_{c,s}$ & Residual matrix, peak magnitude of channel $c$, global dominance margin\\
& $v_{c,s}$, $p_c(s)$ & Sequence vote, weighted dominance share at site $s$\\
\ref{sec:competition}, \ref{app:coupling} & $D(h)$, $\tilde h$, $(g_i,u_i)$ & RMS denominator, normalized row $\Gamma h/D(h)$, SwiGLU gate and up preactivations\\
& $F,S,I$ & Feature, scale, and interaction terms in fixed-denominator decomposition\\
\ref{sec:response} & $R_\perp$, $\mathbf d$, $\mathbf g_k^\perp$, $\Phi$ & Orthogonal radius, edit half-difference, projected gradient $Q_h\nabla f_k(h)$, two-axis basis\\
\ref{sec:history} & $M$, $h_c^{\setminus i}$ & Two-rival margin $|H[0,19]|-|H[0,13]|$, residual remainder excluding unit $i$\\
\ref{sec:function} & $\{J,B,L\}$, $\mu$, $\psi_i$, $\Sigma_{ij}$ & State partition, missing-part mask, logit response of part $i$, Fisher covariance\\
\ref{sec:time}, \ref{sec:prediction} & $\mathbf g_1$, $W_{\rm eff}$, $K$, $\varrho$, $w$, $t$ & Write gradient, $W_OW_V\Gamma_1$, gain-corrected norm, scale $\varrho$, direction, target dose\\
& $\beta,\lambda,\xi$ & Three exact attention-curve measurements $(b^\top w,\ell_w^\top w,w^\top Cw)$\\
\ref{app:control} & $p$, $j$, $(j,R_{\rm bg}n)$ & Anchor position, signed target, row with background radius $R_{\rm bg}$ and direction $n$\\
\ref{app:delayed} & $s,t_{\rm gate}$, $w_{\rm gate},w_{\rm up}$ & Appendix-local loop-4 entry projections and unit-3069 normalized input directions\\
\bottomrule
\end{tabular*}
\end{table}

\subsection{Model versions, sampling and units of analysis}
\pdfbookmark[1]{Model versions, sampling and units of analysis}{bm-model-versions--sampling-and-units-of-analysis}

All model weights remain fixed. Table~\ref{tab:revisions} gives the checkpoint identifiers and the sites used in the endpoint comparison. We count tokens, hidden coordinates and MLP units from zero. We count loops and blocks from one. The block traces index each execution separately, including executions of a shared block with different parameters elsewhere in the computation, such as depth-dependent routing. We keep the native prelude, coda and interface maps.

\begin{table}[!ht]
\tabletype
\caption{Checkpoints, revision prefixes and terminal readouts. Each readout precedes the final output normalization. The three Ouro checkpoints belong to one model family.}
\label{tab:revisions}
\centering
\begin{tabular*}{\linewidth}{@{\extracolsep{\fill}}lll@{}}
\toprule
\thd{Checkpoint} & \thd{Revision} & \thd{Terminal site in the three-loop or feedforward run}\\
\midrule
Ouro-1.4B Base     &\texttt{52335a0dad}& Third loop, final residual sum\\
Ouro-1.4B Thinking &\texttt{3aaa222425}& Third loop, final residual sum\\
Ouro-2.6B          &\texttt{1ed04250da}& Third loop, final residual sum\\
\addlinespace[2pt]
Huginn-0125        &\texttt{bb6621b65e}& After the second coda block\\
Parcae-1.3B        &\texttt{517f8e6add}& After projection and the output stack\\
ARLoop-1.2B        &\texttt{a29f310ac4}& After final depth aggregation\\
\midrule
Qwen2.5-1.5B       &\texttt{8faed761d4}& Block 28 output\\
OLMo 2-1B Base     &\texttt{a1847dff35}& Block 16 output\\
\bottomrule
\end{tabular*}
\end{table}

We tokenize each text with the checkpoint's tokenizer without adding special tokens or a chat template. We take the first 256 tokens at most, require at least two tokens for every checkpoint, and ignore padding. The held-out set contains 768 inputs each from WikiText-103 articles \citep{merity2016pointer}, GSM8K questions \citep{cobbe2021verifiers}, arXiv abstracts, FineWeb documents \citep{penedo2024fineweb}, UltraChat-200k user prompts \citep{ding2023chat} and CodeSearchNet Python functions \citep{husain2019codesearch}. It also includes 497 MBPP reference programs \citep{austin2021program} and 384 PAWS-X items in four languages \citep{yang2019paws}. The grouping keys include article or problem, registered web domain, prompt, code repository and aligned source sentence, as appropriate to the corpus. The calibration set uses 32 inputs each for the first four original domains (WikiText, GSM8K, MBPP and arXiv), 64 each for FineWeb, UltraChat and CodeSearchNet, and 64 PAWS-X items in four languages.

For the dense block traces we select 128 source groups per domain, retaining all four PAWS-X translations. This gives 1,408 inputs. They are a subset of the original evaluation and supply descriptive trajectories. The fixed-token branch measurements use a further five groups per domain with the same language weighting. We compare hooked and unhooked runs and retain the actual residual sums. The Qwen precision check uses 11 inputs, both branches of blocks 4 through 26, and matched token positions. Recomputing in FP32 changes the entire arithmetic path. The zero step at a BF16 addition with a nonzero recorded input can also be identified directly in the BF16 trace.

\paragraph{Tracking a loss and return of the lead.}
A channel's share uses one unit of weight per sequence, divided across tied peak entries, with equal weighting of sources within domain and then of domains. In Figure~\ref{fig:atlas} the peak is the weighted median of individual column maxima. For the retrospective counts in Sections~\ref{sec:measures} and~\ref{app:interfaces}, we instead use raw numbers of inputs and the first maximizing entry in row-major order, pairing the same 1,408 inputs by their identifiers. For example, 1,328 sequences have Ch4087 in the lead at Huginn's first-loop block 3. Of these, 897 lose it at block 4. To count returns at the original token we compare the two winning positions before the loss and after the return. The 55 fixed-token traces form a separate diagnostic sample.

\paragraph{Extending the horizon.}
Figure~\ref{fig:long} uses all 16 last-core-block outputs in a fixed 16-loop run per precision. We count a win using the deterministic maximizing channel and compute the mean of each candidate's per-input absolute peak, averaging first within source, then within domain and finally across eight domains. Each checkpoint has 44 inputs from 32 source groups, including four language versions of each of four PAWS-X items. The Parcae candidate here is Ch113, fixed by the precision study. Its high mean reflects variation across sources. At loop 3, the 32 source means in BF16 have median 1,152 and mean 6,313. We never pool these measurements with the larger three-loop study. Huginn and Parcae are read before the output stack. For ARLoop we retain the native three-loop routing schedule.

\paragraph{Kurtosis and rank.}
The projection analysis uses at most 24 uniformly spaced positions per sequence on the first 192 tokens, with paired positions across loops. We compute Pearson kurtosis over all sampled scalars within each layer, then take the geometric mean across layers. We use 6,000 paired input bootstrap draws with simultaneous 99\% bands. For the near-zero test, both RMS thresholds apply within token. We freeze the comparison scale at the corresponding layer and position in loop 1 for the fixed threshold. The rank analysis uses WikiText, GSM8K, MBPP and arXiv at the pre- and post-normalization sites, with and without centering over tokens, comparing loops 13--16 with 1--2. The residual exclusion diagnostic is separate, using the signed flattened matrix per input, recomputing both central moments and averaging the resulting kurtosis over sources. Its eight-loop time course is descriptive.

\subsection{Interventions on paths and sites}
\pdfbookmark[1]{Interventions on paths and sites}{bm-interventions-on-paths-and-sites}

\paragraph{Architectural interfaces.}
The Huginn intervention targets one reference row at the loop-2 adapter. We compute the two projected vector lengths, take one quarter of their minimum and scale the selected source to remove that length from its contribution. Each comparison uses the natural target position, with 10,000 bootstrap resamples of sources within domains. For the Parcae coda projection, the comparison edits channel 347 or applies an edit of matched magnitude to channel 342. In ARLoop, we retain the current partial and exchange the accessible history or the routing query and normalization parameters at the second block's MLP. The donor is the third pass through that block. Each comparison uses a same-input reference computation and replay controls.

\paragraph{Comparing physical phase, depth and input state.}
For Table~\ref{tab:readouts}, we use the same 55 inputs as the fixed-coordinate analysis. We hold out all rows of a source together and assign the 40 sources to five folds by hash. The response is the first-token write transformed by $f(x)=\operatorname{sign}(x)\log(1+|x|)$. We use weighted least squares with a $10^{-6}$ diagonal penalty. The first design encodes the physical layer, the second the layer--loop pair. The third adds $f(x)$, $f(x)^2$ and interactions of $f(x)$ with physical layer, where $x$ is the matching channel in the normalized or routed branch input. The two percentage changes use the previous model's error as denominator. This evaluation uses the observed branch input at each site. It cannot substitute for free prediction from the initial state.

\paragraph{Parcae feature paths.}
We first checked the MLP identities on 16 inputs using relative source changes of $\pm1,\pm2,\pm5,\pm10$ percent. A further 32 inputs supplied the sign analysis. The first-position and persistent noninitial groups were selected for their trajectories, so differences between these groups mix position and behavior. The full-matrix test draws 16 sources per domain after excluding the block traces and prioritizing different initial prefixes. It uses three loops, FP32 and matched initialization per input. The first-token observations represent 71 distinct first-token IDs. The four intervention arms have identical pre-MLP states and unique post-MLP global winners. The two selected units are also large natural writers. This experiment identifies the causal effect of their source-specific contributions without establishing superiority of one ranking algorithm over another.

\paragraph{Ouro pulses.}
The 128-input pulse cohort comprises WikiText and GSM8K inputs. Pulses occur before loop-end RMSNorm, with later loops unmodified. Each point in Figure~\ref{fig:pulse} uses the same clean reference token selected at loop 3. For pulse indices 1 and 2 that position is an offline reference. We use 2,000 paired source bootstrap replicates for the pointwise intervals. The static template after the loop-2 column erasure sets the reference position to $122.25$ and other positions to $-2.375$ before conversion to BF16. A separate matched perturbation changes another channel to approximate the per-token post-normalization displacement of a second erasure. The 32 inputs with separated first and peak positions are from a supplemental cohort.

\paragraph{Low-dimensional transfer.}
For the loop-5 intervention we use FP32. In 12 pilot pairs we subtract each recipient background from its matched donor after both have been scaled to the donor radius. We stack these differences without centering and freeze the leading right singular vectors. The two screening cohorts contain 32 and 28 sources. We use their variability to set the confirmation sample size. The 544 new sources comprise 232 GSM8K, 80 MBPP and 232 WikiText inputs. We retain the screening weights $22/60,20/60,18/60$ in this order and resample within domains. The unweighted ratio is 86.8\%. The family of four one-sided comparisons includes the 80\% threshold, advantage over random rotations in each direction and a positive reverse effect. Each uses tail probability 0.0125.

The block and unit study reuses these sources. Selection on 96 inputs precedes interventions on 144 disjoint inputs. We rank units within a layer by the absolute domain-weighted mean of the interaction of direction and norm in their contributions to the target, with the denominator held at the baseline for that norm. We compare the selected units with random groups matched on the size of the edit to intermediate products. A separate two-factor decomposition on the 544 sources compares neither coefficient, either alone and both together. The complementary coordinates are rescaled to keep the norm fixed in all four conditions. Table~\ref{tab:units} uses the same source order and domain weights in every contrast, with 12,000 paired bootstrap draws within domains. We recomputed the intervals for the effects remaining after intervention from the source-level differences.

\subsection{Functional outcomes and prediction}
\pdfbookmark[1]{Functional outcomes and prediction}{bm-functional-outcomes-and-prediction}

\paragraph{Sign and geometry.}
On 128 distinct prefixes, the reference position is chosen by channel 199 in clean loop 3. We erase it before that loop's final normalization. At the fourth block output of loop 4, write the damaged row as $z=(j,b)$ and the clean row as $(j_C,b_C)$. Set $n=(j,\|b_C\|b/\|b\|)$, $D=\|z\|n/\|n\|$, and $D^- = D-2D_{199}e_{199}$. These are norm matched to each other but have different distances to $z$. We use the full-matrix row-major argmax before the loop-4 final normalization and mean full-sequence loop-8 NLL. The loss interval is adjusted over eight rotation contrasts. The extra partition by the observed winner reuses these inputs.

\paragraph{Shared writer.}
The selection of unit 5410 in loop 4 uses 32 discovery sources. The main 112-source sample draws on WikiText, GSM8K, MBPP and CodeSearchNet. Each measured loop is paired with a separate erasure at the preceding boundary, always using the clean loop-3 peak location. A further 80 sources test the symmetric clean and damaged interventions. The projected transfers one loop earlier reuse the 112 sources and the frozen basis learned for loop 5. The sign endpoint there is the contribution of the unit, whereas the 544-source study measures the loop-end coordinate.

\paragraph{Matched damage and recruitment.}
The 174-source test of silencing uses equal numbers of WikiText articles and code repositories. We check the first-position and second-position peak strata respectively. We select candidates on separate inputs before running silencing tests. For alternative perturbations, we first search doses using the KL divergence from the unperturbed model. We retain a pair when this divergence is within 0.10 and its increase in NLL is within 0.25 nats per token of the corresponding erasure. We then measure unit activity and silencing cost. The $60^\circ$ setting measures the angle of the perturbation with the background vector. The sequence-wide control can also damage later positions directly.

We froze the projection predictor before observing the responses on 128 new sources. The 12 conditions per source include clean execution, erasure, retaining 5\% or 12.5\% of the target, seven local background perturbations and a sequence-wide noise condition. The local changes include radial, oblique and orthogonal perturbations. Subtracting each condition mean from both observed and predicted magnitudes gives a descriptive $R^2$ of 0.732. Under separate stress tests that force the orthogonal projection $t_{\rm gate}$ of Eq.~\eqref{eq:trigger} to $\pm0.29$, the single-variable fit gives $R^2=-4.226$. A fit using both projections gives 0.558. A useful trigger under natural and moderate perturbations can leave other sensitivities unresolved.

\paragraph{Paired suffix loss.}
The 64 fixed-length inputs have distinct source texts and distinct prefixes through the target position. We average over 46 queries per WikiText example and 45 per code example. We calculate the edit in FP64 and return to FP32. For an angular displacement $\theta$ and a uniformly sampled unit tangent $\hat v$, the random control uses $\cos(\theta)n_R+\sin(\theta)\hat v$. We use one random direction per recipient and transfer direction. Intervals for the directional contrasts use 20,000 paired resamples within the two groups and a Bonferroni correction for 24 contrasts. The same-peak analysis reuses the stored states, verifying every entry of column 199 and the full global maximizer set. Other statistics of the edited row can differ. Cost in Figure~\ref{fig:ouro}a is the silenced loss minus active loss. At loop 4 we read these trajectories directly. At loops 5 and 8 we use the two complete assignments at the loop-4 cut. Each pointwise interval resamples sources within the two strata. Pairing the direction of the cost across times is retrospective. The projection and random edits in panels (b) and (c) share the silenced recipient, and their contrast is random loss minus directed loss. The two protocols were run separately on the same sources. The largest absolute discrepancy in the reference suffix losses across runs is below $4.4\times10^{-6}$.

\paragraph{Question answering.}
We keep the 546 ARC-Easy validation items with four choices labeled A through D. We score the four space-prefixed letters following the answer cue. The 192 intervention items were selected by ID hash before scoring and contain 63 distinct first-token IDs. For the intact model the paired accuracy change from loop 4 to loop 8 is $-2.38$ percentage points, with an interval of $[-4.91,0.26]$ when resampling by first-token ID. The transfer uses the text-derived direction and a coefficient from the same question's active trajectory. The edit does not see the answer label. Figure~\ref{fig:arc} displays paired differences resampled by first-token ID, retaining item weights within groups. The intervals use Bonferroni adjustments for 14 accuracy comparisons on the damaged subset and three on the clean evaluation. Of the 192 intervention items, 139 show no correctness difference between active and silenced runs at either readout.

\subsection{Forecasts and temporal interventions}
\pdfbookmark[1]{Forecasts and temporal interventions}{bm-forecasts-and-temporal-interventions}
\label{app:forecast}

\paragraph{Free prediction.}
The 64-number model was fit on 174 earlier sources with 33 interventions, using trajectories from loops 4 through 10. Two development sets of 48 and 128 sources were used for model selection. The selected residual MLP predicts the next loop's compressed state from its own state and the preceding position where visible. It was trained first with direct supervision and then with free rollouts. The representation uses fixed directions fitted to background states. Neither input ID nor intervention identity is supplied to the model.

The held-out set comprises 64 WikiText articles and 64 CodeSearchNet repositories. At the loop-3 boundary we scale the target by a signed retention fraction and rotate the resulting background toward or away from the second axis of Eq.~\eqref{eq:trigger}. For a specified pair of positive magnitudes $(a,b)$, the eight settings are retention $\pm a$ alone and the combinations of $0,\pm a$ with rotations of $\pm b$ radians. The familiar and new settings use $(0.075,0.30)$ and $(0.09,0.24)$ respectively. All predictions were saved before evaluating future states. For the post hoc loop-5 swap, each of the four joint sign combinations defines a pair consisting of the familiar and new dose. We test both directions for each pair. The target value agrees bitwise and the maximum gain-corrected radius difference is $6.33\times10^{-7}$.

\paragraph{Attention--MLP feedback.}
We use a separate blockwise predictor that reconstructs a full input before each original block and recompresses its output. We pair its loop-9 block-24 readout with the uncompressed model's readout under the same input and perturbation. We substitute one attention update into the other trajectory in each direction. The four units 4320, 2168, 2897 and 5108 were selected on earlier data by alignment with the write response. At test time we lock their SwiGLU products to the recipient baseline and recompute the output projection and normalization. For original responses $y$ and responses $b$ after blocking, the reported reduction is $1-\langle y,b\rangle/\norm y^2$ on the compressed recipients. The 998 opposite responses include 996 that were opposite before blocking.

\paragraph{Delayed transfer.}
We use 64 sources, equally split between first-position WikiText and second-position Python, with four states per input obtained by crossing retention $\pm0.083$ and rotation $\pm0.265$ radians. Four pairs in both transfer directions yield eight ordered comparisons per source. The loop-9 angle experiment follows an earlier search across time windows and uses the same inputs. Its interval resamples sources within groups. All 512 comparisons contribute to the alignment, including pairs whose final signs agree. With angle transfer alone, the alignment is 0.661. Measuring its effect by removal from the full swap gives 0.758. The symmetric estimate averages these two contrasts.

\bigskip
\section{Evidence Behind the Peak Comparison}
\pdfbookmark[0]{Evidence Behind the Peak Comparison}{bm-evidence-behind-the-peak-comparison}
\label{app:discovery}
\subsection{Kurtosis, near-zero rates and effective rank}
\pdfbookmark[1]{Kurtosis, near-zero rates and effective rank}{bm-kurtosis--near-zero-rates-and-effective-rank}
\begin{figure}[!ht]
\centering
\includegraphics[width=\textwidth]{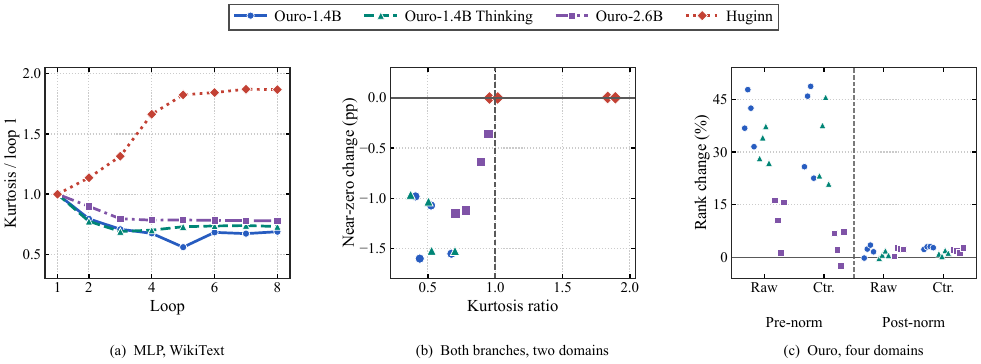}
\caption{\textbf{Three measurements of a changing representation.}
(a) Layerwise geometric mean of MLP kurtosis relative to loop 1, through loop 8. (b) Endpoint kurtosis ratios and changes in the fraction within 1\% of each token's current RMS, in percentage points. Each marker represents a checkpoint, branch and domain. The endpoints are loop 4 for Ouro and loop 32 for Huginn. (c) Effective rank changes from loops 1--2 to 13--16 in Ouro. Each group shows four domains per checkpoint, for raw and token-centered matrices, before and after loop-end normalization. The panels use different readouts.}
\label{fig:statistics}
\end{figure}

\paragraph{Decoupling kurtosis from near-zero sparsification.}
For a nonconstant vector with $N$ entries, let $z_i$ be the centered values and $a_i=z_i^2/\sum_j z_j^2$. Its Pearson kurtosis is
\[
 \kappa=N\frac{\sum_i z_i^4}{(\sum_i z_i^2)^2}
       =N\sum_i a_i^2.
\]
A single entry can increase its share of the centered energy while the number of values close to zero stays fixed. The sparsification interpretation of a kurtosis curve therefore makes a separate empirical prediction about the mass near zero.

We examine that prediction at attention output and MLP down-projections in the shared blocks of three Ouro checkpoints and Huginn-0125 \citep{zhu2025ouro,geiping2025recurrent}. For each of WikiText and GSM8K, we take 768 inputs and use the same sampled token positions across loops. We pool within each physical layer, compute its kurtosis, and take the geometric mean over layers. Our comparison tests the interpretation of the center panel of Figure~2 in \citet{chen2026put} under explicit measurement choices. The original panel leaves the precise reduction across layers unspecified.

All 12 Ouro endpoint estimates fall below their first-loop values. Simultaneous 99\% intervals support a decline in 11. Huginn's MLP kurtosis nearly doubles in both domains, while its attention kurtosis changes little. The trajectories vary less at later measured depths (Figure~\ref{fig:statistics}a). In a descriptive check, the largest ratio of maximum to minimum across loops 6--8 in Ouro is 1.051. Across Huginn's measured loops 12, 16, 24 and 32 it is 1.007. These short windows characterize the observed flattening.

The aggregation itself can even reverse the trend. In Ouro-2.6B attention on WikiText, the loop-4 to loop-1 kurtosis ratio is 0.895 under the layerwise definition and 2.84 if we pool all layers before taking the fourth moment. Layers with different scales contribute differently to these estimates.

\paragraph{Direct tests of near-zero mass and rank.}
We measure the fraction of scalars whose absolute value is at most 1\% of the token's RMS. We use both the current RMS and a reference frozen at loop 1. Across the 256 comparisons to the first loop, the largest simultaneous 99\% upper bound for an increase is 0.007 percentage points under the current scale and 1.502 points under the fixed scale. Both are below the prespecified five-point threshold for a large shift. The two definitions can give opposite signs for a small change.

A separate test asks whether token representations lose effective dimensions. We compute $r_{\rm eff}=\exp(-\sum_i p_i\log p_i)$ with $p_i=\sigma_i/\sum_j\sigma_j$ for the singular values of each token-by-channel matrix \citep{roy2007effective}. In 44 of 48 Ouro comparisons, the simultaneous 99\% interval supports an increase from the early to the late window (Figure~\ref{fig:statistics}c). This measurement concerns a matrix over tokens. The number of measurements needed to predict a single future write is a separate question.

\begin{figure}[!ht]
\centering
\includegraphics[width=.50\linewidth]{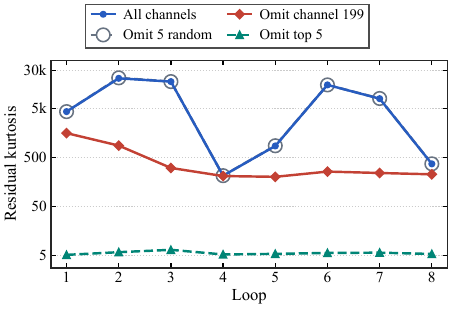}
\caption{\textbf{Recomputing kurtosis without a channel.} We omit selected columns from the statistic on each recorded loop-end residual, before normalization. The network follows its natural trajectory throughout. Points are means across 64 WikiText inputs to Ouro-1.4B Base. The scale is logarithmic.}
\label{fig:omit}
\end{figure}
\paragraph{Single-column sensitivity of the fourth moment.}
We now change sites. At the loop-end residual of Ouro-1.4B we recompute kurtosis per sequence, omitting selected columns from the statistic. In WikiText (Figure~\ref{fig:omit}) the ratio of the largest to smallest loop mean is 96.9 across eight loops. It falls to 7.8 without channel 199. The same contrast on GSM8K is 124.6 versus 6.1. Excluding five random columns yields ratios of 98.9 and 125.8. Excluding the five highest-peak columns at each input and loop leaves ratios of 1.27 and 1.38.

There is a clue in the exception. At loop 4 on WikiText, removing channel 199 barely changes mean kurtosis, from 213.4 to 209.8. Yet in 49 of 64 inputs no other column has a larger absolute peak. A channel can hold the maximum even when removing it has little influence on the fourth moment. This distinction motivates the sequence vote in Eq.~\eqref{eq:dominance}.

\subsection{A winning column and its token coverage}
\pdfbookmark[1]{A winning column and its token coverage}{bm-a-winning-column-and-its-token-coverage}

\newcommand{\rowdata}{%
WikiText & 99.54 & 99.87 & 0.61 & 94.52 & 99.54 & 100.00 & 0.23 & 95.28 & 90.49 & 91.02 & 0.62 & 89.72 \\
GSM8K & 99.61 & 99.61 & 0.02 & 96.34 & 99.61 & 99.61 & 0.02 & 97.70 & 91.02 & 91.41 & 0.20 & 90.84 \\
arXiv & 99.61 & 99.87 & 0.72 & 99.68 & 99.61 & 99.87 & 0.08 & 99.77 & 88.22 & 88.28 & 0.20 & 97.86 \\
UltraChat & 99.48 & 99.48 & 0.33 & 94.31 & 99.48 & 99.48 & 0.11 & 94.52 & 99.02 & 99.09 & 0.17 & 91.64 \\
PAWS-X & 99.80 & 100.00 & 0.02 & 81.25 & 99.80 & 100.00 & 0.03 & 84.33 & 77.07 & 78.06 & 0.51 & 82.85 \\
MBPP & 18.11 & 18.11 & 1.90 & 96.46 & 18.11 & 18.11 & 2.28 & 97.07 & 99.80 & 99.80 & 0.00 & 90.72 \\
CodeSearchNet & 1.14 & 1.14 & 0.93 & 96.46 & 1.14 & 1.14 & 1.06 & 97.18 & 100.00 & 100.00 & 0.01 & 91.98 \\
\midrule
Mean & 73.90 & 74.01 & 0.65 & 94.15 & 73.90 & 74.03 & 0.54 & 95.12 & 92.23 & 92.52 & 0.24 & 90.80 \\%
}

\begin{table}[!ht]
\tabletype
\centering
\caption{\textbf{The dominant channel can win very few rows.} Ch199 wins every full matrix at the third core exit in this seven-domain subset. All entries below are percentages. Peak 0 is the share of sequence peaks at the first token. First is the share of first tokens where Ch199 ranks first. For noninitial tokens, Top 1 and Top 16 give the mean within-sequence fractions of rows where Ch199 reaches each rank. Ties count at the best rank.}
\label{tab:rows}
\tabletype\setlength{\tabcolsep}{2.85pt}
\begin{tabular*}{\linewidth}{@{\extracolsep{\fill}}lrrrrrrrrrrrr@{}}
\toprule
&\multicolumn{4}{c}{Ouro-1.4B Base}&\multicolumn{4}{c}{Ouro-1.4B Thinking}&\multicolumn{4}{c}{Ouro-2.6B}\\
\cmidrule(lr){2-5}\cmidrule(lr){6-9}\cmidrule(l){10-13}
\thd{Domain} & Peak 0 & First & Top 1 & Top 16 & Peak 0 & First & Top 1 & Top 16 & Peak 0 & First & Top 1 & Top 16\\
\midrule
\rowdata
\bottomrule
\end{tabular*}
\end{table}

\paragraph{Sequence dominance and token coverage.}
The seven-domain subset excludes FineWeb. Each checkpoint contributes 665,406 noninitial positions. For each token we rank channel 199 against all channels in that row by absolute value. It rarely finishes first, yet ranks in the top 16 at more than 90\% of noninitial positions on average (Table~\ref{tab:rows}). Across the 17,619 checkpoint--input pairs there is no sequence where it ranks first at 90\% or more of all positions. The regularity appears when each sequence contributes a single maximum.

\paragraph{Margin bounds for winner stability.}
For two states $H,H'$ on the same sequence, let $\eta=\max_{i,k}|H'_{ik}-H_{ik}|$. The inequalities
\begin{equation}
 |m'_c-m_c|\leq\eta,\qquad |M'_c-M_c|\leq2\eta
 \label{eq:gap}
\end{equation}
follow by applying the triangle inequality before each maximum. A dominance margin greater than $2\eta$ survives the perturbation. For a population, changes in a channel's share satisfy
\begin{equation}
 |p'_c-p_c|\leq \Pr_x\{|M_c(x)|\leq 2\eta(x)\}.
\end{equation}
Outside this event the channel either keeps all the vote or keeps none of it. We therefore retain individual margins. We also track which inputs change their vote. With $\Delta v_c=v'_c-v_c$ we have
\[
 p'_c-p_c=\E\max(\Delta v_c,0)-\E\max(-\Delta v_c,0).
\]
Large gains and losses can cancel in the average. Paired measurements expose both terms.

\subsection{Architectural interfaces and phase}
\pdfbookmark[1]{Architectural interfaces and phase}{bm-architectural-interfaces-and-phase}
\label{app:interfaces}

\paragraph{Contributions at a fixed position.}
If a branch writes $w$ into row $h$, we record the actual residual sum $h_{\rm sum}$ and any subsequent transform $N$. The change in a coordinate obeys
\begin{align}
 h'_c-h_c
 &=w_c + \big((h_{\rm sum})_c-h_c-w_c\big) \nonumber\\
 &\quad + \big(N(h_{\rm sum})_c-(h_{\rm sum})_c\big).
 \label{eq:ledger}
\end{align}
The middle term is addition rounding. The last term vanishes when $N$ is the identity. We measure each term on a fixed token before aggregating over inputs. At a linear interface $h'=A h+B e$, we record the projected carry $A h$ and the injected input $B e$ separately. A column number shared by the source and destination of a projection need not identify the same feature.

For signed accounting we use 55 inputs from 40 source groups per model. Each trace fixes a token selected on the unperturbed pass. The population curves use moving peaks and a larger sample. We never subtract adjacent population medians to estimate a write.

\begin{figure}[!ht]
\centering
\includegraphics[width=.88\linewidth]{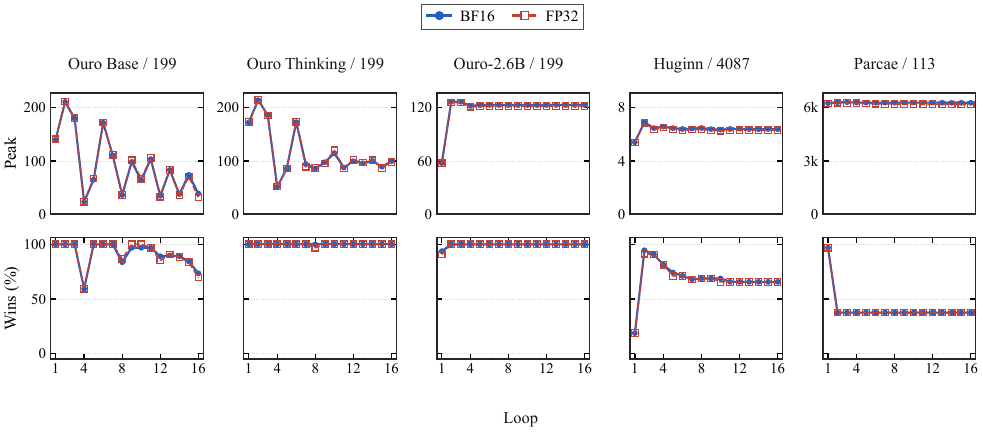}
\caption{\textbf{A three-loop lead can lapse and return at greater depth.} Each point reads the last core block of the indicated pass within a 16-loop run. Top, mean absolute peak of the indicated channel. Bottom, its share of deterministic sequence winners (\%). Filled circles and open squares use the same 44 inputs from 32 sources in BF16 and FP32. Overlap is common. This smaller paired study uses means, whereas Figure~\ref{fig:atlas} uses medians. ARLoop has a three-pass routing configuration.}
\label{fig:long}
\end{figure}
We extend the five checkpoints with native support for longer runs to 16 loops. At the last shared block in each pass we follow a fixed candidate across all 16 observations (Figure~\ref{fig:long}). We use a smaller paired precision study with four source groups per domain. The curves describe those sources.

Ch199 in Ouro-1.4B Base drops from a 100\% share at loop 3 to 59.4\% at loop 4 and returns to 100\% at loop 5 in both precisions. At loop 16 the shares are 73.4\% and 69.5\%. The other two Ouro checkpoints both end with 100\% in each precision. In Huginn, Ch4087's mean absolute peak stays near 6.4 from loop 6 onward while its share continues to fall. In Parcae, Ch113 gives up its majority at the second pass even though its mean peak grows slightly.

\paragraph{Growth and decline can both lead to a switch.}
From block 26 to 27 of Qwen2.5-1.5B, channel 609 replaces channel 408 on 1,394 of the 1,408 traces. On every such input both peak magnitudes fall and the winning token moves. Channel 609 wins by falling less. In OLMo~2, the corresponding transition at blocks 4--5 occurs during growth. At the tracked coordinates the mean magnitudes of channels 705 and 1080 increase from 6.32 to 6.72 and from 3.60 to 7.16, respectively.

As formalized in Eq.~\eqref{eq:unified-state}, the state at a block boundary comprises the active residual matrix $H$, any fixed encoding $E$, and any accessible history $\mathcal H$, with routed input $\tilde h = R_s(H,E,\mathcal H)$ and update $H' = N_s(P_s(H,E,\mathcal H)+F_\ell(\tilde h))$. Where an architecture commits a residual block, $\mathcal H$ updates accordingly. Sharing $F_\ell$ leaves open how a site reads the rest of the state.

We test how well physical depth predicts a write. For each tracked channel and branch at the first token, we predict the signed log-transformed write from the block index, then add the loop index, then the actual input to the branch at that coordinate. In five folds grouped by source, adding loop identity lowers held-out root mean squared error in all 38 comparisons. Adding state lowers it in 36 (Table~\ref{tab:readouts}). The two exceptions are Huginn attention writes into channels 1782 and 3567.

\begin{table}[!ht]
\tabletype
\centering
\caption{\textbf{Predicting a write across inputs.} Median relative drop in held-out error from adding loop identity to physical block, then adding a scalar state readout. Each comparison is one channel and one branch. All loops occur in both training and test folds.}
\label{tab:readouts}
\setlength{\tabcolsep}{9pt}
\begin{tabular}{lrrr}
\toprule
\thd{Checkpoint} & \thd{Tests} & \thd{Loop} & \thd{State}\\
\midrule
Ouro-1.4B Base &4&12.3\%&53.6\%\\
Ouro-1.4B Thinking &4&8.8\%&58.3\%\\
Ouro-2.6B &4&49.1\%&23.6\%\\
Huginn-0125 &10&12.8\%&5.9\%\\
Parcae-1.3B &10&94.0\%&3.5\%\\
ARLoop-1.2B &6&74.3\%&0.8\%\\
\bottomrule
\end{tabular}
\end{table}

On 11 pilot inputs, we also replayed the first two core blocks in the three Ouro checkpoints, Huginn and Parcae. Substituting the input state from another loop while retaining the receiving mask, positions and step count reproduced the donor writes at the measured coordinates. The Huginn and Parcae swaps start after the adapter. ARLoop needs the routing controls considered above. These checks identify what information reaches a shared block.

\paragraph{Persistence and accumulation precision.}
Qwen2.5-1.5B gives a particularly clear example of cancellation. At the token selected by channel 408 in block 3, the feedforward writes in blocks 2 and 3 average $-3{,}092$ and $-3{,}409$. At block 27, the feedforward update nearly cancels the accumulated negative residual. By the end of block 28 the mean absolute activation is 21.72. The intermediate plateau has a numerical component. In a matched precision diagnostic, 462 of 506 intermediate branch observations had a nonzero BF16 write but no change in the stored residual. All 462 changed under FP32 accumulation in the FP32 run.

\paragraph{Two ways of introducing a new peak.}
A projection can create a new peak before the next block has made any residual update. At the exit of Parcae's recurrent core, we track the token selected by channel 347 after the first output block. At that token the core-to-output projection produces a mean absolute value of about 83,000 in channel 347. On 192 further sources, attenuating the projected channel by 25\% reduces its subsequent magnitude by 21,804 more than an equal-size edit to channel 342 (95\% interval $[19{,}600,23{,}983]$). The output stack inherits the peak from its input projection.

In Huginn, the large contribution of the prelude input to Ch4087 at the loop-2 block-1 peak token raises a causal question. Does perturbing this term have a proportionally larger effect than perturbing the preceding state? On 64 held-out sources, we attenuate each path separately, removing a projected norm equal to one quarter of the smaller path norm. The difference in absolute magnitude at the first block output is only $-0.036$ (fixed-input arm minus carry arm, 95\% interval $[-0.068,-0.005]$).

\paragraph{Reading a history of residuals.}
ARLoop aggregates a window of earlier residuals by attention \citep{yao2026arloop}. At the second shared block, channel 19 has median peak magnitudes of 128, 1.44 and 123.5 in the current partial residual on successive passes. Its disappearance in the second pass could reflect a missing historical value or a change in how history is read.

We transplant components of the loop-3 routing computation into loop 2 at this MLP. On 152 held-out source groups, replacing history alone increases the magnitude of the target write by 0.43. Replacing the routing query and normalization parameters increases it by 43.97. Replacing both increases it by 45.09. The routing computation accounts for most of the observed intervention effect at this site. Reading only the partial residual would have missed this distinction.

\subsection{Coupling across tokens and models}
\pdfbookmark[1]{Coupling across tokens and models}{bm-coupling-across-tokens-and-models}
\label{app:coupling}

An unusually large entry changes both its own normalized value and the scale of all other entries \citep{zhang2019rms,qiu2026rescaling}. A simple deletion changes both at once. We instead edit the input that the MLP reads, keeping the residual path intact.

For the residual row $h$ entering the MLP, define
\[
 D(h)=\sqrt{\norm{h}^2/d+\epsilon},\qquad \tilde h=\Gamma h/D(h),
\]
where $\Gamma$ is the diagonal RMSNorm gain. Multiply source coordinate $k$ by $1+\delta$, giving $h'$. Define
\[
 \tilde h_D=\Gamma h'/D(h),\qquad q=D(h)/D(h').
\]
The four inputs $\tilde h,\tilde h_D,q\tilde h,q\tilde h_D$ isolate the original computation, feature change, common rescaling, and joint change. For a target write $f$ the resulting feature, scale and interaction terms are
\begin{align}
 F&=f(\tilde h_D)-f(\tilde h), \quad S=f(q\tilde h)-f(\tilde h), \nonumber\\
 I&=f(q\tilde h_D)-f(\tilde h_D)-S.
 \label{eq:coupling}
\end{align}
The total change is $F+S+I$. The decomposition is indexed by the source, target, token, loop and dose. In particular the feature term is measured with the original denominator.

Parcae's bias-free MLP applies $\phi(z)=\max(0,z)^2/2$ between linear maps. Positive homogeneity gives $f(qx)=q^2 f(x)$ for $q>0$. Consequently
\begin{equation}
 S=(q^2-1)f(\tilde h),\qquad I=(q^2-1)F.
 \label{eq:parcae}
\end{equation}
A change to the denominator rescales the feature response itself. On 16 pilot sources, three loops, two directions and eight nonzero doses, the maximum relative vector error of the interaction identity was $3.1\times10^{-7}$ or less. In networks with a second normalization at the branch output, we evaluate Eq.~\eqref{eq:coupling} on the actual branch write.

\begin{table}[!ht]
\caption{\textbf{The feature term reverses while the total stays negative.} Mean writes to Ch113 after increasing the magnitude of Ch1264 by 2\% in Parcae, aligned to the target sign at the MLP input ($n=32$). Terms are rounded independently.}
\label{tab:coupling}
\centering
\tabletype
\begin{tabular*}{.77\linewidth}{@{\extracolsep{\fill}}crrrr@{}}
\toprule
\thd{Loop} & \thd{Feature} & \thd{Scale} & \thd{Interaction} & \thd{Total}\\
\midrule
1 & $-0.370$ & $-13.417$ & $+0.001$ & $-13.786$\\
2 & $+0.238$ & $-2.580$ & $-0.001$ & $-2.344$\\
3 & $+0.228$ & $-2.254$ & $-0.001$ & $-2.027$\\
\bottomrule
\end{tabular*}
\end{table}

\paragraph{The sign of the perturbation matters.}
We selected a separate 32-source screen with equal numbers of first-position switches and noninitial persistent winners. We held the loop-1 reference token fixed. Table~\ref{tab:coupling} shows a reversal in $F$ from loop 1 to 2. The source value itself changes from negative to positive in all 32 inputs. Increasing its magnitude moves the signed source coordinate in opposite directions. Taking a central difference with respect to the \emph{signed} source value instead yields a positive feature slope on every input in all three loops. The mean slope falls from 0.0302 to 0.0072 to 0.0063. In this direction the scale response dominates each time.
\paragraph{Where the two units cease to explain the switch.}
A frozen affine baseline using the two signed input coordinates also classifies all the first-token switches correctly. Among 55 additional noninitial positions selected by pre-MLP competition from 54 sources, only one switches. At that position both selected contributions are zero. The signed values move from $+45.10$ and $-32.72$ to approximately $+26.73$ and $-44.49$. The same ranking change is possible through a different computation.

In a separate 64-source test, we attenuate the attention read of channel 1264 at token 0 by 10\% and measure the write to channel 113 at token 1. The feature and scale terms are $+0.00029$ and $-0.05038$. The next MLP responds by $+0.04631$ to the scale edit. Restoring the key and value reads recovers the downstream computation. Editing token 1 leaves token 0 unchanged, as required by the causal mask. None of the 64 global winners or positions change under the tested edits.

In Ouro-1.4B, a 10\% attenuation of channel 199 in the first token's loop-2 block-24 MLP read gives effects of $+0.0284$ and $-0.0253$ on the actual channel-1074 write. The joint difference is $+0.0019$ across 32 sources. The feature and scale interventions thus reveal substantial cancellation even when a joint edit has little net effect. The particular two-unit circuit above belongs to Parcae.

\bigskip
\section{Additional Intervention Evidence}
\pdfbookmark[0]{Additional Intervention Evidence}{bm-additional-intervention-evidence}
\subsection{Matching the edits behind the functional comparisons}
\pdfbookmark[1]{Matching the edits behind the functional comparisons}{bm-matching}
\label{sec:signed}

In Table~\ref{tab:pulses} the second erasure costs 3.598 nats per token relative to release (paired 95\% interval $[3.489,3.706]$). The two-level replacement costs 0.0072 more than release, with interval $[0.0034,0.0116]$. The matched control preserves Ch199 and approximates the post-normalization displacement of the second erasure on a different coordinate. All three contrasts share the same initial erasure. The template presupposes the clean reference location.

We reanalyze a separate intervention on 128 Ouro inputs to test whether an increase in peak frequency accompanies better prediction. After erasing the reference coordinate in loop 3 we follow the damaged trajectory to the output of block 4 in loop 4. We construct a direction by matching the background length to its clean value while preserving the target and the background orientation. We rescale this row to the damaged row's length. The resulting edit is positive at channel 199 in all 128 inputs. We compare it with a second edit that changes only the sign of that coordinate. These rows have equal norms and identical coordinatewise magnitudes.

The positive and negative edits give mean loop-8 losses of 2.292 and 4.381. The paired increase before rounding is 2.088 with a simultaneous 95\% interval of $[1.946,2.217]$. The loss contrast was specified before the readout. Grouping it by later winner identity is a post hoc analysis. The two interventions have different distances to the damaged state. The comparison asks whether the unsigned ordering tracks functional recovery. The edit changes the signed signal along with any subsequent change of rank. The effect of a patch depends on both the intervention and the metric \citep{zhang2023patching}.

\subsection{A local key intervention and a separate value restoration}
\pdfbookmark[1]{A local key intervention and a separate value restoration}{bm-keyinterventions}
\label{app:keys}

\paragraph{Key intervention.}
We use the 64 length-48 sources of Figure~\ref{fig:ouro}. For Figure~\ref{fig:routing} we retrieve the clean state after the loop-4 RMSNorm. We edit only the input to the anchor's key calculation in the next block. For a head with rotated query $q_i$, rotated anchor key $k_p$ and anchor weight $A_{ip}$, every term in the softmax except one stays fixed. Thus for $i>p$,
\[
  \log\frac{A'_{ip}}{1-A'_{ip}}-\log\frac{A_{ip}}{1-A_{ip}}
   =q_i^\top(k'_p-k_p)/\sqrt{128}.
\]
The key map includes the block's input RMSNorm and rotary position encoding. We compute the anchor weight and the Shannon entropy of the full causal distribution in nats. We average over 16 heads and strictly later positions, including the final query, then over sources. For the two damaged states we use the actual edits in Figure~\ref{fig:ouro}b,c. Omitting the last query to match the suffix loss positions retains the ordering on all 64 pairs.

\paragraph{Random control.}
Let $h$ be the anchor row before the block's input normalization, $J=199$, $a=|h_J|/\norm h$ and $v$ uniform on the unit sphere perpendicular to $h$. For $\hat v=a h/\norm h+\sqrt{1-a^2}v$, we remove $(\hat v^\top h)\hat v$. Since $\hat v^\top h=|h_J|$, this removal matches the coordinate deletion in displacement and remaining length. We average 32 draws per source. The mean change from random to coordinate deletion is $-28.84$ percentage points, pointwise 95\% interval $[-29.80,-27.78]$. For the two damaged states the directed minus random difference is $-3.03$ points $[-3.28,-2.79]$. We resample whole sources within the two strata 20,000 times. These comparisons are exploratory.

An explicit FP64 softmax and an independent FP32 causal attention implementation with identity values agree to within $6\times10^{-8}$ in mean mass per input for the four coordinate interventions, the clean state and the two damaged states. The clean attention write also agrees with the archived block output after subtracting its input and MLP addition to within $3\times10^{-6}$ at the tested coordinate. The intervention isolates a local read. No loss contrast is inferred from replaying this block alone.

\newcommand{\valuerows}{%
Queries and keys & $-0.001$ & $-0.021$ & $-0.019$ & $-0.036$ \\
Values & $+0.011$ & $+0.019$ & $-0.659$ & $-0.574$ \\
Values, restrict anchor output & $-0.002$ & $+0.035$ & $-0.024$ & $-0.120$ \\%
}

\begin{table}[!ht]
\centering
\tabletype\setlength{\tabcolsep}{9pt}
\caption{\textbf{Restoring a projection input after a pulse.} Change in loop-8 full-sequence NLL relative to an unrepaired pulse, in nats per token. Each column uses 16 inputs. Negative values favor restoration. First and later refer to the anchor position.}
\label{tab:value}
\begin{tabular}{lrrrr}
\toprule
&\multicolumn{2}{c}{\thd{Loop-2 pulse}}&\multicolumn{2}{c}{\thd{Loop-3 pulse}}\\
\cmidrule(lr){2-3}\cmidrule(lr){4-5}
\thd{Restore at next block} & \thd{First} & \thd{Later} & \thd{First} & \thd{Later}\\
\midrule
\valuerows
\bottomrule
\end{tabular}
\end{table}

\paragraph{Value restoration.}
Table~\ref{tab:value} uses separate full-model runs. After a pulse we restore the clean normalized Ch199 input to the indicated projections at the anchor in the next loop's first block. In the last row we start from value restoration and retain only the resulting Ch199 change at the anchor's raw attention output, before branch normalization. The other positions retain their value intervention outputs. Much of the loop-3 benefit disappears under this restriction. These runs change a different site and measure a different endpoint from the clean key intervention.

\subsection{State conditions recruiting unit 3069}
\pdfbookmark[1]{State conditions recruiting unit 3069}{bm-which-states-recruit-unit-3069-}
\label{app:trigger}

When we lower $s$ to 0.015 in Appendix~\ref{app:delayed}, mean absolute product falls from 0.888 to 0.006. Patching only the strong gate and up reads into the weak state improves NLL by 1.095. Replacing the low-projection row with its high-projection counterpart instead worsens NLL by 0.563 nats per token.
\begin{table}[!ht]
\tabletype
\centering
\caption{\textbf{Matched prediction damage, different dependence on unit 3069.} Magnitude is the unit's absolute product relative to the erasure reference. Cost is the change in loop-8 NLL from silencing it. The last column reports the erasure cost on the same subset.}
\label{tab:damage}
\setlength{\tabcolsep}{9pt}
\begin{tabular}{lrrrr}
\toprule
\thd{Perturbation} & $n$ & \thd{Magnitude} & \thd{Cost} & \thd{Erasure cost}\\
\midrule
Amplify background &171&67.2\%&0.634&0.960\\
Add at $60^\circ$ &148&17.0\%&0.235&0.966\\
Sequence-wide noise &151&0.54\%&0.006&0.995\\
\bottomrule
\end{tabular}
\end{table}

\begin{figure}[!ht]
\centering
\includegraphics[width=.49\linewidth]{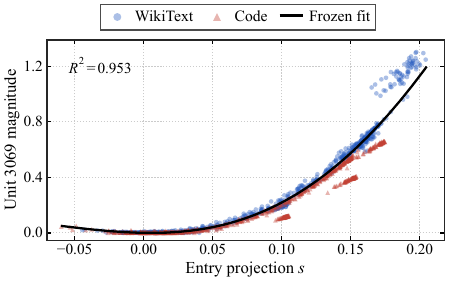}
\caption{\textbf{A projection measured before attention predicts a later MLP response.} Points are 12 conditions for each of 128 held-out sources. The curve uses coefficients frozen on separate data. Points with the same projection can still differ in activation.}
\label{fig:trigger}
\end{figure}

\paragraph{Predicting the unit from the incoming state.}
Attention intervenes between this measurement and the MLP. To predict the unit's product before attention runs, we fit a response on earlier data.
\begin{align}
 \widehat p(s)={}&\operatorname{SiLU}(-0.0971+9.2867s)\nonumber\\
 &{}\cdot(-0.00094-3.7602s).
\end{align}
For 128 new sources and 12 prespecified states each, the magnitude predictor $|\widehat p|$ attains $R^2=0.953$ (Figure~\ref{fig:trigger}). Evaluating the input formula while ignoring attention already gives 0.949. The utility of $s$ is that we can manipulate it directly. The one-variable fit breaks under deliberately extreme settings of $t_{\rm gate}$ (Appendix~\ref{app:protocol}).

\paragraph{Recovery through an alternative state.}
On the 128-source test of setting $t_{\rm gate}=-0.29$, let $L_C$, $L_Z$ and $L_{t,\text{off}}$ be mean loop-8 full-sequence NLL in the clean model, after erasure alone, and after erasure followed by the constructed state and a one-time 3069 blockade. These are 2.3745, 4.8872 and 2.4335 nats per token. The recovered fraction $(L_Z-L_{t,\text{off}})/(L_Z-L_C)$ is 0.9765. Silencing adds 1.0116 nats per token in the erased state and just 0.00075 in the constructed state. The intervention changes the state available to other units, so it does not identify a unique alternative circuit.

\subsection{How the signal reaches later tokens}
\pdfbookmark[1]{How the signal reaches later tokens}{bm-how-the-signal-reaches-later-tokens}
\label{app:prefix}

The suffix readout gives us a way to test communication. At the moment of a single-row edit, all later rows are identical. A position-wise output head would give identical logits there. For the predictions to change, a subsequent operation must transmit information across positions.

We take 64 sequences in another cohort and place the same target token at the beginning, after \texttt{def}, or after \texttt{The}. From the target onward, the 47 token IDs are identical across conditions. We score the same 45 later labels. During loops 5 through 8 we transfer only the anchor's key or only its value to the later queries, using the full-row donor from the active run.

With the target first, value transfer lowers loss by 0.945 nats per token and key transfer raises it by 0.449. After \texttt{def}, key transfer lowers loss by 0.509 and value transfer lowers it by 0.170. On 49 of 64 inputs, the comparison changes from favoring values to favoring keys, and none switch in the opposite direction. After \texttt{The}, both effects have magnitude below 0.03. Repeating the comparison with a donor carrying only the one-dimensional restoration retains the difference between contexts, but the key advantage after \texttt{def} is no longer resolved. The prefix changes which signals the downstream attention layers can use.

\subsection{Peak location during the background edit}
\pdfbookmark[1]{Peak location during the background edit}{bm-where-peak-at-edit}
\label{app:peakcohort}

Panels (b) and (c) of Figure~\ref{fig:ouro} use a text-defined anchor. The edits leave the peak unchanged even when it coincides with the targeted Ch199 entry. We partition the pairs by the peak record at the loop-4 cut, then by the two original input strata (Table~\ref{tab:pairedgroups}). The directed arm has lower suffix NLL in every pair at both readouts. The two arms agree on the sign of the anchor coordinate in loop 5, yet its mean absolute difference across arms is 1.698. This leaves a possible role for its magnitude.

\newcommand{\pairedrows}{%
All paired inputs & 64 & 0.413 & 0 & 1.046 & 13 \\
\midrule
Ch199 at anchor & 31 & 0.468 & 0 & 1.249 & 9 \\
Ch199 at another token & 2 & 0.620 & 0 & 0.815 & 0 \\
Ch1074 & 31 & 0.344 & 0 & 0.858 & 4 \\
\midrule
WikiText, initial token & 32 & 0.464 & 0 & 1.277 & 13 \\
CodeSearchNet, after \texttt{def} & 32 & 0.362 & 0 & 0.815 & 0 \\%
}

\begin{table}[!ht]
\tabletype
\centering
\caption{\textbf{Same peak, different future outcomes.} Each partition covers the same 64 inputs. Gain is mean random minus directed suffix NLL in nats per token. Opposite counts inputs with opposite signs at the edited token in Ch199. The partition by peak is retrospective. The two-input row is descriptive.}
\label{tab:pairedgroups}
\begin{tabular*}{.93\linewidth}{@{\extracolsep{\fill}}lrrrrr@{}}
\toprule
 & & \multicolumn{2}{c}{Loop 5} & \multicolumn{2}{c}{Loop 8}\\
\cmidrule(lr){3-4}\cmidrule(l){5-6}
\thd{Subset} & \thd{Inputs} & \thd{Gain} & \thd{Opposite} & \thd{Gain} & \thd{Opposite} \\
\midrule
\pairedrows
\bottomrule
\end{tabular*}
\end{table}

\subsection{Feedback at a late block}
\pdfbookmark[1]{Feedback at a late block}{bm-feedback-at-a-late-block}
\label{app:feedback}

An earlier blockwise predictor gave a clue to where errors accumulate. On 1,024 comparisons it made 25 sign errors at loop 8 and 106 at loop 9. Skipping only the last compression at loop 9 left all 106 errors in place. Keeping the preceding trajectory at full width and compressing only at the last block left four errors. Substituting the correct attention write at the target while holding the MLP write fixed corrected 59 of the original errors and introduced eight new ones. Allowing the MLP to recompute corrected none of them and introduced two. What had the MLP done with the correction?

 In a separate diagnostic at block 24 of loop 9, we hold the input residual fixed and substitute only the channel-199 attention write from a paired trajectory. We then recompute the MLP. Write $\Delta a$ and $\Delta m$ for changes in the two writes. On a new 128-source batch, $\Delta a\Delta m<0$ in 1,022 of 1,024 cases with a compressed trajectory as recipient, and in 1,008 cases with the full trajectory as recipient.

Freezing changes in four intermediate products removes 90.6\% of the response along its original direction, yet 998 responses still oppose the attention change. A 13-unit approximation frozen on earlier data predicted the signs of both exceptional same-direction responses in the new batch. Its magnitude estimates were less precise. For one exception it predicted $+0.01792$ against an observed $+0.00171$. Reducing the size of a response and reversing its direction are different causal tests.

\subsection{Comparing forecasts at fixed horizons}
\pdfbookmark[1]{Comparing forecasts at fixed horizons}{bm-comparescores}
\label{app:compare}

\paragraph{Free forecasts.}
Table~\ref{tab:forecasts} reuses predictions saved before the future states were scored. We recomputed the scores of all 49 archived configurations at 13 depths on familiar and new doses, keeping the original selection. The table adds descriptive comparisons to the original decision rule. Persistence retains the signed value at entry to loop 4. The full-width reference receives only position and intervention, applied to a clean training mean. Its cost includes propagating the entire hidden state. In contrast, the two learned loop updates propagate 64 scalars. Their training also differs in schedule, loss and batch construction, so the contrast cannot isolate one training decision.

The blockwise methods retain the target, a background length and either 63 or 127 projections. They reconstruct inputs to actual network blocks. The earlier and extended projectors use different collections of training trajectories. The wider projection extends the latter. The selected model had to clear $R^2=0.8$ and reduce mean squared error relative to each of the two 65-scalar fitted projectors and the full-width reference at both loops 12 and 16 on new doses. None of the eight simultaneous lower bounds cleared its threshold. At loop 16, squared error for the mean-entry reference minus that for the selected model was $-51.92$ with simultaneous 95\% interval $[-79.45,-24.85]$. This reference predicts no within-group variation. Appendix~\ref{app:feedback} examines a distinct failure of a blockwise update.

\newcommand{\proberows}{%
Persistence & $0.899$ & $0.450$ & $0.471$ & $0.107$ & $0.419$ & $0.116$ & $0.034$ & $0.038$ \\
Mean change & $0.898$ & $0.439$ & $0.474$ & $0.151$ & $0.419$ & $0.116$ & $0.034$ & $0.038$ \\
\midrule
\rowcolor{refrow}$j,K$ & $0.926$ & $0.500$ & $0.492$ & $0.181$ & $0.458$ & $0.139$ & $0.041$ & $0.036$ \\
$j,K$ + curve & $0.937$ & $0.597$ & $0.493$ & $0.198$ & $0.302$ & $0.078$ & $0.031$ & $0.041$ \\
$j,K$ + PCA & $0.935$ & $0.518$ & $0.542$ & $0.254$ & $0.512$ & $0.221$ & $0.073$ & $0.029$ \\
$j,K$ + random & $0.933$ & $0.552$ & $0.507$ & $0.225$ & $0.451$ & $0.174$ & $0.038$ & $0.040$ \\%
}

\begin{table}[!ht]
\centering
\caption{\textbf{Using the local curve to predict a later loop.} Direct forecasts of the first token's Ch199 from loop 5. Each column is a separate horizon. $R^2$ uses 32 held-out sources with four states each. The shaded row uses the current coordinate $j$ and gain-corrected length $K$. The last three rows each add three measurements.}
\label{tab:direct}
\tabletype
\begin{tabular*}{\linewidth}{@{\extracolsep{\fill}}lrrrrrrrr@{}}
\toprule
&\multicolumn{4}{c}{\thd{Pooled}}&\multicolumn{4}{c}{\thd{Within intervention}}\\
\cmidrule(lr){2-5}\cmidrule(lr){6-9}
\thd{Readout}&\thd{Loop 6}&\thd{8}&\thd{12}&\thd{16}&\thd{Loop 6}&\thd{8}&\thd{12}&\thd{16}\\
\midrule
\proberows
\bottomrule
\end{tabular*}
\end{table}

\paragraph{Direct forecasts.}
We train on 48 first-token sources at eight settings drawn from the earlier forecast archive. The test uses the 32 first-token sources from the delayed transfer study, with retention $\pm0.083$ crossed with rotation $\pm0.265$ radians. The training and test sources are disjoint. This analysis follows examination of the original results. We take the first row after loop-5 normalization. Separate linear regressions target the signed post-normalization coordinate at each loop from 6 through 16. No intervention label enters the fit. Predictors never read a later state of the test input. We standardize on training data and minimize summed squared error plus the squared coefficient norm, with an unpenalized intercept.

Persistence uses $j$ alone without fitting. Mean change adds the average cumulative change from loop 5 in training. We compare the two-variable regression with three extensions, using Eq.~\eqref{eq:stats}, the first three principal axes of the centered training directions $w$, or three random orthonormal axes. The random row averages errors across 32 fits. We checked Eq.~\eqref{eq:response} against the weight operator at all 512 starting states to within $1.4\times10^{-15}$ in FP64. The reduction in squared error from adding the curve measurements to $(j,K)$ is 22.02 at loop 8 and 0.40 at loop 12, with pointwise 95\% intervals $[14.05,29.07]$ and $[-2.26,2.81]$ from 20,000 paired source resamples. All four interventions stay together in each draw. These fits test how much a fixed observation tells us about a specified future endpoint. They never feed their predictions back into the next step.

\clearpage
\section{Controlling a Reconstruction}
\pdfbookmark[0]{Controlling a Reconstruction}{bm-reconstruction-extra}
\label{app:control}

\paragraph{Position and net writing.}
The intervention site matters. In a supplemental subset of 32 inputs where the peak and first position differ, erasing the current peak in loop 4 raises mean loop-8 next-token loss by 0.635 nats per token. Erasing the first position changes it by $-0.003$. This comparison uses the current peak, separately from the fixed-position protocol.

A coordinate can grow from zero even when damage has weakened the updates that normally produce it. To distinguish these cases, let $e$ and $y$ denote the target value entering a loop and just before its final normalization. Write $C$ for the clean run and $Z$ for a pulse in the preceding loop. We measure the change in net writing,
\begin{equation}
 \Delta W=(y_Z-e_Z)-(y_C-e_C).
 \label{eq:net}
\end{equation}
For a missing positive entry, positive $\Delta W$ closes some of the initial deficit, and a large enough $\Delta W$ can carry the value past its clean endpoint. We also test directly whether $|y_Z-y_C|<|e_Z-e_C|$.

In loop 3, the damaged trajectory writes $+120.06$ on average, a large increase from zero. Its clean counterpart writes $+150.47$. In loop 4 the clean trajectory instead writes $-9.04$, while the damaged one writes $+27.84$. The sign of this change points to a writer that normally subtracts from the coordinate.

On 80 new sources, mean loop-4 $\Delta W$ is $+36.92$. Cutting the 5410-to-199 edge in both arms reduces it to $-1.75$. Silencing the unit gives $-11.17$. Adding back only the target contribution using the blocked branch's denominator raises $\Delta W$ to $+38.49$. The edge cut reduces $\Delta W$ by 38.66 with a simultaneous 95\% interval of $[37.60,39.68]$. Of this change, 27.38 comes from removing the negative clean write and 11.29 from removing the positive damaged write. Damage changes how a normal contributor is used.
\begin{figure}[!ht]
\centering
\includegraphics[width=.96\textwidth]{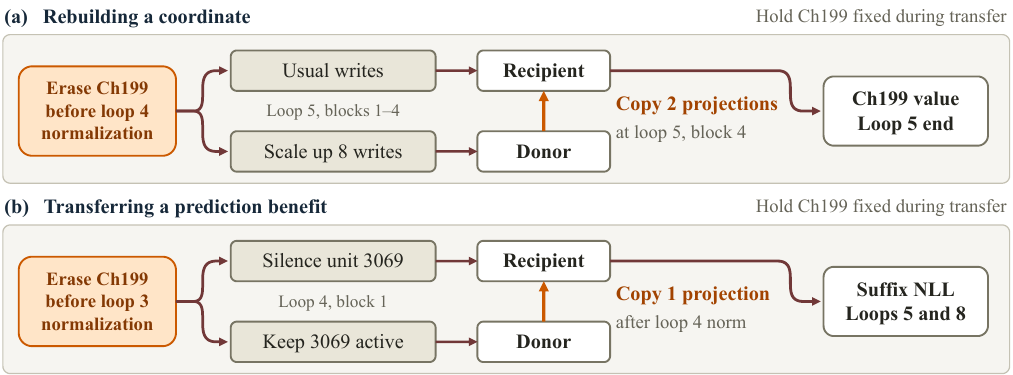}
\caption{\textbf{Two ways to test what travels outside Ch199 in Ouro.} In each experiment we copy projections from the lower path to the upper path on the same input. (a) We enlarge eight residual additions to construct a donor and measure reconstruction at one token. (b) The donor comes from the model's own response to damage. We silence a unit in the recipient and measure prediction at later tokens. The two experiments learn separate directions.}
\label{fig:paths}
\end{figure}

\subsection{The state that enables reconstruction}
\pdfbookmark[1]{The state that enables reconstruction}{bm-the-state-that-enables-reconstruction}
\label{sec:control}

After the loop-4 erasure, unit 5410 switches from a negative to a positive contribution on all 112 inputs. On just one input does Ch199 end loop 5 closer to its clean value than it began. We create a stronger reconstruction in the same model, then ask which parts of the resulting state transfer it.

\paragraph{Creating a donor.}
Erasing one large coordinate before RMSNorm changes every other normalized value in the same row. For a pre-normalization row $h$, set $h^-=h-h_c e_c$. The remaining coordinates are multiplied by
\begin{equation}
 \alpha_{\rm step}=\frac{D(h)}{D(h^-)}
 =\left(1-\frac{h_c^2}{\norm{h}^2+d\epsilon}\right)^{-1/2}.
 \label{eq:kappa}
\end{equation}
The learned gain is the same on the two paths and cancels from the ratio. A residual update of fixed magnitude now makes a smaller step relative to the enlarged background. This observation suggests a controlled way to vary the response to erasure.

We erase the reference entry of channel 199 before the loop-4 normalization. One run continues normally. A second run multiplies the actual attention and MLP additions at the same token in the first four blocks of loop 5 by that input's $\alpha_{\rm step}$. After block 4, both runs use the original network. We call their block-4 outputs the recipient and the donor. Equation~\eqref{eq:kappa} is exact for the unchanged coordinates at the erasure site. Using its value to scale later writes is an intervention whose effect we measure. Figure~\ref{fig:paths}a separates this constructed donor from the model's own response to a pulse. The transfer asks what carries the effect of larger steps once we stop applying them.

On 12 pilot inputs, the mean signed channel-199 value after loop-5 normalization is 3.53 in the recipient and 24.62 in the donor. Transplanting the donor's target row alone reaches 24.62. Transplanting all other rows leaves the endpoint at 3.53. Within the target row, replacing only channel 199 reaches 4.25. Replacing just its 2,047 neighboring coordinates reaches 20.91. Most of the gain from the larger steps travels with the background.

\paragraph{Transferring a direction.}
A subspace intervention can control an output even when the unmodified model uses a different pathway \citep{geiger2024alignments,makelov2023illusion}. We therefore test reverse transfers, equal-dose controls and the actual downstream writes.

Write the recipient row as $(j,R_{\rm bg}n_R)$, with $j$ the value of channel 199 and $n_R$ the unit vector along its background. Write $n_D$ for the donor's background direction. For an orthonormal basis $U$, we set $z=U^\top n_D$ and construct
\begin{equation}
 n'=Uz+\sqrt{1-\norm{z}^2}\,
 \frac{(I-UU^\top)n_R}{\norm{(I-UU^\top)n_R}} .
 \label{eq:transfer}
\end{equation}
This replaces the specified projections and preserves the direction of the orthogonal remainder. At a chosen radius $R_{\rm bg}$ we compare $(j,R_{\rm bg}n')$ with $(j,R_{\rm bg}n_R)$. Both states have the same $j$, the same norm and the same rows elsewhere. The complete direction transfer uses $n_D$ in place of $n'$. We draw three matched random rotations per condition. For a reverse transfer, we exchange the roles of the two trajectories.

\begin{figure}[!ht]
\centering
\includegraphics[width=.925\linewidth]{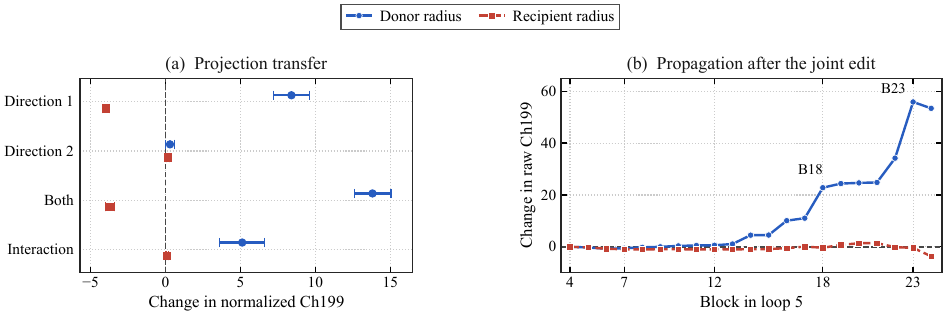}
\caption{\textbf{The background radius changes how projections interact.} (a) Each transfer fixes Ch199 and the chosen radius at loop-5 block 4. We measure normalized Ch199 at loop end on 544 sources. Interaction is the joint effect minus the sum of both individual effects. Intervals are family-adjusted. (b) Joint effect on raw Ch199 relative to the same-radius baseline at each block.}
\label{fig:directions}
\end{figure}

The pilot showed a strong dependence on the chosen radius. We therefore froze a basis from the singular vectors of pilot background differences after matching the backgrounds to the donor radius. Two screening cohorts totaling 60 sources motivated a larger confirmation of the first two directions. The new 544 sources were distinct in source, text and causal prefix from the earlier intervention sets. No direction was refit.

Let $\Delta_U$ be the change in the signed channel-199 endpoint produced by Eq.~\eqref{eq:transfer}, and $\Delta_{\rm full}$ the change produced by the full direction. At the donor radius the ratio of weighted means is
\[
 \frac{\mathbb E[\Delta_U]}{\mathbb E[\Delta_{\rm full}]}
 =\frac{13.81}{15.69}\simeq 0.880 .
\]
The paired bootstrap interval is $[0.843,0.918]$. The multiplicity-adjusted one-sided lower bound is 0.838. The matched random edit changes the readout by $-1.52$. The reverse two-direction edit reduces the readout by 8.03, compared with 8.47 for the full direction and 4.45 for random rotations.

At the original recipient radius the forward two-direction effect is $-3.72$. This reversal already appears in the residual before the last normalization. The corresponding mean changes there are $+53.42$ at donor radius and $-3.66$ at recipient radius. A direction carries different consequences depending on the scale at which the downstream blocks read it.

\paragraph{Interaction between the two directions.}
At the donor radius, direction 2 changes the endpoint by just $+0.30$ on its own. With direction 1 already transferred, it adds $+5.41$ (Figure~\ref{fig:directions}a). The interaction is $+5.11$ with an adjusted interval $[3.59,6.62]$. At the recipient radius it is $+0.10$ $[0.03,0.18]$. The interaction includes the effect of rescaling the untransferred component in Eq.~\eqref{eq:transfer}, as well as downstream propagation.

\subsection{Downstream writes mediating the transfer}
\pdfbookmark[1]{Downstream writes mediating the transfer}{bm-which-downstream-writes-carry-the-effect-}

The first two blocks after the intervention change the target by similar amounts at the two radii (Figure~\ref{fig:directions}b). Block 7 is the first at which the cumulative difference between effects clears the prespecified 0.25 threshold with a simultaneous interval excluding that threshold. Large contributions arrive much later. At the donor radius the mean cumulative change reaches 22.81 after block 18 and 55.89 after block 23.

To test the route of this effect, we chose blocks and units on 96 discovery sources and tested the frozen selection on 144 other sources from the 544. Within blocks 7, 18 and 23, we ranked SwiGLU units by the absolute mean difference between their transfer effects at the two radii, using baseline branch scaling. We replaced the selected intermediate products by their values in the corresponding same-radius baseline. The downstream network then ran freely.

\newcommand{\blockrows}{%
\rowcolor{refrow}Transfer alone & $+13.30$ & $[11.80,14.69]$ \\
Block 32 & $+1.37$ & $[0.52,2.26]$ \\
Block 128 & $+1.22$ & $[0.40,2.07]$ \\
Block 128 random & $+8.31$ & $[7.07,9.51]$ \\
Block 128 + add back & $+9.76$ & $[8.54,10.93]$ \\%
}

\begin{table}[!ht]
\centering
\caption{\textbf{Survival of the two-projection transfer under unit blockade.} Signed change in normalized Ch199 at loop 5 relative to no transfer at the donor radius, paired on 144 sources. Counts are per MLP at blocks 7, 18, and 23. Shading marks the unblocked transfer.}
\label{tab:units}
\tabletype\setlength{\tabcolsep}{3.7pt}
\begin{tabular}{lrr}
\toprule
\thd{Intervention} & \thd{Change} & 95\% \thd{CI}\\
\midrule
\blockrows
\bottomrule
\end{tabular}
\end{table}

Blocking 128 units per MLP leaves 1.22 of the original 13.30 on this subset. Blocking random units with matched displacement leaves 8.31. The difference is 7.09 $[6.34,7.85]$ (Table~\ref{tab:units}). Blocking a product changes all its outgoing coordinates and can also alter the branch denominator. We therefore retain the blockade and restore only the missing Ch199 numerator terms, using the blocked branch's own denominator. This restores 8.54 $[7.76,9.32]$ and brings the remaining effect to 9.76.

The leading block-23 unit is again 5410. Holding branch scaling at its baseline value, its write changes by $+8.83$ for the first direction alone and $+0.24$ for the second. Their interaction at this readout is $+0.22$ with interval $[-0.27,0.64]$. The large endpoint interaction cannot be assigned to this unit's numerator alone. It includes the effect of norm matching, state propagation and subsequent branch normalization.

\paragraph{Failure of cross-loop direction transfer.}
The same weights offer a stringent test. We move the two frozen projections one loop earlier, to the output of block 4 in loop 4. The donor and recipient are now the clean and erased trajectories of the 112-source writer study. We keep each recipient's Ch199 and background radius fixed. Transferring these two projections reverses the sign of unit 5410's contribution on zero of 112 inputs in either direction. Transferring the full clean background direction into the damaged row reverses it on 73. The two projections that controlled reconstruction in loop 5 do not carry this earlier switch.

\clearpage
\section{From a Rebuilt Column to Later Predictions}
\pdfbookmark[0]{From a Rebuilt Column to Later Predictions}{bm-extended-loss}
\label{app:delayed}
\subsection{A template can stand in for a column}
\pdfbookmark[1]{A template can stand in for a column}{bm-template}
\label{app:pulses}
\begin{table}[!ht]
\tabletype
\caption{\textbf{Loop-8 excess NLL under column restoration alternatives.} Excess loop-8 NLL relative to unmodified computation, in nats per token. Each arm shares the loop-2 column erasure on the same 128 inputs. Shading marks natural release.}
\label{tab:pulses}
\centering
\setlength{\tabcolsep}{4pt}
\begin{tabular}{lr}
\toprule
\thd{Loop-3 action} & \thd{Excess NLL}\\
\midrule
\rowcolor{refrow}Allow reconstruction & 0.059\\
Erase the column again & 3.657\\
Two-level template & 0.066\\
Matched edit elsewhere & 0.237\\
\bottomrule
\end{tabular}
\end{table}

We erase the entire column of Ch199 before the loop-2 normalization in Ouro. A loop later we let the rebuilt column pass, erase it again, or replace it with a template. At the clean reference position we write $122.25$. Everywhere else we write $-2.375$. We estimated both numbers on eight pilot inputs. Only the reference position depends on the test sequence.

Erasing the column again costs an additional 3.598 nats per token in loop-8 negative log-likelihood (NLL) relative to letting it pass. The template costs just 0.0072 (Table~\ref{tab:pulses}). Replacing large activations by empirical means can also work in nonrecurrent models \citep{sun2024massive}. Here a known location and two signed levels suffice to preserve most of the benefit at one boundary.

\begin{figure}[!ht]
\centering
\includegraphics[width=.51\linewidth]{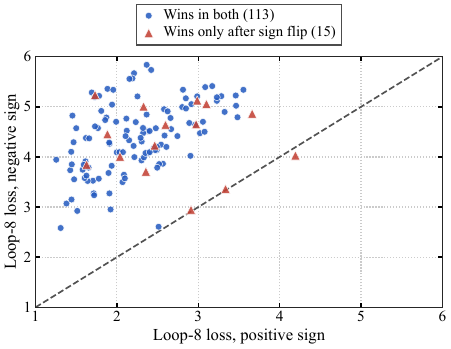}
\caption{\textbf{Winning more often, predicting worse.} Each point pairs two loop-4 block-4 edits on one text. Only the sign of channel 199 differs at that edit. The axes show full-sequence loop-8 negative log-likelihood (NLL) in nats per token. The symbols refer to channel 199 winning the entire matrix at the end of loop 4, before normalization.}
\label{fig:sign}
\end{figure}

\paragraph{Sign reversal increases dominance while degrading loss.}
On a separate set of 128 inputs we erase one entry in loop 3 and intervene four blocks into loop 4. We compare two constructed rows identical up to the sign of Ch199. From this point the model runs freely. The negative sign raises the number of sequences Ch199 wins at loop end from 113 to 128, yet it raises loop-8 NLL on 127 of them (Figure~\ref{fig:sign}). Even among the 112 pairs with the same winning token and channel, every loss rises. The peak can win more often while the model makes worse predictions. Appendix~\ref{sec:signed} gives the edits and uncertainty.

\subsection{How later tokens read the peak}
\pdfbookmark[1]{How later tokens read the peak}{bm-routing}
\label{sec:read}

\begin{figure}[!ht]
\centering
\includegraphics[width=.96\textwidth]{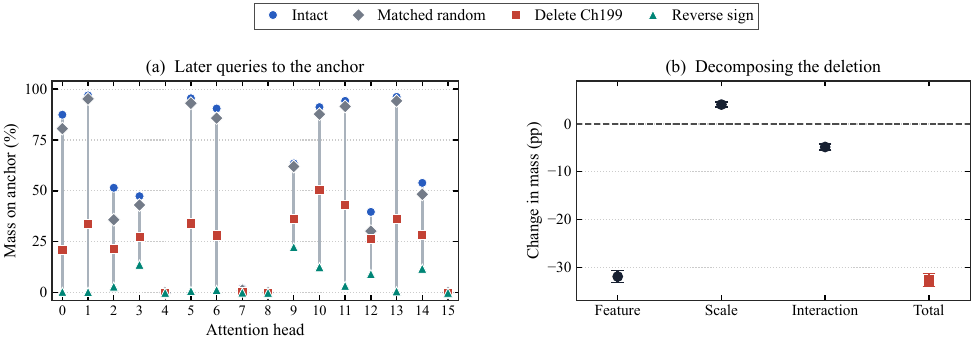}
\caption{\textbf{Changing one key redirects later queries.} Ouro, first block of loop 5, clean inputs. (a) Mean attention weight on the anchor by head. A random deletion matches both the displacement and the remaining length of the input row. Each vertical segment spans the four conditions for one head. (b) Changes from the clean mean in percentage points. Feature removes the coordinate with the old denominator. Scale changes only the denominator. Interaction is the remainder of the joint effect. Bars give pointwise 95\% source intervals.}
\label{fig:routing}
\end{figure}

Attention heads can assign much of their weight to one position \citep{xiao2024streaming,gu2025sink}. Does the signed channel help attract that weight, or does it matter mainly through the RMSNorm denominator \citep{qiu2026rescaling}? In an exploratory analysis we revisit 64 clean inputs. The anchor is the first token in prose or the token following \texttt{def} in code. In the first block of loop 5 we change one entry of the anchor row only for the key projection. We hold every later query and every other key fixed.

Deleting Ch199 reduces the mean attention weight assigned to this position from 56.9\% to 24.2\%. A matched random deletion leaves 53.0\%. Mean attention entropy rises from 0.85 to 1.92 nats under coordinate deletion. Reversing the sign at unchanged norm leaves just 5.0\%. The effect varies across heads. Head 1 assigns almost all its weight to the anchor before the reversal and less than 1\% after it. Head 4 barely attends there in either condition (Figure~\ref{fig:routing}a).

The two paths push in opposite directions. Deleting the feature with the original denominator costs 31.9 percentage points. Changing the denominator alone \emph{adds} 4.1 points. Their interaction costs another 4.8 (Figure~\ref{fig:routing}b). Thus the signed feature helps draw attention to the anchor in this block. What reaches a later token also depends on the value. In a separate experiment after loop-3 erasure, restoring just the input to the value projection at the next block reduces final loss much more than restoring the inputs to queries and keys. The advantage disappears for an earlier erasure (Appendix~\ref{app:keys}).

\paragraph{Beyond the coordinate.}
Can the model use a different signal even if we hold the entire channel fixed? Figure~\ref{fig:paths}b shows how we obtain two such states from the model's own response to damage.

\subsection{How an erasure recruits a unit}
\pdfbookmark[1]{How an erasure recruits a unit}{bm-how-an-erasure-recruits-a-unit}
Earlier studies have documented downstream compensation after ablation \citep{mcgrath2023hydra,rushing2024repair}. A component's ordinary response to a change in input can also look like a repair mechanism \citep{ahmad2026dose}. We ask what local state recruits the response and when it helps prediction.

We erase channel 199 at the clean reference token after loop 3. Screening nominates unit 3069 in the first MLP of loop 4. We silence it once by setting its SwiGLU product to zero. On 174 held-out sources, the mean absolute change in loop-8 full-sequence NLL in the clean model is 0.0045 nats per token. After the erasure, silencing the same unit raises NLL on 173 inputs, with a mean signed increase of 0.964 and simultaneous 95\% interval $[0.880,1.055]$.

Is this a general response to bad predictions? We leave Ch199 intact and match other perturbations to erasure on both excess NLL and divergence from the clean distribution. When we amplify the same token's background, silencing 3069 costs 0.634 nats per token. Under sequence-wide noise of comparable predictive damage it costs 0.006 (Table~\ref{tab:damage}). We therefore look for a local trigger.

\begin{figure}[!ht]
\centering
\includegraphics[width=.925\linewidth]{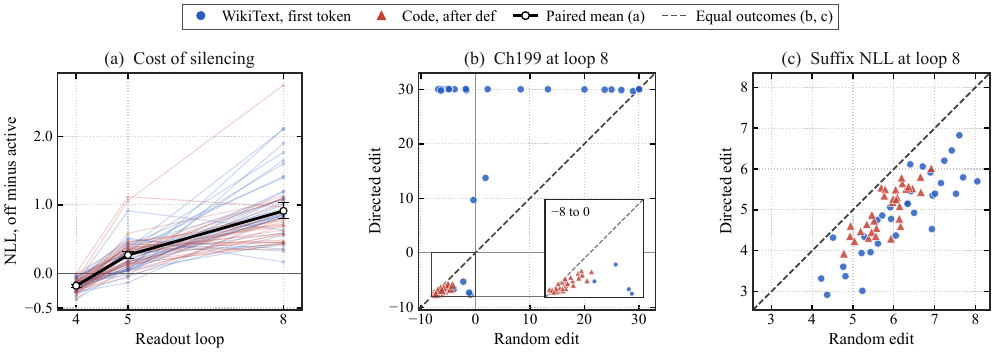}
\caption{\textbf{A delayed cost of silencing and the effect of a background edit.} (a) Paired suffix losses after a single loop-4 intervention on unit 3069. Thin lines join the three observed readouts. Black markers show means with pointwise 95\% intervals. (b,c) From the silenced state we make either a directed or a matched random edit. The full Ch199 column and signed global peak agree at the cut. Each point pairs the two loop-8 readouts on one input. The inset enlarges the 37 pairs with both values negative. Each stratum contributes 32 inputs.}
\label{fig:ouro}
\end{figure}

At the entrance to loop 4, normalize the target row to a unit vector $\hat h$. Take the gate and up-projection rows of unit 3069, fold in their input RMSNorm gains, remove their channel-199 components, and normalize them separately to obtain unit vectors $w_{\rm gate}$ and $w_{\rm up}$. With $\widehat x=x/\norm{x}$ define
\begin{equation}
 s=\hat h^\top\widehat{w_{\rm gate}-w_{\rm up}},\qquad
 t_{\rm gate}=\hat h^\top\widehat{w_{\rm gate}+w_{\rm up}}.
 \label{eq:trigger}
\end{equation}
Both directions are orthogonal to the target coordinate, and to each other. If the pre-normalization value of channel 199 is multiplied by $\rho$, and $q_{199}=\hat h_{199}^2$ on the original row, then
\begin{equation}
 s(\rho)=s(1)/\sqrt{1-q_{199}+\rho^2 q_{199}}.
 \label{eq:trigger-scale}
\end{equation}
The same relation holds for $t_{\rm gate}$. To see this, the common loop-end normalization denominator cancels when the row is normalized to unit length. The background numerator is fixed while the squared length changes by a factor $1-q_{199}+\rho^2 q_{199}$. On the confirmation set, channel 199 accounts for 99.24\% of the entry row's squared norm on average. Erasure amplifies the pre-existing projection by a mean factor of 11.70.

The projection $s$ predicts the magnitude of unit 3069 after attention with $R^2=0.953$ on 128 new sources and 12 states per source. At extreme values of $t_{\rm gate}$ that fit breaks down (Appendix~\ref{app:trigger}). We can now change what this unit reads while holding the inputs to other units fixed.

We lower $s$ to 0.015 after erasure while fixing row length, Ch199 and $t_{\rm gate}$. The unit nearly falls silent, and the cost of silencing it drops from 0.904 to 0.004 nats per token. Restoring its strong gate and up reads alone helps prediction. Moving the entire row to the high projection hurts it. Other computations respond to the same intervention.

The model can also bypass this unit with outside help. On 128 new sources, setting $t_{\rm gate}=-0.29$ with $s$, Ch199 and row length fixed removes 97.65\% of the excess loop-8 NLL even with 3069 silenced. Without that help, silencing it costs 1.012 nats per token on the same damaged inputs.

\subsection{Temporal reversal of unit 3069's benefit}
\pdfbookmark[1]{Temporal reversal of unit 3069's benefit}{bm-when-does-the-unit-help-}
We track the effect over time on 64 new inputs of length 48. A separate 32-input set supplies the direction used below. The target $p$ is fixed by the text, at token 0 for 32 WikiText sequences and token 1 following \texttt{def} for 32 Python sequences. We zero channel 199 at $p$ before the loop-3 normalization. We compare leaving 3069 active with silencing it once at $p$ in the first block of loop 4. Both trajectories start from the same damage.

A query at $i$ predicts token $i+1$. We average NLL over $i=p+1,\ldots,46$ so the edited row contributes no direct readout. In loop 4, silencing 3069 moves the target closer to its clean value on all 64 inputs and lowers suffix loss on 63. Mean silencing cost is $-0.176$ nats per token.

\newcommand{\timerows}{%
4 & $-0.176$ & $[-0.197,-0.156]$ & 1/64 \\
5 & $+0.270$ & $[0.217,0.327]$ & 60/64 \\
8 & $+0.913$ & $[0.806,1.031]$ & 64/64 \\%
}

\begin{table}[!ht]
\centering
\caption{\textbf{The cost of silencing reverses by loop 5.} Cost is suffix NLL with unit 3069 silenced minus NLL with it active, in nats per token. Worse counts positive costs on the same 64 inputs. Intervals are pointwise source bootstraps.}
\label{tab:timecost}
\tabletype
\begin{tabular}{crrc}
\toprule
\thd{Loop} & \thd{Mean cost} & 95\% \thd{CI} & \thd{Worse}\\
\midrule
\timerows
\bottomrule
\end{tabular}
\end{table}

One loop later the mean cost is $+0.270$. On 59 of the 63 inputs that initially benefited, the benefit has become a cost. By loop 8 it costs $+0.913$ on average and hurts every input (Figure~\ref{fig:ouro}a, Table~\ref{tab:timecost}). Silencing happened only once. What did the model retain from that single write?

\newcommand{\transferrows}{%
\multicolumn{6}{c}{\textsc{Location of the signal}}\\\cmidrule(lr){1-6}
All differing rows & Earlier rows & $+0.270$ & $[0.217,0.327]$ & $+0.913$ & $[0.806,1.031]$ \\
Anchor row & All other rows & $+0.360$ & $[0.308,0.418]$ & $+0.967$ & $[0.858,1.085]$ \\
Ch199 at anchor & All other entries & $+0.010$ & $[0.002,0.020]$ & $-0.086$ & $[-0.111,-0.063]$ \\
Anchor background & Ch199 and other rows & $+0.351$ & $[0.302,0.404]$ & $+1.067$ & $[0.960,1.182]$ \\
Later rows & Anchor and earlier rows & $-0.092$ & $[-0.106,-0.077]$ & $+0.009$ & $[-0.016,0.034]$ \\
\midrule\multicolumn{6}{c}{\textsc{Geometry at the anchor}}\\\cmidrule(lr){1-6}
Radius & Direction & $-0.016$ & $[-0.021,-0.012]$ & $-0.119$ & $[-0.146,-0.094]$ \\
Direction & Radius & $+0.407$ & $[0.353,0.465]$ & $+1.205$ & $[1.087,1.328]$ \\
One projection & Radius & $+0.428$ & $[0.380,0.480]$ & $+1.224$ & $[1.115,1.336]$ \\
\midrule\multicolumn{6}{c}{\textsc{Projection controls}}\\\cmidrule(lr){1-6}
\rowcolor{refrow}Random rotation & Radius and edit length & $+0.016$ & $[-0.014,0.045]$ & $+0.177$ & $[0.108,0.247]$ \\
Group-mean shift & Radius & $+0.404$ & $[0.356,0.456]$ & $+1.166$ & $[1.060,1.276]$ \\%
}

\begin{table}[!ht]
\centering
\caption{\textbf{Spatial and geometric localization of the delayed benefit.} Gains are paired reductions in suffix NLL relative to silencing alone, in nats per token. Both readouts use the same 64 inputs after a loop-4 edit. In the last two groups only the anchor background changes. Shading marks the matched random control.}
\label{tab:transmit}
\tabletype\setlength{\tabcolsep}{6pt}
\begin{tabular}{llrrrr}
\toprule
 & & \multicolumn{2}{c}{\thd{Loop 5}} & \multicolumn{2}{c}{\thd{Loop 8}}\\
\cmidrule(lr){3-4}\cmidrule(lr){5-6}
\thd{Transfer} & \thd{Held fixed} & \thd{Gain} & 95\% \thd{CI} & \thd{Gain} & 95\% \thd{CI}\\
\midrule
\transferrows
\bottomrule
\end{tabular}
\par\vspace{2pt}\begin{minipage}{.96\textwidth}\footnotesize
Intervals are pointwise. The random rotation matches the displacement of the directed edit. The group shift uses screening inputs to estimate a mean coefficient change for each stratum.
\end{minipage}
\end{table}

\subsection{Transferring the delayed benefit}
\pdfbookmark[1]{Transferring the delayed benefit}{bm-transferring-the-delayed-benefit}

At the output of loop 4, after normalization, we transplant parts of the active run into the silenced run on the same input. Moving the anchor row alone recovers 0.967 nats per token of loop-8 suffix loss. Moving all subsequent rows recovers just 0.009. Within the anchor, replacing Ch199 alone slightly increases loss. Moving the other coordinates recovers 1.067 (Table~\ref{tab:transmit}).

To separate length from direction, write the post-normalization anchor row as $(j,R_{\rm bg}n)$ with target $j$, background radius $R_{\rm bg}$ and unit direction $n$. Replacing only $R_{\rm bg}$ increases suffix loss by 0.119. Replacing only $n$ reduces it by 1.205. We therefore keep the recipient radius and transfer a single projection using Eq.~\eqref{eq:transfer}. The direction is the first right singular vector of the uncentered differences in background unit vectors on 32 screening inputs. It is learned at a different site and for a different task from the two directions in Appendix~\ref{sec:control}.

\paragraph{A matched pair with the same peak.}
We compare that transfer with a random tangent rotation of equal displacement. On a retrospective check of both full $48\times 2048$ matrices after loop 4, every entry of Ch199 and all rows except the anchor agree. The two states share the same unique global peak, including its signed value, token and channel. These equalities apply at the edit. The network subsequently evolves freely.

At loop 5 the two arms agree on the sign of Ch199 at the anchor in all 64 pairs. The directed edit already gives lower suffix loss in every pair, by 0.413 nats per token on average (pointwise 95\% interval $[0.361,0.469]$). At loop 8 the mean advantage is 1.046 (simultaneous 95\% interval $[0.878,1.220]$, Figure~\ref{fig:ouro}c). Reversing the transfer increases loss by 1.219 relative to the reverse matched control (simultaneous 95\% interval $[1.041,1.414]$).

The better prediction comes with \emph{less} attention to the anchor. We replay the first attention block of loop 5 on the two edited states. The directed edit receives 63.3\% of later queries' mass versus 66.3\% for the random edit. Its share is smaller on all 64 inputs. Drawing more attention in this block cannot by itself explain the loss advantage. These paired observations leave open how the changed key, the value and subsequent layers contribute to it.

By loop 8, the two edits give opposite signs at the anchor on 13 inputs. All 13 are in the WikiText first-token stratum. Of the 64 inputs, Ch199 held the initial global peak on 33 and held it at the edited token on 31. Even within these 31, the directed edit improves suffix loss in every pair and nine pairs differ in sign. The reverse comparison gives 18 sign differences across the same 64 sources. These strata change both domain and position. Agreement of signs leaves room for differences in magnitude (Appendix~\ref{app:peakcohort}).

\paragraph{Shared shift versus input-specific donor coefficients.}
A fixed coefficient shift estimated separately for each stratum recovers 1.166 nats per token without reading that input's donor. Using the individual donor recovers 1.224. The paired difference before rounding is 0.057 (pointwise 95\% interval $[0.040,0.077]$). Much of the benefit travels in a common direction with a shared shift. The individual coefficient improves it further.

\subsection{From a single token to an answer}
\pdfbookmark[1]{From a single token to an answer}{bm-from-a-single-token-to-an-answer}

\begin{figure}[!ht]
\centering
\includegraphics[width=.51\linewidth]{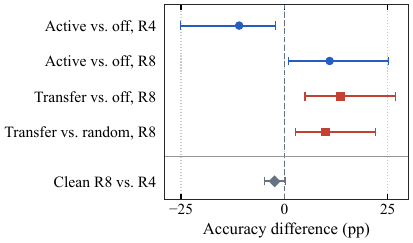}
\caption{\textbf{Unit 3069 changes the answer differently over time.} Paired accuracy differences on ARC-Easy in percentage points. Top, 192 damaged questions. Bottom, 546 clean questions. Family-adjusted 95\% intervals resample first-token IDs.}
\label{fig:arc}
\end{figure}

A change confined to one row must reach other positions to affect our suffix metric. In a separate comparison we keep 47 token IDs fixed and vary the prefix. On 49 of 64 inputs, copying an active donor's values helps more than copying its keys when the anchor comes first, and the ordering reverses after \texttt{def}. After \texttt{The}, both mean effects are below 0.03 nats in magnitude. Even at a fixed position, the prefix matters (Appendix~\ref{app:prefix}). This comparison does not isolate the cause of the 13 sign disagreements above.

We apply the text-derived projection to a preselected subset of 192 ARC-Easy questions \citep{clark2018arc}. We score the four answer letters and use the first token as anchor. The coefficient comes from the same question's active trajectory without using the label. At loop 8 the clean model answers 171 of these 192 questions correctly. After erasure it answers 91 correctly with 3069 silenced and 112 with it active. The directed transfer raises the silenced score to 117, compared with 98 for matched random editing. Relative to the random edit it corrects 25 answers and loses six (Figure~\ref{fig:arc}).

The unit's effect changes sign at the population level. With 3069 active, accuracy is 10.94 percentage points lower than with it silenced at loop 4 and 10.94 points higher at loop 8. Both arms decline over this interval. Only three questions individually switch from harm to benefit. On 546 eligible clean questions, accuracy also fails to improve, going from 509 correct to 496. Recovery after damage and a benefit of extra computation in the intact model are distinct claims.

\clearpage
\section{From a Local Response to a Predictive State}
\pdfbookmark[0]{From a Local Response to a Predictive State}{bm-from-a-local-response-to-a-predictive-state}
\label{sec:prediction}

\begin{table}[!ht]
\tabletype
\centering
\caption{\textbf{Control, encoding and prediction.} In the first two rows the full state continues through the model. The next two describe the same curve under different encoder restrictions. The final row evaluates one learned update.}
\label{tab:dimensions}
\begin{tabular*}{\textwidth}{@{\extracolsep{\fill}}lll@{}}
\toprule
\thd{Quantity} & \thd{Task} & \thd{Evidence or restriction}\\
\midrule
2 projections & Control reconstruction at loop 5 & 88\% of full-direction effect at donor radius\\
1 projection & Transfer a delayed loss reduction & Damaged model, loop-4 intervention\\
\addlinespace[2pt]
3 continuous measurements & Encode one attention response curve & Exact over a fixed-radius background sphere\\
2,047 linear measurements & Encode the same curve & Linear in $w$, arbitrary decoder\\
\addlinespace[2pt]
64 scalars per token & Forecast across loops & One learned predictor on held-out interventions\\
\bottomrule
\end{tabular*}
\end{table}

Transferring a projection leaves the full state available to the model. A predictor must choose what to keep. We compare two observations, a peak record and a branch's entire response to intervention (Table~\ref{tab:dimensions}).

\subsection{A predictive limit from the paired interventions}
\pdfbookmark[1]{A predictive limit from the paired interventions}{bm-a-predictive-limit-from-the-paired-interventions}
For each pair in Figure~\ref{fig:ouro}b,c we give the observer the text, site, peak record, Ch199 column and all unedited rows. It sees neither the edit label nor the changed background. Its forecast $\hat y_i$ is identical for both outcomes $y_i^P,y_i^R$. By the triangle inequality,
\begin{equation}
 \frac{1}{2N}\sum_i\sum_{a\in\{P,R\}}|y_i^a-\hat y_i|
 \ \geq\ \frac{1}{2N}\sum_i|y_i^P-y_i^R|.
 \label{eq:floor}
\end{equation}

For loop-5 suffix loss the lower bound is 0.206 nats per token on these pairs. Revealing the background or the edit label breaks the indistinguishability argument.

\begin{figure}[!ht]
\centering
\includegraphics[width=.925\linewidth]{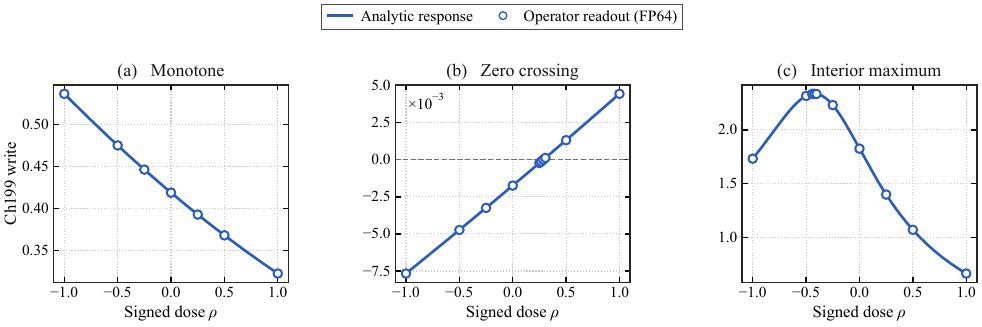}
\caption{\textbf{What a local formula predicts.} We scale Ch199 before loop-5 normalization by $\rho$ and read the actual attention addition to Ch199 at loop-6 block 1. Lines evaluate the analytic form. Circles evaluate the independent weight operator at the archived doses shown. The three examples represent distinct event classes on $[-1,1]$ and use different vertical scales. We select examples by the median predicted endpoint span or event location (Appendix~\ref{app:curvechecks}).}
\label{fig:response}
\end{figure}

\subsection{Empirical tests of the single-branch attention curve}
\pdfbookmark[1]{Empirical tests of the single-branch attention curve}{bm-the-response-of-a-single-attention-branch}
Section~\ref{sec:closure-main} derives the exact first-token attention write curve in Eqs.~\eqref{eq:attention}--\eqref{eq:response} for Ouro-1.4B Base at loop-6 block 1 ($d=2{,}048$, $J=199$) and states Theorem~\ref{thm:readout}. Briefly, for the fixed-$K$ state family $h=\varrho(te+Tw)$ in Eq.~\eqref{eq:family}, the three scalars $\Psi(w)=(\beta,\lambda,\xi)=(b^\top w,\ell_w^\top w,w^\top Cw)$ of Eq.~\eqref{eq:stats} capture respectively the background numerator contribution, its alignment with the transformed target $m=W_{\rm eff}e$, and its squared denominator energy. The cross term $2\lambda t$ explains why distinct backgrounds produce distinct write curves even at identical target values.

\paragraph{Intuition behind the encoding bounds.}
The curve's unique zero identifies $\beta=-\,m_J t_0$, and any two additional readings away from that zero identify $\lambda$ and $\xi$; the rank-three differential condition guarantees that all three vary independently on an open patch of $S^{n-1}$. Conversely, if a fixed linear map $w\mapsto Lw$ missed a unit direction $v$, evaluating Eq.~\eqref{eq:response} at dose $t=0$ alone forces $v$ to be orthogonal to every $C^i b$, ruling out nontrivial kernels whenever $[b,Cb,\ldots,C^{n-1}b]$ has full rank $n=2{,}047$. Appendix~\ref{app:proof} gives the complete proof of Theorem~\ref{thm:readout} and establishes that any three distinct noiseless signed readings identify the curve (Proposition~\ref{prop:three-doses}).

\paragraph{Finite-field verification on Ouro-1.4B Base.}
For the first token in Ouro's loop-6 block 1, finite-field determinants modulo 65,521 and 65,519 certify both rank conditions (Table~\ref{tab:certificate}). The worst-case minimum for exact recovery over the fixed-radius sphere with one visible key is three continuous measurements, or 2,047 if the encoder must be linear in the \emph{input direction} $w$ before any dose is queried (reading three samples of the curve itself is a nonlinear operation in $w$). These worst-case exactness bounds leave open the dimension needed to approximate natural trajectories.

\paragraph{Turning points and operator verification.}
For $f(t)=(At+B)/\sqrt{Ct^2+2Dt+E}$, the derivative has numerator $(AD-BC)t+AE-BD$ over a positive denominator, so a nonconstant curve has at most one interior turning point. A related intervention scales the target before loop-end normalization by $\rho$ while allowing $K$ to vary, yielding the same affine-over-square-root functional form in $\rho$ (Appendix~\ref{app:proof}).

Figure~\ref{fig:response} shows three representative event classes. On 1,024 first-token states from 128 sources with eight conditions each, we predicted 17 zero crossings and 289 interior maxima for $\rho\in(-1,1)$. An independent implementation evaluated the network at eight grid points per state and three points per predicted event. Direct FP64 evaluation at equivalent post-normalization inputs agreed with the predictions within $1.7\times10^{-14}$ over all 9,110 readings. Replaying the preceding computation in FP32 recovered both counts by signs and local comparisons; under a conservative tolerance based on the largest observed replay error, 16 crossings and 238 maxima remained distinguishable.

\paragraph{Failure of the one-token form with two visible positions.}
We take the same second-token inputs and change only the keys and values visible to the tested attention call. With self-attention restricted to that token, all 1,024 curves pass a necessary numerical test for the affine-over-square-root form. With access to the preceding token, 769 curves violate the test at the same tolerance in FP64. Appendix~\ref{app:second} gives the test. The causal mask specifies precisely where the derivation of Eq.~\eqref{eq:attention} stops applying.

\begin{figure}[!ht]
\centering
\includegraphics[width=.925\linewidth]{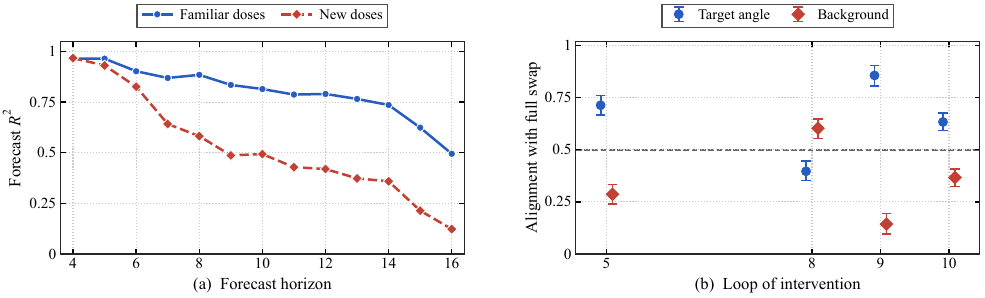}
\caption{\textbf{Dependence on prediction horizon.} (a) Free forecasts on 128 sources at familiar and new intervention doses. (b) On 64 other sources, exchange the target angle or background at a measured loop and read Ch199 at loop 12. Points show alignment with the full exchange, with pointwise source-bootstrap intervals.}
\label{fig:horizons}
\end{figure}

\subsection{What the next operation can still read}
\pdfbookmark[1]{What the next operation can still read}{bm-what-the-next-operation-can-still-read}

The response curve specifies only one coordinate of the attention write. The next MLP reads the full vector $z=h+a(h)$. We construct a family of states for which the entire function $a_J(t)$ agrees, along with the MLP input denominator and the gate of unit 3069, but the up-projection of that unit differs (Appendix~\ref{app:separation}). Even an exact response curve for the target can discard a variable read by the very next computation.

Thus the response curve cannot determine the next unit's product. To ask whether a summary can update itself, we must also specify the outputs we intend to retain. For a summary $S$ and an intervention-dependent update $F_a$, exact closure requires a map $G_a$ such that
\[
 S(F_a(H))=G_a(S(H)).
\]
Two states with the same summary must then have the same updated summary for each allowed operation. Conversely, if all such pairs agree, applying $F_a$ to any representative defines $G_a$. This criterion makes the forecast horizon and the permitted interventions part of the question \citep{littman2001predictive,geiger2025abstraction}.

An independent test asks whether a channel's value suffices for longer-range prediction. In a 128-source study, we fix the loop-5 channel-199 value and match the gain-corrected radius while exchanging the background direction between perturbed states of the same text. At loop 12, the sign differs in 127 of 1,024 directed comparisons across 67 sources. The endpoint magnitudes in these flips exceed two on both sides. This intervention holds the current coordinate fixed, without imposing the additional local constraints used in the proof.

\subsection{Forecasting beyond the fitted interventions}
\pdfbookmark[1]{Forecasting beyond the fitted interventions}{bm-forecasting-beyond-the-fitted-interventions}
\label{sec:free}

A useful predictor should tell us both how a dose typically affects the model and which texts will depart from that typical response. To separate these tasks we report two scores. Pooled $R^2$ rewards predicting differences between interventions. For the second score we subtract the mean within each anchor position and intervention from predictions and observations separately. A forecast shared by every text in a group scores zero on this measure.

\newcommand{\baselinerows}{%
Persist at entry & 1 & $-0.168$ & $-0.087$ & $-0.228$ & $0.022$ & $0.006$ & $0.002$ \\
Mean entry, full rollout & Full & $0.794$ & $0.512$ & $0.356$ & $0.000$ & $0.000$ & $0.000$ \\
\midrule
Single-step training & 64 & $0.439$ & $-0.031$ & $-0.302$ & $0.187$ & $-0.075$ & $-0.603$ \\
\rowcolor{refrow}Selected loop predictor & 64 & $0.582$ & $0.420$ & $0.123$ & $0.182$ & $0.064$ & $0.001$ \\
\midrule
Earlier projector & 65 & $0.773$ & $0.471$ & $0.012$ & $0.302$ & $0.114$ & $0.076$ \\
Extended projector & 65 & $0.798$ & $0.486$ & $0.111$ & $0.241$ & $-0.035$ & $-0.133$ \\
Random projection & 65 & $-0.031$ & $-0.114$ & $-0.078$ & $-0.127$ & $-0.015$ & $0.017$ \\
Wider projection & 129 & $0.799$ & $0.514$ & $0.248$ & $0.066$ & $-0.026$ & $-0.120$ \\%
}

\begin{table}[!ht]
\centering
\caption{\textbf{A typical trajectory beats several individual forecasts on pooled error.} $R^2$ for post-normalization Ch199 on new doses. We use the same 128 sources and eight interventions per source in every row. Width counts scalars retained per visible position. Shading marks the predictor selected on development data.}
\label{tab:forecasts}
\tabletype
\begin{tabular*}{.96\textwidth}{@{\extracolsep{\fill}}lcrrrrrr@{}}
\toprule
&&\multicolumn{3}{c}{\thd{Pooled}}&\multicolumn{3}{c}{\thd{Within position and intervention}}\\
\cmidrule(lr){3-5}\cmidrule(lr){6-8}
\thd{Method}&\thd{Width}&\thd{Loop 8}&\thd{Loop 12}&\thd{Loop 16}&\thd{Loop 8}&\thd{Loop 12}&\thd{Loop 16}\\
\midrule
\baselinerows
\bottomrule
\end{tabular*}
\end{table}

The predictor carries Ch199, a log background length and 62 projections per visible token. Starting at loop 4 it updates its own state. On 128 held-out sources its pooled $R^2$ reaches 0.790 at loop 12 for familiar doses, falling to 0.420 for new ones. By loop 16 these scores are 0.495 and 0.123 (Figure~\ref{fig:horizons}a).

Consider a forecast that never sees the test text. We apply each intervention to the mean training state for that position and run the full model from there. This expensive reference beats the selected predictor at loops 12 and 16 (Table~\ref{tab:forecasts}). The selected predictor beats simply retaining the entry value, but by loop 16 its within-group score is 0.001. A wider blockwise projection improves the pooled score over its narrower counterpart without resolving the individual differences. The selected predictor passes none of its eight prespecified tests (Appendix~\ref{app:compare}).

\paragraph{Direct multi-loop forecasting from the three curve measurements.}
In a separate exploratory test, we predict each future endpoint directly from the first token at loop 5. Adding $(\beta,\lambda,\xi)$ to the current target and gain-corrected length raises pooled $R^2$ at loop 8 from 0.500 to 0.597. Within interventions the score falls from 0.139 to 0.078. By loop 12 the pooled advantage is 0.001 (Table~\ref{tab:direct}). The three measurements describe the next attention write exactly. Their advantage for forecasting a later loop depends on what variation we ask them to explain.

\paragraph{A successful transfer can miss a sensitive direction.}
We compare directions of variation across interventions with directions obtained from the sensitivity of later readouts. We fit a joint basis using 32 directions of variation and then directions of sensitivity in their orthogonal complement. On a further 128 sources, exchanging the complete loop-5 background direction changes the loop-12 sign in 131 of 1,024 comparisons. Exchanging only the first 128 projections of the joint basis and matching the remaining radius reproduces every sign of the full swap. Protecting those projections while exchanging the complement preserves every original sign.

The same basis admits a counterexample under a more targeted perturbation. In one WikiText case we hold the first 1,984 background projections fixed to numerical precision and move within the remaining 63 dimensions by a chord of length 0.025 on the unit sphere. With the same loop-5 channel value of 10.329, the two loop-12 outcomes are $+29.485$ and $-7.123$ in double precision. We selected this example for its sign change. It shows how the perturbations used to test a representation determine which omitted information becomes visible.

\clearpage
\subsection{Re-entry of background information into the target channel}
\pdfbookmark[1]{Re-entry of background information into the target channel}{bm-when-does-the-background-enter-the-channel-}
The background can be informative at one loop and pass part of that information into the target at the next. On a separate set of 64 sources, we exchange the target angle in gain-corrected coordinates and the remaining background, keeping the receiving radius fixed. At each cut, we compare their symmetric contributions to the loop-12 target with the full swap (Figure~\ref{fig:horizons}b). The angle's alignment falls from 0.714 at loop 5 to 0.397 at loop 8, then rises to 0.857 at loop 9 and falls to 0.633 at loop 10. The same alignment formula is used at each cut. The sharp change between loops 8 and 9 suggests a test on the same sources.

\begin{figure}[!ht]
\centering
\includegraphics[width=.78\linewidth]{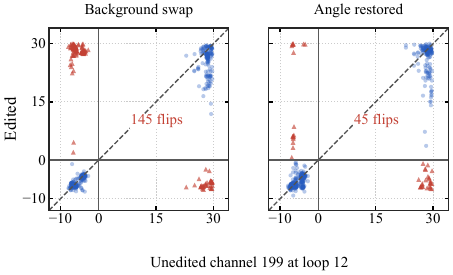}
\caption{\textbf{A background difference becomes a channel difference.} Both axes show signed loop-12 channel 199 at a fixed token. Left, swap background directions at loop 8. Right, also restore the original relative value of channel 199 at loop 9. Triangles denote sign changes. The 512 directed comparisons reuse 64 sources.}
\label{fig:relay}
\end{figure}

We follow the same 64 sources through two successive edits. First we exchange the gain-corrected background direction at loop 8, keeping $K$ and channel 199 fixed. We let loop 9 run. At its output we separate the angle of the target coordinate from the other state variables. With $h_\Gamma=\Gamma_0^{-1}h$, write $h_\Gamma=K(\sin\phi\, e+\cos\phi\,\tilde w)$, where $\tilde w$ is a unit background vector orthogonal to $e$ and $\cos\phi\geq0$.

Let $Y_{ij}$ be loop-12 channel 199. Index $i$ selects the angle from the original (0) or swapped (1) trajectory at loop 9. Index $j$ selects the remaining variables. For each comparison, define
\[
 D=Y_{11}-Y_{00},\quad
 A=\tfrac12(Y_{10}-Y_{00}+Y_{11}-Y_{01}).
\]
We summarize how much the angle effect aligns with the total change by $\sum DA/\sum D^2$. The alignment is 0.710 with a source-bootstrap interval $[0.666,0.753]$. The measure allows interactions and cancellation. It is not a probability.

The initial background swap changes the final sign in 145 comparisons. Restoring the original angle at loop 9 leaves 35 of these flips in place and introduces 10 others, for 45 in total (Figure~\ref{fig:relay}). Information outside the channel at one loop can therefore re-enter it a loop later. We selected this loop boundary on the same sources, so the timing result is exploratory. This is evidence for a route to a later coordinate, while Appendix~\ref{app:delayed} tests a route to a later prediction loss.

\clearpage
\section{What Three Measurements Determine}
\pdfbookmark[0]{What Three Measurements Determine}{bm-what-three-measurements-determine}
\label{app:proof}

We first derive the result with arbitrary positive stabilizers. For the checkpoint certificates we treat stored weights as exact dyadic rationals and set each $\epsilon_i=10^{-6}$. The application concerns the first visible token in block 1, with no previous keys in a cache. Each head has exactly one allowed key. Later tokens generally require the query and key projections as well.

\subsection{Deriving the response}
\pdfbookmark[1]{Deriving the response}{bm-deriving-the-response}

For $N_i(z)=\Gamma_i z/\sqrt{\norm z^2/d+\epsilon_i}$, the attention branch is $a(h)=N_2(W_OW_VN_1(h))$. Substituting $W_{\rm eff}=W_OW_V\Gamma_1$ and multiplying numerator and denominator by the first RMS denominator gives Eq.~\eqref{eq:attention}. For the family in Eq.~\eqref{eq:family}, $W_{\rm eff}h=\varrho(tm+U_T w)$ and $e^\top T=0$. Dividing the squared denominator by $\varrho^2$ gives
\begin{align}
 \norm{tm+U_T w}^2+\epsilon_2(t^2+\norm{Tw}^2)+d\epsilon_1\epsilon_2/\varrho^2
 &=\big(\norm m^2+\epsilon_2+\omega/\gamma^2\big)t^2
   +2t\, w^\top U_T^\top m + w^\top Cw+\omega.
\end{align}
The denominator is positive for every finite $t$. The signed target numerator, after division by $\varrho$, is $\sqrt d\,(\Gamma_2)_{JJ}(m_Jt+b^\top w)$. This proves sufficiency. The model normally produces $0<K<\sqrt d$ for nonzero inputs. Allowing arbitrary directions at a given radius describes edited residual states. It makes no assumption that all these states occur under text prompts.

\paragraph{Scaling the pre-normalization coordinate.}
Let $h=je+v$ be the original post-normalization state with $e^\top v=0$. Scaling just the preceding raw coordinate by $\rho$ gives $h_\rho=(v+\rho je)/\sqrt{A_\rho}$, where
\[
 A_\rho=1+(\rho^2-1)\frac{j^2}{d\gamma^2}.
\]
This follows from the ratio of RMS denominators. In Eq.~\eqref{eq:attention}, multiply both numerator and denominator by $\sqrt{A_\rho}$. The squared denominator becomes
\[
 \norm{W_{\rm eff}v+\rho jm}^2+\epsilon_2\big(\norm v^2+\rho^2 j^2\big)+d\epsilon_1\epsilon_2 A_\rho.
\]
It is again quadratic and the numerator is affine. This is the intervention used for the numerical turning-point check. It differs from the fixed-$K$ family used to state Theorem~\ref{thm:readout}.

\subsection{Continuous and linear encoders}
\pdfbookmark[1]{Continuous and linear encoders}{bm-continuous-and-linear-encoders}

\begin{proof}[Proof of Theorem~\ref{thm:readout}]
Write $n=d-1$. Assume $m_J(\Gamma_2)_{JJ}\ne0$. The full curve has a single zero at $-\beta/m_J$, so it determines $\beta$. At two distinct nonzero-response doses we can square the ratio of numerator to output, subtract the known $\alpha t^2+\omega$ and solve for $\lambda,\xi$. Consequently, distinct triples give distinct functions.

For the lower bound, consider $w\mapsto(b^\top w,\ell_w^\top w,w^\top Cw)$ on $S^{n-1}$. At a point where the differential has rank three, choose three tangent directions whose images are independent. Restricting to the corresponding three-dimensional patch, the inverse function theorem gives an open set of independently varying triples. A continuous encoder sufficient for the entire curve is injective on a small such patch. If its dimension were below three, padding its output with zeros would contradict invariance of domain \citep[Theorem 2B.3]{hatcher2002topology}. The decoder need not be continuous.

For the linear claim, it suffices to consider the dose $t=0$. Suppose a fixed linear map misses a unit direction $v$. It gives the same reading on $v$ and $-v$. Equation~\eqref{eq:response} then requires $b^\top v=0$. More generally, take $x\perp v$ with $\norm{x}<1$ and $\sigma=\sqrt{1-\norm{x}^2}$. The points $x+\sigma v$ and $x-\sigma v$ have the same encoding and the same numerator. If $b^\top x\ne0$, their denominators must be equal. Subtracting the quadratic forms gives $4\sigma x^\top C v=0$. By continuity the equality holds for every such $x$, hence $Cv$ is parallel to $v$. As $C$ is symmetric, $v$ is orthogonal to every column of $[b,Cb,\ldots,C^{n-1}b]$. The assumed full rank rules this out. Full rank is sufficient by direct recovery of $w$.
\end{proof}

\begin{proposition}[Identification at three arbitrary doses]
\label{prop:three-doses}
With the same assumptions and known $K$ and weights, any three distinct finite doses and corresponding exact signed outputs determine the full curve.
\end{proposition}
\begin{proof}
Divide the outputs by $\sqrt d\,(\Gamma_2)_{JJ}$ and write them as $y_i$. A zero gives $\beta$ directly and the other two readings recover $\lambda,\xi$ as above. Otherwise put $L_i=\prod_{j\ne i}(t_i-t_j)$, $N_i(z)=m_Jt_i+z$. The leading coefficient of the quadratic interpolating the three putative squared denominators must equal $\alpha$, so
\[
 p(z)=\sum_i\frac{N_i(z)^2}{L_i y_i^2}-\alpha=0.
\]
At a feasible root $z$, write the positive squared denominator as $P_z(t)$. Dividing $P_z(t)$ by $m_Jt+z$ leaves an affine quotient and remainder $P_z(-z/m_J)$. The second divided difference of the quotient vanishes. Consequently
\[
 p'(z)=2\sum_i\frac{P_z(t_i)}{L_i N_i(z)}
      =\frac{2m_J^2 P_z(-z/m_J)}{\prod_i N_i(z)} .
\]
The signs of $N_i(z)$ must match the observed signs of $y_i$. Thus all feasible roots have nonzero derivatives of the same sign. A polynomial of degree at most two has at most one such root. This identification statement does not bound conditioning under finite precision.
\end{proof}

\subsection{An exact local separation at the next MLP}
\pdfbookmark[1]{An exact local separation at the next MLP}{bm-an-exact-local-separation-at-the-next-mlp}
\label{app:separation}

Let $c=\Gamma_2 m$, $B_T=\Gamma_2 U_T$, $D=T^\top T$, and $H_T=(T^\top B_T+B_T^\top T)/2$. Let $v_g$ and $v_u$ be the gate and up-projection vectors of unit 3069 with the MLP input gain folded in. The pre-MLP residual is
\[
 z=t(\varrho e+\eta c)+(\varrho T+\eta B_T)w,\qquad
 \eta=\sqrt d\,(\alpha t^2+2\lambda t+\xi+\omega)^{-1/2}.
\]
To preserve the entire attention response and the gate, we fix the following twelve quantities.
\begin{align*}
 \mathcal I(w)=(&b^\top w,\ell_w^\top w,c^\top Tw,c^\top B_T w,
     v_g^\top Tw,v_g^\top B_T w,v_u^\top B_T w,\\
   &\norm w^2,w^\top Cw,w^\top Dw,w^\top H_T w,w^\top B_T^\top B_T w).
\end{align*}
For any common dose, $\mathcal I$ fixes $e^\top z$ and $v_g^\top z$. Expanding $\norm z^2$ shows that the two cross terms involving $c$ and the three quadratic terms involving $D,H_T,B_T^\top B_T$ fix the MLP denominator $R_3=\sqrt{\norm z^2/d+\epsilon_3}$ as well. The up-projection retains one additional readout $\zeta=v_u^\top Tw$.

Take $w_*=\mathbf 1/\sqrt n$, $K=\sqrt n$ and nominal dose $t=0$. The Jacobian of $(\mathcal I,\zeta)$ in the ambient space has rank 13 at $w_*$ (Table~\ref{tab:certificate}). The submersion theorem therefore supplies a local curve $w(\tau)$ along which the twelve constraints stay fixed and $\zeta$ changes by $\tau$. The norm constraint keeps the curve on the unit sphere. For a gate value $g=v_g^\top z/R_3$ the change in the unit product is exactly
\[
 \Delta p_{3069}=\operatorname{SiLU}(g)\,\varrho\tau/R_3 .
\]
The gate is nonzero at the nominal dose. The next MLP can thus distinguish two residual states that agree on the entire signed attention response of channel 199. This example is a local existence result on constructed states.

\paragraph{Reproducible matrix checks.}
We use the stored weights of Ouro-1.4B Base, revision \texttt{52335a0dad4fcd3bcfa135116d4ced2dc9116024}. Reduce every dyadic weight modulo each listed prime and use the modular inverse of $10^6$ for the stabilizer. Nonzero residues imply nonzero rational determinants. The two primes provide separate arithmetic checks.

\begin{table}[!htb]
\tabletype
\centering
\caption{Finite-field checks for the first attention block. The three determinants certify the local dimension, the linear measurement bound and the separation in the subsequent MLP.}
\label{tab:certificate}
\begin{tabular}{rrrrrrr}
\toprule
\thd{Prime} & $m_J$ & $(\Gamma_2)_{JJ}$ & $\det J_3$ & $\det \mathcal K$ & $\det J_{13}$ & \thd{Gate test}\\
\midrule
65,521 & 9,127 & 45,174 & 46,532 & 21,786 & 63,452 & 9,499\\
65,519 & 27,650 & 24,442 & 37,478 & 30,590 & 26,408 & 24,472\\
\bottomrule
\end{tabular}
\end{table}

Let $f_i$ index the background coordinates after deleting the target. At $w=f_0$, $J_3$ takes rows 1 through 3 of $[b,\ell_w,Cf_0]$ with zero-based indexing. The factor of two in the quadratic derivative does not affect rank. The matrix $\mathcal K$ has columns $C^i b$ for $i=0,\ldots,n-1$. For $J_{13}$ let $v=T\mathbf1$ and $u_T=B_T\mathbf1$. We use the first 13 rows of
\[
 [b,\ell_w,T^\top c,B_T^\top c,\mathbf1,C\mathbf1,T^\top v,T^\top u_T+B_T^\top v,B_T^\top u_T,
     T^\top v_g,B_T^\top v_g,B_T^\top v_u,T^\top v_u].
\]
These columns are the ordered gradients up to nonzero scalings and permutation. At the nominal dose $h=v$. The last column of Table~\ref{tab:certificate} checks
\[
 (v_g^\top v)^2\left(\norm{W_{\rm eff}v}^2+\epsilon_2\norm v^2+d\epsilon_1\epsilon_2\right)-d(v_g^\top u_T)^2\ne0.
\]
A zero gate would force equality by Eq.~\eqref{eq:attention}. This check uses only the public weight tensors and the specified background.

\subsection{Checking the predicted events}
\pdfbookmark[1]{Checking the predicted events}{bm-checking-the-predicted-events}
\label{app:curvechecks}

For each of two batches we take 64 first-token inputs and eight stored loop-5 states per input. The eight common doses are $-1,-0.5,-0.25,0,0.25,0.5,1,1.25$. We also evaluate each predicted interior zero or maximum and one point on each side. There are 8,192 grid evaluations and 918 additional readings. A sign change across a bracket detects a zero. A central value greater than both neighbors detects a maximum. For the more conservative replay count we require distances from zero greater than the maximum measured absolute error, or both differences from the center greater than twice this error. The envelope is empirical.

For Figure~\ref{fig:response} we classify the predicted events in $(-1,1)$. Of 1,024 states, 719 contain neither event, 16 contain only a zero, 288 only a maximum, and one contains both. Within the first class we order states by the absolute difference between endpoint predictions. For the next two we order by predicted event location. We show the lower median in each ordering, with the examples selected retrospectively for illustration. The fourth class contributes to both event counts.

\subsection{Testing the curve with two visible positions}
\pdfbookmark[1]{Testing the curve with two visible positions}{bm-testing-the-curve-with-two-visible-positions}
\label{app:second}

For one visible token, the softmax weight is constant. When a second token can also read its predecessor, the head output is
\[
 v_0 + \sigma\!\left(q_1^\top(k_1-k_0)/\sqrt{d_h}\right)(v_1-v_0).
\]
Here $d_h$ is the head dimension and $\sigma$ is the logistic function. Keys and queries include the model's positional transformation. The input-dependent coefficient changes the functional form of the write under an amplitude intervention. We can test whether the simpler one-token formula still fits without estimating any of its coefficients.

We measure the eight signed writes at $\rho\in\{-1,-0.5,-0.25,0,0.25,0.5,1,1.25\}$ and divide each curve by its maximum absolute reading. Let $y$ be the resulting vector. Put $(V_{\rm grid})_i=(1,\rho_i,\rho_i^2)$ and form
\[
 A(y)=\left[V_{\rm grid},\ -\operatorname{diag}(y^2)V_{\rm grid}\right].
\]
If $z_i=(a\rho_i+b)/\sqrt{c\rho_i^2+2d\rho_i+e}$, with positive denominator, then $A(z)$ has a nonzero null vector. Its first three entries are the coefficients of the squared numerator, and its last three are those of the denominator polynomial, both in ascending order. For $\delta=\norm{y-z}_\infty$,
\[
 \sigma_{\min}(A(y)) \leq \norm{A(y)-A(z)}_F
 \leq (2\delta+\delta^2)\norm{V_{\rm grid}}_F .
\]
Consequently $\sqrt{1+\sigma_{\min}(A(y))/\norm{V_{\rm grid}}_F}-1$ lower-bounds the maximum absolute approximation error on the normalized scale. Small values are inconclusive. Large values rule out the entire family on this grid.

Each batch contains 64 sources at each position and eight state conditions per source. For the second position, the first token is \texttt{def}. We retain the actual state and vary visibility only in the evaluated branch. Table~\ref{tab:prefix} reports how many bounds exceed $10^{-6}$. Numerical error can trigger the test in FP32 even when only one token is visible. We use the FP64 test for the inference in the main text.

\begin{table}[!htb]
\tabletype
\centering
\caption{Curve-family violations. Counts are out of 512 state conditions per batch and position. Each row uses the same grid and normalized error threshold.}
\label{tab:prefix}
\setlength{\tabcolsep}{9pt}
\begin{tabular}{lrrrr}
\toprule
&\multicolumn{2}{c}{FP64}&\multicolumn{2}{c}{FP32}\\
\cmidrule(lr){2-3}\cmidrule(l){4-5}
\thd{Visible context} & Batch 1 & Batch 2 & Batch 1 & Batch 2\\
\midrule
First token, self only &0&0&22&21\\
Second token, self only &0&0&0&0\\
Second token, causal &385&384&385&384\\
\bottomrule
\end{tabular}
\end{table}

\clearpage
\section{Full Trajectories of the Six Looped Checkpoints}
\pdfbookmark[0]{Full Trajectories of the Six Looped Checkpoints}{bm-six-traces}
\label{app:traces}

Each trace follows the same 1,408 inputs. The top track gives the absolute peak within a channel. The middle track divides each peak by the RMS of that input's entire token-by-channel matrix before taking the weighted median. Both axes are logarithmic. The lower track measures the channel's share of all sequence peaks in percent. The horizontal index counts recorded sites in forward order, including normalization boundaries. Colors and line styles identify channels within a checkpoint. Curves trace moving peaks, which may change token between sites.

\begin{figure}[!ht]
\centering
\includegraphics[width=.97\linewidth]{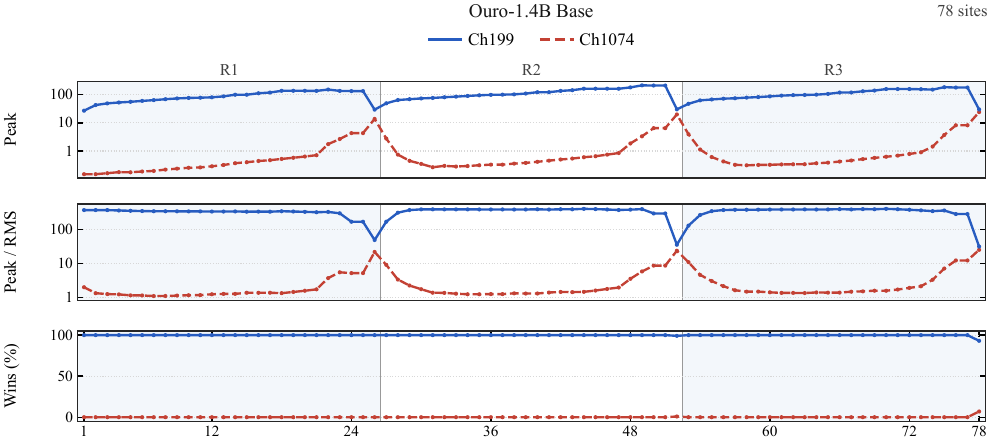}
\caption{\textbf{Ouro-1.4B Base.} Each of three passes comprises 24 shared blocks and two normalization readouts, immediately before and after RMSNorm. Ch199 wins at every core block. Ch1074 rises near the boundaries as Ch199 falls after normalization.}
\label{fig:base_trace}
\end{figure}

\begin{figure}[!ht]
\centering
\includegraphics[width=.97\linewidth]{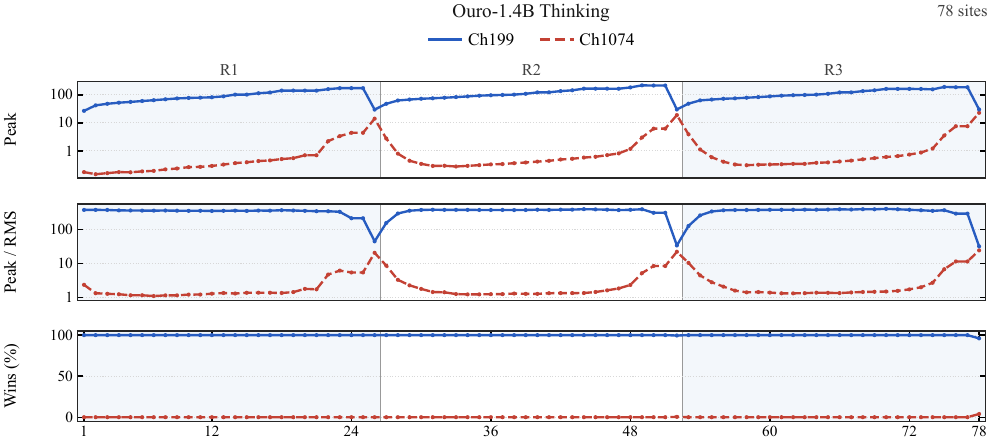}
\caption{\textbf{Ouro-1.4B Thinking.} The same channel pair recurs here. The first loop ends at a higher Ch199 peak than in Base. A near-constant win rate coexists with repeated growth and attenuation in both magnitude tracks.}
\label{fig:thinking_trace}
\end{figure}

\clearpage
\subsection{A deeper shared block stack and an explicit history}
\pdfbookmark[1]{A deeper shared block stack and an explicit history}{bm-traces-2}

\begin{figure}[!ht]
\centering
\includegraphics[width=.97\linewidth]{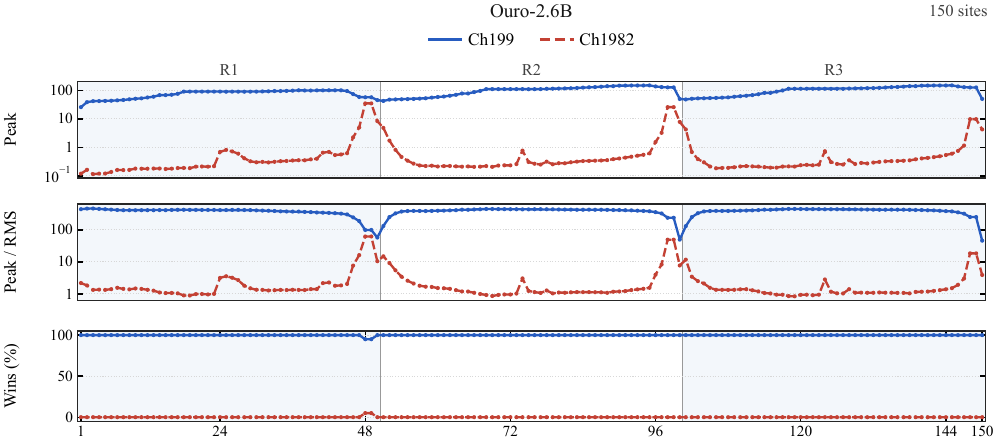}
\caption{\textbf{Ouro-2.6B.} Each pass comprises 48 blocks and two normalization readouts. Ch1982 competes near the first boundary. The Ch199 share at the pre-normalization readout rises from 95.0\% to 100\% on the next two passes.}
\label{fig:large_trace}
\end{figure}

\begin{figure}[!ht]
\centering
\includegraphics[width=.97\linewidth]{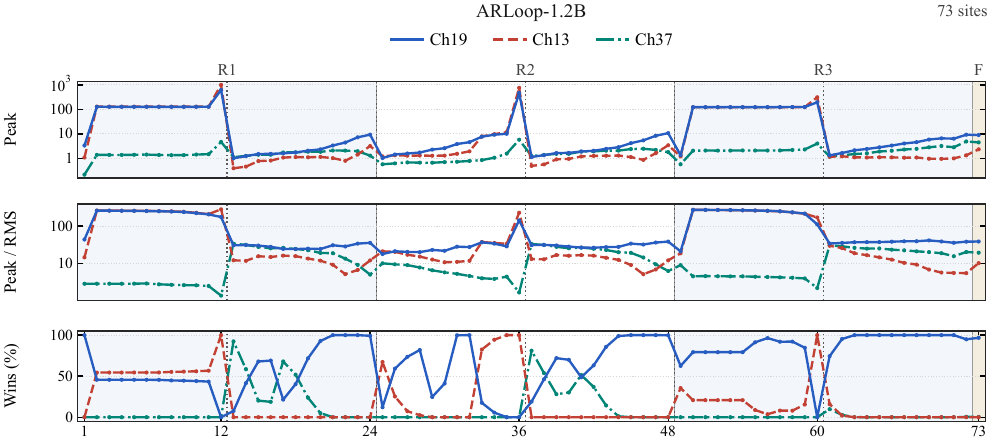}
\caption{\textbf{ARLoop-1.2B.} Dotted vertical lines mark a new partial residual. The last point F reads the final depth aggregation. The large Ch13 excursion in the first partial of each pass vanishes at the reset. Ch19 behaves differently in block 2 of each successive loop.}
\label{fig:arloop_trace}
\end{figure}

Notice the boundary between sites 12 and 13 in ARLoop. Ch13 leads on every sequence just before the reset. Immediately after it, Ch37 leads on 1,189 inputs and Ch19 on 219, using deterministic winners. A change of storage location can interrupt the plotted trajectory. The routing interventions in Appendix~\ref{app:interfaces} separately test what a later block can read.

\clearpage
\subsection{Winners at the entrance and exit of the core}
\pdfbookmark[1]{Winners at the entrance and exit of the core}{bm-traces-3}

\begin{figure}[!ht]
\centering
\includegraphics[width=.97\linewidth]{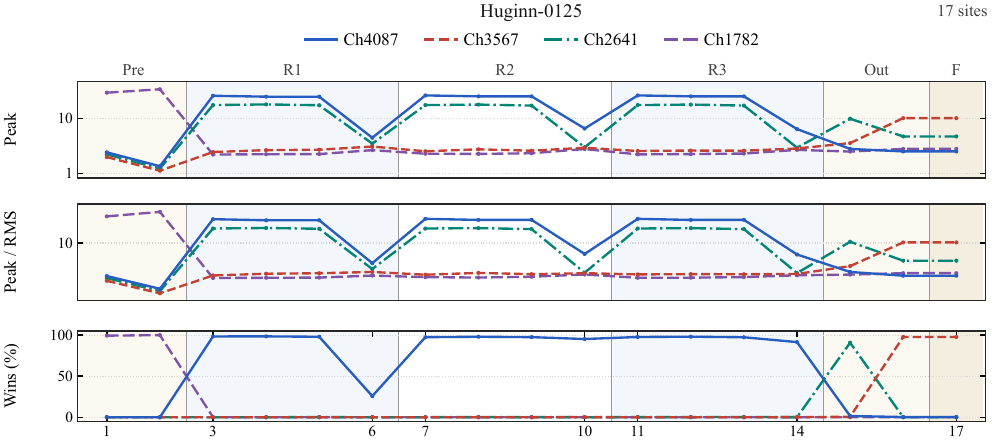}
\caption{\textbf{Huginn-0125.} Two prelude blocks precede three passes of four blocks each. The two output blocks and the final normalization input follow. At site 6, 309 channels receive some vote. Ch4057, outside the displayed set, accounts for 22.29\%. The apparent gap in the plotted shares reflects votes for other channels.}
\label{fig:huginn_trace}
\end{figure}

\begin{figure}[!ht]
\centering
\includegraphics[width=.97\linewidth]{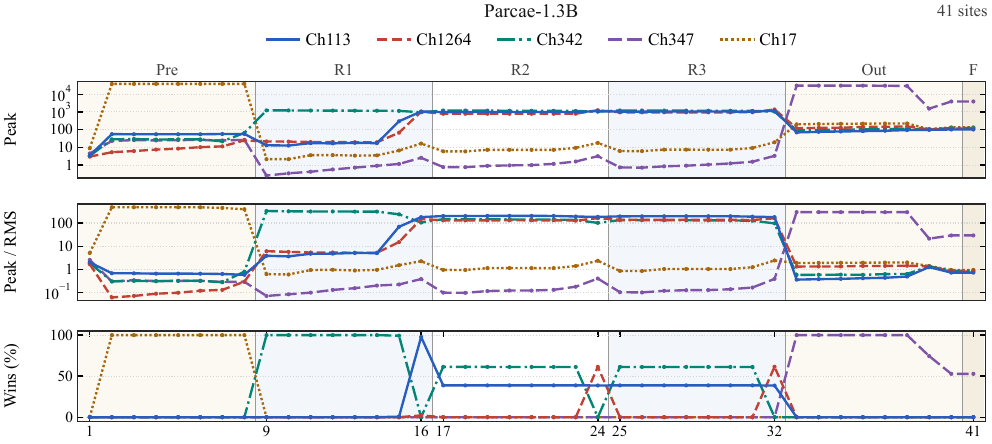}
\caption{\textbf{Parcae-1.3B.} Eight prelude blocks, three passes of eight blocks, eight output blocks and a final normalization input. The final block of each pass gives Ch113 or Ch1264 an opportunity to displace Ch342. Ch347 takes the lead at the start of the output stack. Projection boundaries change the underlying coordinate space.}
\label{fig:parcae_trace}
\end{figure}

For both checkpoints, Pre denotes the prelude, Out the output stack and F the input to the final normalization. We show F even if it equals the preceding block output. The lines connect successive measurements and do not decompose intervening projections or residual additions. Those decompositions use a fixed reference token.

\end{document}